\PassOptionsToPackage{table}{xcolor}
\documentclass{article}

\usepackage{longcat_style}

\settitlelogo{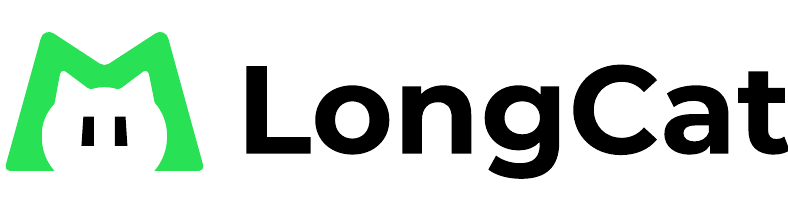}

\renewcommand{\headeright}{Preprint}
\renewcommand{\shorttitle}{WBench-Long: Benchmarking Interactive World Models from Minute to Hour}

\usepackage[utf8]{inputenc}
\usepackage[T1]{fontenc}
\usepackage{xcolor}
\usepackage{float}
\usepackage[hyphens]{url}
\usepackage{amsmath}
\usepackage{amssymb}
\usepackage{amsfonts}
\usepackage{nicefrac}
\usepackage{microtype}
\usepackage{graphicx}
\usepackage[numbers,sort&compress]{natbib}
\usepackage{xspace}
\usepackage{etoolbox}
\usepackage[shortlabels,inline]{enumitem}
\usepackage{array}
\usepackage{adjustbox}
\usepackage{fontawesome5}
\usepackage[format=plain,labelformat=simple,labelsep=period,font=small]{caption}
\usepackage[font=footnotesize,skip=3pt,subrefformat=parens]{subcaption}
\usepackage{hyperref}
\hypersetup{colorlinks=true, linkcolor=blue, urlcolor=blue, citecolor=blue}
\usepackage[capitalize]{cleveref}
\crefname{appendix}{Appendix}{Appendices}

\setlist[itemize]{leftmargin=*}
\setlist[enumerate]{leftmargin=*}

\emergencystretch=\maxdimen
\makeatletter
\DeclareRobustCommand\onedot{\futurelet\@let@token\@onedot}
\def\@onedot{\ifx\@let@token.\else.\null\fi\xspace}

\makeatother

\newcommand{\name}{WBench-Long\xspace}
\usepackage{pifont}
\usepackage{booktabs}
\usepackage{colortbl}
\usepackage{multirow}
\usepackage{makecell}
\usepackage{environ}
\renewcommand{\midrule}{\Xhline{0.5pt}}

\RenewExpandableDocumentCommand{\cmidrule}{d() m}{\Xcline{#2}{0.4pt}}
\makeatletter
\newdimen\ft@ta \newdimen\ft@tb \newdimen\ft@wa \newdimen\ft@wb \newdimen\ft@t
\NewEnviron{fittab}[2]{%
  \def\ft@measure##1{\setbox0=\hbox{\setlength{\tabcolsep}{##1}\begin{tabular}{#2}\BODY\end{tabular}}}%
  \ft@ta=0pt \ft@measure{\ft@ta}\ft@wa=\wd0
  \ft@tb=4pt \ft@measure{\ft@tb}\ft@wb=\wd0
  \@tempcnta=0
  \loop
    \ifdim\ft@wb=\ft@wa \ft@t=\ft@tb \else
      \ft@t=\dimexpr\ft@tb+(#1-\ft@wb)*\numexpr\dimexpr\ft@tb-\ft@ta\relax\relax/\numexpr\dimexpr\ft@wb-\ft@wa\relax\relax\relax
    \fi
    \ifdim\ft@t<.5pt \ft@t=.5pt \fi
    \ft@ta=\ft@tb \ft@wa=\ft@wb \ft@tb=\ft@t \ft@measure{\ft@tb}\ft@wb=\wd0
    \advance\@tempcnta 1
  \ifnum\@tempcnta<6 \repeat
  \setlength{\tabcolsep}{\ft@tb}%
  \begin{tabular}{#2}\BODY\end{tabular}}
\makeatother

\xspaceaddexceptions{\% \, $ ]}  %
\newcommand{\nOracleRre}{0.9\xspace}
\newcommand{\nOracleRte}{5.1\xspace}
\newcommand{\nOracleSlowturnRre}{9.4\xspace}
\newcommand{\nOracleDriftIdle}{1.95\xspace}
\newcommand{\nOracleStopSuccess}{21\xspace}
\newcommand{\nOracleForgetSuccess}{27\xspace}
\newcommand{\nOracleDegradeDegradation}{13\xspace}
\newcommand{\nOracleOnewayRte}{58.4\xspace}
\newcommand{\nRebuiltCloseOne}{13\xspace}
\newcommand{\nRebuiltCloseTwo}{64\xspace}
\newcommand{\nNMain}{840\xspace}
\newcommand{\nHoursMain}{278\xspace}
\newcommand{\nNPlanned}{10,045\xspace}
\newcommand{\nMatrixGameTwoDeparted}{98.8\xspace}
\newcommand{\nMatrixGameTwoSuccess}{0.0\xspace}
\newcommand{\nMatrixGameTwoMotionShuttle}{72\xspace}
\newcommand{\nMatrixGameTwoMotionStress}{34\xspace}
\newcommand{\nMatrixGameTwoRTF}{0.61\xspace}
\newcommand{\nWaypointLatency}{0.14\xspace}
\newcommand{\nWorldcrafterSuccess}{60.6\xspace}
\newcommand{\nWorldcrafterSuccessExcursion}{75.1\xspace}
\newcommand{\nWorldcrafterSuccessJourney}{52.1\xspace}
\newcommand{\nMatrixGameFiveRTF}{18.35\xspace}
\newcommand{\nLyraTwoLatency}{52.83\xspace}
\newcommand{\nNModels}{17\xspace}
\newcommand{\nNDistanceMost}{15\xspace}
\newcommand{\nNSuccessBelowTen}{13\xspace}
\newcommand{\nAblationMatrixGameThreeMotion}{58.4\xspace}
\newcommand{\nAblationMatrixGameThreeSuccess}{5.3\xspace}
\newcommand{\nAblationMatrixGameThreeLookaheadMotion}{62.7\xspace}
\newcommand{\nAblationMatrixGameThreeLookaheadSuccess}{8.1\xspace}
\newcommand{\nAblationMatrixGameThreeOfficialMotion}{64.1\xspace}
\newcommand{\nAblationMatrixGameThreeOfficialSuccess}{3.4\xspace}
\newcommand{\nWorldcrafterSuccessGenerated}{57.8\xspace}
\newcommand{\nWorldcrafterSuccessInput}{61.9\xspace}
\newcommand{\nWorldcrafterPoseClosed}{69\xspace}
\newcommand{\nWorldcrafterSuccessCI}{4.1\xspace}
\newcommand{\nAlayaworldPoseClosed}{17\xspace}
\newcommand{\nCommonRho}{0.96\xspace}
\newcommand{\nCommonRhoSuccess}{0.95\xspace}
\newcommand{\nCommonRhoQuality}{0.80\xspace}
\newcommand{\nCommonMinutes}{2\xspace}
\newcommand{\nLingbotWorldBigSuccessAcross}{0.0\xspace}
\newcommand{\nWorldplayTwoSuccessWithin}{14.9\xspace}
\newcommand{\nWorldplayTwoSuccessAcross}{0.0\xspace}
\newcommand{\nLyraTwoSuccessWithin}{43.0\xspace}
\newcommand{\nLyraTwoSuccessAcross}{0.4\xspace}
\newcommand{\nNAcrossPairs}{52,492\xspace}
\newcommand{\nNHourModels}{9\xspace}
\newcommand{\nNHourDrop}{8\xspace}
\newcommand{\nNSessions}{840\xspace}
\newcommand{\nNHours}{278\xspace}
\newcommand{\nNScenes}{120\xspace}
\newcommand{\nNScenesBuilt}{250\xspace}
\newcommand{\nNScenesPerCategory}{25\xspace}
\newcommand{\nNPhotoPerCategory}{13\xspace}
\newcommand{\nNStylizedPerCategory}{12\xspace}
\newcommand{\nNPerTier}{120\xspace}
\newcommand{\nNScenesShared}{100\xspace}
\newcommand{\nNCategories}{10\xspace}
\newcommand{\nNSharedPerCategory}{10\xspace}
\newcommand{\nNSharedPhotoPerCategory}{5\xspace}
\newcommand{\nNJourneyPerCategory}{2\xspace}
\newcommand{\nNDimensions}{4\xspace}
\newcommand{\nNMetrics}{15\xspace}
\newcommand{\nNMainPerTier}{12\xspace}
\newcommand{\nShortRho}{0.80\xspace}
\newcommand{\nStabilityMinRho}{0.97\xspace}
\newcommand{\nStabilityLeaveRho}{0.99\xspace}
\newcommand{\nStabilityWidestRank}{2\xspace}

\newcommand{\nAbotWorldIdealMotion}{41.5\xspace}
\newcommand{\nAbotWorldIdealSuccess}{100.0\xspace}
\newcommand{\nMatrixGameTwoIdealMotion}{100.0\xspace}
\newcommand{\nMatrixGameTwoIdealSuccess}{100.0\xspace}
\newcommand{\nWorldplayTwoIdealMotion}{98.3\xspace}
\newcommand{\nWorldplayTwoIdealSuccess}{100.0\xspace}
\newcommand{\nHelixWorldIdealMotion}{90.7\xspace}
\newcommand{\nHelixWorldIdealSuccess}{83.4\xspace}
\newcommand{\nNAdapterSessions}{84\xspace}

\newcommand{\nNPairsAll}{10,045\xspace}
\newcommand{\nNPairsTierMin}{279\xspace}
\newcommand{\nNPairsTierMax}{2,249\xspace}
\newcommand{\nNPairsOverTwo}{7,834\xspace}
\newcommand{\nNPairsOverTen}{4,091\xspace}
\newcommand{\nGapMaxOne}{60\,s\xspace}
\newcommand{\nGapMaxHour}{60\,min\xspace}
\newcommand{\nGapOverTwoHour}{85\xspace}
\newcommand{\nPairsRoam}{0\xspace}
\newcommand{\nPairsRetraceLeft}{98\xspace}
\newcommand{\nPairsExcursionLeft}{87\xspace}
\newcommand{\nPairsStressInput}{99\xspace}

\newcommand{\nJudgeKappa}{0.75\xspace}
\newcommand{\nJudgeAgree}{82\xspace}
\newcommand{\nValidCaught}{16\xspace}
\newcommand{\nValidFalse}{1\xspace}
\newcommand{\nCloseInvalid}{4\xspace}
\newcommand{\nCloseValidC}{15\xspace}
\newcommand{\nCloseValid}{18\xspace}
\newcommand{\nCrossTauRaw}{0.44\xspace}
\newcommand{\nCrossTauValid}{0.74\xspace}
\newcommand{\nCrossItems}{12\xspace}
\newcommand{\nCrossModels}{13\xspace}
\newcommand{\nPairs}{120\xspace}
\newcommand{\nDipShareAbot}{76\xspace}
\newcommand{\nDegrAbot}{3\xspace}
\newcommand{\nWorstDropAbot}{20\xspace}
\newcommand{\nDipShareZing}{11\xspace}
\newcommand{\nSpeedOracle}{0.19\xspace}
\newcommand{\nSpeedOracleWindow}{0.35\xspace}
\newcommand{\nSpeedFastback}{0.63\xspace}
\newcommand{\nSpeedFastbackWindow}{0.71\xspace}
\newcommand{\nSpeedWaypoint}{1.28\xspace}

\newcommand{\nDesignBootstraps}{2,000\xspace}
\newcommand{\nDesignEarlyDifference}{46.98\xspace}
\newcommand{\nDesignEarlyLow}{40.43\xspace}
\newcommand{\nDesignEarlyHigh}{52.73\xspace}
\newcommand{\nDesignMixedSessions}{91\xspace}
\newcommand{\nDesignWorldCrafterEarly}{81.43\xspace}
\newcommand{\nDesignWorldCrafterInput}{33.05\xspace}
\newcommand{\nDesignWorldCrafterGenerated}{62.18\xspace}
\newcommand{\nDesignWorldCrafterGap}{-29.14\xspace}
\newcommand{\nDesignWorldCrafterLow}{-37.73\xspace}
\newcommand{\nDesignWorldCrafterHigh}{-21.03\xspace}
\newcommand{\nDesignEvokeEarly}{34.44\xspace}
\newcommand{\nDesignEvokeInput}{20.29\xspace}
\newcommand{\nDesignEvokeGenerated}{17.92\xspace}
\newcommand{\nDesignEvokeGap}{+2.38\xspace}
\newcommand{\nDesignEvokeLow}{-4.49\xspace}
\newcommand{\nDesignEvokeHigh}{+9.08\xspace}

\newcommand{\nDevSessions}{168\xspace}
\newcommand{\nDevHours}{55.6\xspace}
\newcommand{\nDevShare}{20\xspace}
\newcommand{\nDevRhoMin}{0.96\xspace}

\AtBeginEnvironment{table}{\hyphenpenalty=10000\exhyphenpenalty=10000}
\AtBeginEnvironment{table*}{\hyphenpenalty=10000\exhyphenpenalty=10000}
\AtBeginEnvironment{figure}{\hyphenpenalty=10000\exhyphenpenalty=10000}
\AtBeginEnvironment{figure*}{\hyphenpenalty=10000\exhyphenpenalty=10000}

\DeclareRobustCommand{\icon}[1]{\makebox[1.3em][l]{\ifx\relax#1\relax\else\raisebox{-0.17em}{\includegraphics[height=1em]{fig/icons/#1}}\fi}}

\renewcommand{\topfraction}{0.95}
\renewcommand{\bottomfraction}{0.85}
\renewcommand{\textfraction}{0.05}
\renewcommand{\floatpagefraction}{0.9}
\usepackage{tikz}
\definecolor{tagfill}{HTML}{F4F6F8}
\definecolor{tagedge}{HTML}{D5D9DE}
\definecolor{tagtext}{HTML}{2D3036}
\definecolor{tagblue}{HTML}{4285F4}
\definecolor{taggold}{HTML}{E0A100}
\newcommand{\Letter}{\tikz[baseline=0pt, line width=0.35pt, x=1em, y=1em, line join=round]{\draw (0,0) rectangle (1,0.66); \draw (0,0.66) -- (0.5,0.27) -- (1,0.66); \draw (0,0) -- (0.39,0.36); \draw (1,0) -- (0.61,0.36);}}
\newcommand{\linktag}[3]{\href{#3}{\tikz[baseline=(t.base)]\node[draw=tagedge, fill=tagfill, line width=0.6pt, rounded corners=0.75em, inner xsep=0.7em, inner ysep=0.35em] (t) {\raisebox{-0.12em}{#1}\hspace{0.35em}\textcolor{tagtext}{\bfseries #2}};}}

\title{\name: Benchmarking Interactive World Models from Minute to Hour}

\author{
  Kaining Ying$^{1}$ \quad
  Hengrui Hu$^{1}$ \quad
  Siyu Ren$^{2}$ \quad
  Fengjiao Chen$^{2}$ \quad
  Xuezhi Cao$^{2}$ \quad
  Henghui Ding$^{1,\href{mailto:henghui.ding@gmail.com}{\textcolor{black}{\text{\Letter}}}}$ \\[4pt]
  $^{1}$Fudan University \quad $^{2}$Meituan Longcat Team \\[8pt]
  \linktag{\textcolor{tagblue}{\faGlobe}}{Homepage}{https://meituan-longcat.github.io/WBench/long/}\hspace{1em}%
  \linktag{\textcolor{taggold}{\faTrophy}}{Leaderboard}{https://meituan-longcat.github.io/WBench/long/\#leaderboard}\hspace{1em}%
  \linktag{\textcolor{tagtext}{\faGithub}}{GitHub}{https://github.com/meituan-longcat/WBench}\hspace{1em}%
  \linktag{\includegraphics[height=1em]{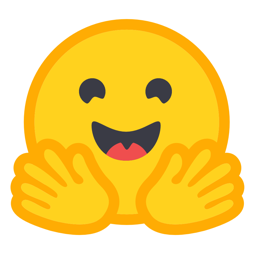}}{HuggingFace}{https://huggingface.co/datasets/meituan-longcat/WBench-Long}\hspace{1em}%
  \linktag{\includegraphics[height=0.75em]{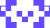}}{ModelScope}{https://modelscope.cn/datasets/meituan-longcat/WBench-Long}
}

\begin{document}
\maketitle
{\renewcommand{\thefootnote}{}\footnotetext{\Letter\ Correspondence: Henghui Ding <\texttt{henghui.ding@gmail.com}>}}

\begin{abstract}
Interactive world models must follow navigation commands and preserve spatial memory over long interactions. Existing benchmarks rarely evaluate interactions beyond several minutes. We introduce \name, a benchmark of \nNSessions first-person navigation sessions across \nNScenes environments, with durations from one minute to one hour. Our evaluation uses shared equal-duration inverse-action scripts, local motion estimation to limit accumulated pose estimation drift, and gated revisit verification to exclude stationary or collapsed rollouts. We validate the metrics through controlled failure tests and human studies. Evaluation of \nNModels open-weight models reveals three failure modes missed by short-session benchmarks. Nearly half reach their native generation limits within minutes and rarely recover earlier places after restarts. Of the 9 models that generate continuously for an hour, 6 show a statistically significant rise in rotation error on identical commands. Optical flow confirms a loss of turn direction in 3 of these models. Revisit success also declines with the interval between visits across all architectures. Even the strongest model passes 82.52\% of revisits within 2 minutes but only 19.39\% beyond 10 minutes. Sustained control and spatial memory remain open challenges for hour-long interactive world modeling.
\end{abstract}

\vspace{8pt}
\begin{minipage}{\textwidth}
  \centering
  \hyphenpenalty=10000\exhyphenpenalty=10000
  \captionsetup{hypcap=false}
  \includegraphics[width=\linewidth]{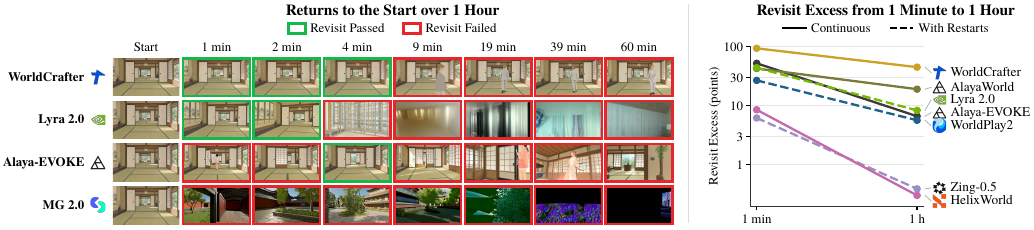}
\captionof{figure}{\textbf{\name Reveals What Minute-Scale Evaluation Misses.} \textbf{Left} shows 4 interactive world models returning to the start after progressively longer excursions. Most models \textcolor[HTML]{14B84B}{pass} some early returns, but revisit success declines over longer excursions and all four models \textcolor[HTML]{E5262A}{fail} every return beyond 4 minutes. \textbf{Right} shows Revisit Excess dropping sharply from 1 minute to 1 hour across all models, reshuffling short-term rankings as Alaya-EVOKE~\cite{yin2026evoke} falls from second to fourth while AlayaWorld~\cite{team2026alayaworld} climbs from fourth to second.}
  \label{fig:teaser}
\end{minipage}\par
\vspace{6pt}

\section{Introduction}
\label{sec:intro}

Interactive world models~\cite{deepmind2025genie3,valevski2025gamengen,alonso2024diamond,oasis2024,ye2025yan}  aim to synthesize navigable environments from an initial visual prompt and a continuous stream of user controls.
Recent models such as Matrix-Game 2.0~\cite{he2025matrixgame2} and LingBot-World~\cite{lingbot2026world} generate video in real time as the user moves, while ABot-World-0~\cite{jiang2026abotworld} supports rollouts that last a full day.
As sessions extend from minutes to hours, navigation fidelity and spatial memory become increasingly important. Models must accurately follow navigation commands while keeping previously visited areas spatially and visually recognizable when revisited.
However, as shown in \Cref{fig:teaser}, existing models fail to maintain both as interaction approaches an hour, and model rankings based on revisit performance at 1 minute no longer hold at 1 hour.

Benchmarking interactive world models over long horizons presents four practical challenges. First, models differ in their action interfaces and movement speeds. Identical commands can therefore produce different camera trajectories. Second, native context lengths differ widely across models, so an evaluation must separate continuous generation from sessions interrupted by state resets.~Third, estimating a single global trajectory over an hour introduces substantial pose estimation drift. This can obscure the actual control errors.
Finally, simple appearance similarity metrics may reward static shortcuts, such as a frozen camera that never leaves its initial viewpoint or a collapsed video whose frames have nearly uniform content.

To address these challenges, we introduce \name, a benchmark for evaluating interactive first-person navigation over horizons ranging from one minute to one hour.
It contains \nNSessions navigation sessions across \nNScenes environments, each alternating between open-world exploration and scheduled returns to the initial viewpoint and scenes generated along the way.
To account for differences in movement dynamics across architectures, we design equal-duration inverse-action scripts that close trajectories under steady execution.
Lightweight adapters stream commands incrementally without access to future frames and record each model’s native generation limit.
To avoid pose drift over hour-long trajectories, camera motion is measured locally within short non-overlapping segments.
Our gated revisit metric verifies camera departure and endpoint validity before comparing the appearance of the two visits. This excludes stationary and collapsed rollouts.
Controlled failures in synthetic scenes with known trajectories test whether each metric detects its target failure. Human studies further evaluate the agreement between the metrics and human judgments.

Evaluating \nNModels open-weight world models on \name reveals three failure modes overlooked by short-horizon benchmarks. First, nearly half of the models reach their native generation limits within ten minutes, and revisits across state restarts almost never succeed, indicating a loss of earlier context.
Second, among models capable of continuous hour-long generation, six of nine show a statistically significant rise in rotation error on identical commands late in the rollout. Optical flow confirms a loss of turning direction in three models.
Third, recovering previously seen places remains difficult across all models. Although top models outperform the non-revisit control, human-verified precision in recovering the exact viewpoint varies widely. Revisit success also drops sharply as the gap between visits grows. Even the strongest model struggles to recover places visited tens of minutes earlier.

Our contributions are threefold. 1) We introduce \name, a benchmark for interactive control fidelity and spatial revisits from one minute to one hour, covering \nNSessions sessions across \nNScenes scenes. 2) We develop an evaluation protocol based on equal-duration inverse-action scripts, local motion estimation, and gated revisit verification. We validate these metrics through controlled failures and human studies. 3) We evaluate \nNModels publicly released models and analyze late-session steering errors, spatial memory retention, and memory retrieval mechanisms. These analyses reveal failures that minute-scale evaluation misses.

\section{Related Work}
\label{sec:related}

\noindent\textbf{Interactive World Models.}
Interactive world models have evolved from game simulators such as GameNGen~\cite{valevski2025gamengen}, DIAMOND~\cite{alonso2024diamond}, and Oasis~\cite{oasis2024} to open-domain generators for navigation~\cite{he2025matrixgame2,deepmind2025genie3,lingbot2026world}.
Recent models extend generation to minute or hour horizons~\cite{team2026alayaworld,jiang2026abotworld,yin2026evoke,zhang2026worldplay2,gao2026lingbotworld2,team2026dreamx,huang2026solarwm,ke2026helixworld,zhang2026echowm,shen2026lyra2} or add memory and 3D state~\cite{wang2026matrixgame3,qian2026matrixgame35,zhu2026sanawm,rajpal2026waypoint,chen2026zing,yu2026worldcrafter}, yet long generation alone does not show that a model keeps accurate control and recovers visited places.

\noindent\textbf{Interactive World Model Benchmarks.}~WBench~\cite{ying2026wbench} evaluates multi-turn interaction, iWorld-Bench~\cite{fang2026iworldbench} and WorldMark~\cite{xu2026worldmark} unify heterogeneous control interfaces, WorldRoamBench~\cite{xu2026worldroambench} evaluates trajectory-aware consistency and drift, and WorldProbe~\cite{wang2026worldprobe} explores with an agent for up to 180 seconds.
Cross-model evaluation thus remains limited to short sessions, whereas \name reaches one hour, accounts for native limits and restarts, and measures within-session change under matched commands.

\noindent\textbf{Spatial Consistency and Revisit Memory.}
Revisits have been evaluated via inverse actions in WorldMark~\cite{xu2026worldmark}, mirrored paths in MIND~\cite{ye2026mind} and closed loops in LoopNav~\cite{lian2025loopnav}, and R2M-Bench~\cite{gu2026r2mbench} adds gap-matched non-revisit controls.
MBench~\cite{zhang2026mbench} verifies memory triggers with a vision-language model, Orbia~\cite{lu2026orbia} separates input-view from generated-view preservation, WorldMemBench~\cite{zhou2026worldmembench} scores repeated revisits, and MemoBench~\cite{chen2026memobench} and STEVO-Bench~\cite{ma2026stevo} test content that changes out of view.
Our protocol combines verified departure, endpoint validity, off-view controls and pose closure, validates passes with geometry and human ratings, and separates elapsed time from revisit gap to tell forgetting apart from drift.

\section{\name Benchmark}
\label{sec:benchmark}

\name evaluates interactive first-person navigation under online control.
Given an initial image, a text prompt, and a causal stream of navigation commands, each model generates video chunk by chunk without access to future inputs.
Each navigation script specifies a sequence of constant translational and rotational velocities. These commands are converted into 6-DoF camera poses for pose-conditioned models and discrete keyboard and mouse signals for action-conditioned models, as detailed in \Cref{sec:interface}.

\subsection{Task and Inverse-Action Scripts}
\label{sec:task}

To account for differences in native movement speeds across models, scheduled return paths employ equal-duration inverse actions. Reversing an action sequence naturally closes the spatial trajectory under steady forward and reverse rates, enabling identical action scripts and synchronized revisit timestamps across models. Camera departure and subsequent recovery of the previously visited view are then verified directly from the generated video, as described in \Cref{sec:memory-metric}.

\begin{figure*}[!tbp]
\centering
\includegraphics[width=\linewidth]{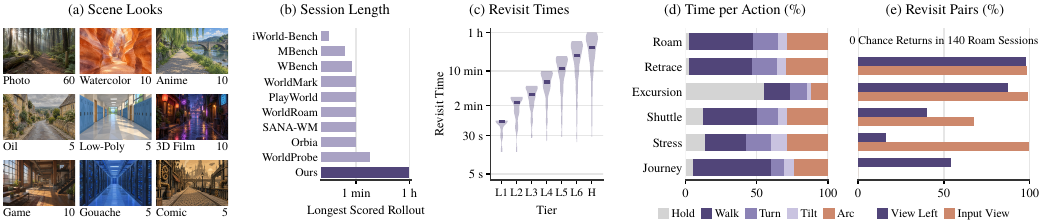}
\caption{\textbf{Benchmark Composition and Coverage.} (a) Example scenes and rendering styles. (b) Longest continuous scored rollout across prior benchmarks. (c) Session time of scheduled revisits by tier. (d) Share of session time per action type, where arcs combine walking and turning. (e) Share of planned revisit pairs per session type whose commanded turn takes the first view fully out of frame or whose first visit is the input view, alongside chance returns in roam sessions without planned revisits.}
\label{fig:stats}
\end{figure*}

\subsection{Scenes and Session Roles}
\label{sec:scenes}
\label{sec:sessions}

\name includes \nNScenes synthesized scenes distributed across \nNCategories categories, covering natural landscapes, architectural interiors, and fantasy environments. These scenes are rendered in a photorealistic style and eight stylized styles, with one example of each shown in \Cref{fig:stats}(a).
These environments are curated from \nNScenesBuilt candidate scenes based on initial frames with clear paths, strong depth cues, and distinct landmarks.
Based on estimated depth, commanded trajectories are constrained to the visible free space of the initial frame, except for journey sessions that go beyond it, as detailed in \Cref{app:dataset} in the appendix.

To diversify motion patterns and return schedules, the benchmark incorporates six distinct session archetypes, as shown in \Cref{fig:sessions} in the appendix.
Specifically, \emph{Roam} conducts open-ended exploration without scheduled returns, \emph{Retrace} backtracks along the forward path, \emph{Excursion} returns to the initial viewpoint at expanding intervals, \emph{Shuttle} oscillates repeatedly across a short path, \emph{Stress} alternates rapid directional switches with immediate reversals, and \emph{Journey} revisits only newly generated intermediate views.
\Cref{fig:stats}(d) shows that walking, turning, and arcs fill most of the session time in every archetype except excursion, which instead holds still for over half of its session time.

\subsection{Duration Tiers}
\label{sec:stats}

To evaluate interaction across diverse temporal scales, sessions are structured into seven duration tiers, denoted L1 through L6 and H, spanning 1, 3, 5, 10, 20, 40, and 60 minutes.
Each tier comprises \nNPerTier sessions, one per scene, yielding a cumulative total of \nNSessions sessions and \nNHours hours of commanded video per evaluated model.
The hour tier thus extends continuously scored rollouts to one hour, as \Cref{fig:stats}(b) shows.
Archetypes are balanced across scene categories and tiers. Each script uses a fixed per-session seed, and all control durations are multiples of 0.5\,s. The model adapters share the same script and revisit schedule.

Extended session duration tests generation stability under prolonged interaction, whereas scheduled revisits measure spatial memory retention along the path.
The \nNPairsAll planned revisits are distributed across the entire session horizon up to its final minute, as \Cref{fig:stats}(c) shows.
A revisit scheduled late in an hour-long session therefore directly tests whether a model can faithfully reconstruct an earlier viewpoint after an extended, uninterrupted rollout driven by its own autoregressively generated frames.
The commanded turn takes the first view fully out of frame in \nPairsRetraceLeft\% of retrace pairs and \nPairsExcursionLeft\% of excursion pairs, journey pairs never return to the input view, and roam sessions yield \nPairsRoam chance returns, as shown in \Cref{fig:stats}(e).

\section{\name Evaluation}
\label{sec:metrics}

\name evaluates interactive generation against four requirements, including following user controls, recovering previously observed views, maintaining visual coherence, and operating within practical inference budgets.
We measure these requirements with \nNMetrics metrics across \nNDimensions dimensions of control fidelity, world consistency, visual quality, and efficiency.

\subsection{Interfaces and Native Limits}
\label{sec:interface}

Pose-conditioned models are driven by per-frame camera poses, whereas action-conditioned models receive discrete keyboard and mouse controls.
To prevent lookahead, lightweight adapters stream commands only up to the end of the current generation chunk, as detailed in \Cref{app:timing}. Short calibration clips normalize each model's walking speed and turning gain.
When a session exceeds a model's native inference limit, generation restarts from the last generated frame with a cleared model state.
All scheduled revisits remain in the evaluation, and the temporal analysis separates continuous hour-long rollouts from sessions sustained by restarts.
Since their control signals differ, action- and pose-conditioned models are ranked in separate groups.

\subsection{Control Fidelity}
\label{sec:control-metric}

Depth Anything 3~\cite{lin2025da3} estimates relative camera motion over 0.5\,s steps within short windows, and we integrate these estimates from the commanded start pose within non-overlapping 10\,s segments to     limit estimator drift.
Let $\hat R_{s,t}$ and $R_{s,t}$ denote the measured and commanded rotations at step $t$ of segment $s$, and let $\hat p_s$ and $p_s$ denote the measured and commanded net displacements over the whole segment.

\begin{figure}[!tbp]
\centering
\includegraphics[width=\linewidth]{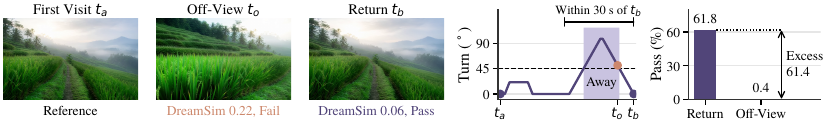}
\caption{\textbf{Revisit Success and Revisit Excess.} A return at $t_b$ passes when it clears the gates and matches $t_a$ within DreamSim 0.1. The off-view frame $t_o$ lies within 30\,s of $t_b$ but at least $45^\circ$ away, and Excess subtracts its pass rate from that of returns.}
\label{fig:excess}
\end{figure}
\noindent\textbf{RRE and RTE.}
The Relative Rotation Error (RRE) measures rotation tracking across all 3 axes, and the Relative Translation Error (RTE) measures steering as the angle between measured and commanded displacement directions,
\begin{equation}
\begin{aligned}
\mathrm{RRE} &= \operatorname*{mean}_{s,t}\angle(\hat R_{s,t},R_{s,t}),\\
\mathrm{RTE} &= \operatorname*{mean}_{s}\angle(\hat p_s,p_s).
\end{aligned}
\end{equation}
RTE covers only segments with substantial commanded travel and assigns $90^\circ$ to a camera that does not move.

\noindent\textbf{Speed.}~Since RTE scores only heading, we evaluate pacing as the absolute $\log_2$ ratio between the measured and commanded speed ratios of adjacent walks, which keeps it free of the unknown absolute scale of monocular pose estimates.

\noindent\textbf{Idle.}~We average unintended rotation per second during holds, when the commanded camera remains stationary.

\subsection{World Consistency}
\label{sec:memory-metric}
\begin{table*}[!tbp]
\centering
\caption{\textbf{Metric Validation on Rendered Worlds.} Each variant injects a single known failure into the oracle on the 120 1-minute sessions. Departed is the share of planned pairs that pass the departure gate, Excess subtracts the off-view pass rate on the sessions that have off-view pairs, and Closed counts a revisit only when the measured rotation and displacement between the 2 visits also close. Drift and Quality are validated against human ratings in \Cref{tab:human} in the appendix.}
\label{tab:validation}
\renewcommand{\arraystretch}{1.0}
\footnotesize
\begin{fittab}{\textwidth}{l|cccc|ccccc|cc}
\Xhline{0.6pt}
 & \multicolumn{4}{c|}{Control Fidelity} & \multicolumn{5}{c|}{World Consistency} & \multicolumn{2}{c}{Visual Quality} \\
\multirow{-2}{*}{Variant} & RRE & RTE & Speed & Idle & Departed & Revisit & Excess & Closed & Geometry & Degradation & Collapse \\
\midrule
Oracle & \phantom{0}0.87 & \phantom{0}5.11 & 0.29 & 0.03 & \phantom{0.}100 & \phantom{0.}100 & 98.11 & 94.97 & 10.51 & \phantom{0}\llap{-}2.99 & 6.67 \\
\Xhline{0.5pt}
Half-Rate Turns & \phantom{0}9.45 & 10.68 & 0.23 & 0.02 & 69.98 & 69.98 & 58.82 & 68.09 & \phantom{0}9.02 & \phantom{0}\llap{-}2.00 & 4.17 \\
Drift 2$^\circ$ per Second & \phantom{0}2.56 & \phantom{0}4.66 & 0.26 & 1.95 & \phantom{0.}100 & 49.33 & 43.25 & 40.64 & 10.42 & \phantom{0}\llap{-}2.37 & 5.42 \\
Freeze at 30\,s & 10.70 & 53.70 & 1.53 & 0.02 & 65.74 & 21.26 & 14.46 & 18.12 & 10.49 & \phantom{0}1.38 & 9.58 \\
Rebuild Every 30\,s & \phantom{0}0.87 & 15.87 & 0.41 & 0.36 & \phantom{0.}100 & 26.80 & 28.48 & 16.09 & 10.43 & \phantom{0}\llap{-}2.48 & 5.42 \\
Blur over Time & \phantom{0}1.44 & \phantom{0}4.95 & 0.28 & 0.11 & \phantom{0.}100 & 11.47 & 10.21 & 11.47 & 12.77 & 12.72 & 6.25 \\
Fast Walk Back & \phantom{0}0.76 & \phantom{0}5.84 & 0.60 & 0.03 & \phantom{0.}100 & 62.59 & 63.85 & 10.57 & 10.51 & \phantom{0}\llap{-}3.46 & 5.83 \\
No Forward Walk & \phantom{0}0.48 & 58.43 & 2.63 & 0.03 & \phantom{0.}100 & 62.86 & 64.12 & \phantom{0}7.74 & 10.92 & \phantom{0}\llap{-}3.55 & 6.25 \\
Skip Turns 1\,s in 3 & \phantom{0}7.20 & \phantom{0}9.47 & 0.31 & 0.03 & 98.11 & 81.63 & 73.49 & 71.74 & \phantom{0}9.32 & \phantom{0}\llap{-}2.33 & 4.58 \\
Right Turns at 0.7 & \phantom{0}3.68 & \phantom{0}6.19 & 0.28 & 0.03 & \phantom{0.}100 & 21.85 & \phantom{0}\llap{-}1.29 & \phantom{0}9.53 & 10.41 & \phantom{0}\llap{-}3.28 & 4.58 \\
Tilt 1$^\circ$ per Second & \phantom{0}3.10 & \phantom{0}9.01 & 0.22 & 0.98 & \phantom{0.}100 & 47.06 & 48.74 & 42.53 & 11.11 & \phantom{0}\llap{-}3.40 & 7.50 \\
\Xhline{0.8pt}
\end{fittab}
\end{table*}

\noindent\textbf{Revisit Success.}~We measure whether a model recovers a previously observed view after a scheduled camera excursion.~We pair the first visit to each commanded pose with every subsequent visit at least 5 seconds after it, requiring an intervening turn of at least $45^\circ$ sustained for 2 consecutive seconds.
To prevent degenerate shortcuts, a departure gate combines measured rotation with DINOv2~\cite{oquab2024dinov2} covisibility to verify that the camera actually left the original view, while a validity gate uses patch self-similarity to reject collapsed frames.
A pair is considered successful when both gates pass and the DreamSim~\cite{fu2023dreamsim} distance between its two frames is at most 0.1, as shown by $t_a$ and $t_b$ in \Cref{fig:excess}.
Revisit Success is the average proportion of successful planned pairs across sessions.

\noindent\textbf{Closed.}~A model that ignores forward walks may still match the first view by turning back. Hence, Closed requires the measured rotation between the 2 visits to be within $20^\circ$ and the measured displacement to remain below 12\% of the distance walked and thus counts only a measured return.

\noindent\textbf{Revisit Excess.}
A revisit may also pass due to generic similarity between two views of the same scene. To account for this, we pair each planned return $(a, b)$ with an off-view pair $(a, o)$, where frame $o$ is within 30\,s of $b$ but corresponds to a commanded viewpoint at least $45^\circ$ away.
An off-view pair passes only if its return passed the departure gate and both of its frames pass the same validity and DreamSim gates.
Revisit Excess is the session-averaged pass rate of returns minus that of off-view pairs, as shown in \Cref{fig:excess}, and the main tables rank models by this margin.

\noindent\textbf{Geometry.}
Beyond endpoint matching, we measure local multi-view consistency with MEt3R~\cite{asim2025met3r} on valid frame pairs taken 0.5\,s apart while the camera moves.

\noindent\textbf{Drift.}~Geometry checks nearby frames but not whether the world remains the same kind of place over a long session.
For 10\,s segments sampled every 30\,s, we show the multimodal judge d3-mini~\cite{vllmsr2026decision} the input image next to each clip and ask whether the video has drifted into a different setting or visual style than walking on would explain, such as a new art style or unrelated people and objects taking over.
Drift averages the predicted probability of drift over segments and sessions, so a lower value means the world keeps the identity of its input image.

\subsection{Visual Quality and Efficiency}
\label{sec:stability-metric}
\label{sec:interactivity-metric}

\noindent\textbf{Quality, Degradation, and Collapse.}
The d3-mini judge also rates each of these segments on its own, without the input image.~Quality is the normalized 5-level rating, Degradation is the drop in Quality from the first to the last fifth of a session, and Collapse is the share of segments that no longer depict a coherent, recognizable place.

\noindent\textbf{Runtime, Latency, and Memory.}
Measured on a single H800 GPU, Runtime is the computation time per generated second, Latency is the 95th-percentile chunk time, and Memory is the peak GPU memory during generation.

\subsection{Metric Validation}
\label{sec:validation}

The rendered oracle in \Cref{fig:oracle} in the appendix builds a world of boxes textured with crops of each input image and executes the commanded camera path exactly, so its poses are known, and \Cref{app:oracle} in the appendix details its construction.
\Cref{tab:validation} shows that controlled failures of this oracle on each 1-minute script move every metric in the expected direction. Halving the turn rate raises RRE, yaw drift during holds raises Idle, rebuilding the world every 30\,s reduces Revisit Success to \nOracleForgetSuccess\% and progressive blur raises Degradation.
Walking back twice as fast barely moves RTE but doubles Speed from 0.29 to 0.60, and skipping every forward walk raises Speed to 2.63.
Without forward walks a camera that turns back still faces the start view, so Revisit Success stays at 62.86\%, whereas Closed, which also requires the measured pose to close between the 2 visits, falls to 7.74\% while the oracle keeps 94.97\%, and it keeps the model ranking at a rank correlation of 0.94.
In \Cref{tab:human} in the appendix, 10 human raters agree with the metric on 82.86\% to 99.17\% of model pairs for most metrics, and on 73.91\% for RRE, 87.18\% for RTE and 59.48\% for Geometry, with Geometry and RRE the least validated.
The remaining label studies use 6 additional human raters who follow the same rater handbook. On 395 natural pairs labeled by both panels, the 6-rater majority agrees with the majority of the 10 main raters on whether pairs show the same place at Cohen's $\kappa=0.73$ and is more lenient, as \Cref{app:hourlabels} in the appendix reports.
The same 10 human raters also compare Excess and Geometry, and their majority matches Excess on 99.17\% of natural pairs but Geometry on only 59.48\%.
A DreamSim threshold of 0.05 to 0.1 is reselected on held-out models and scenes in 180 of 200 splits, so it transfers to new models.

\noindent\textbf{What a Pass Means per Model.}
We define a pass as a gated appearance match at a scheduled return, and \Cref{tab:calibrated} in the appendix measures what a pass means for each model.
Revisit Excess from \Cref{sec:memory-metric} covers the 7,066 planned pairs in 548 sessions that have an off-view pair.
Unlike the gap-matched pairs of R2M-Bench~\cite{gu2026r2mbench}, the off-view pair shares every gate of its return and nearly its elapsed time. Off-view pairs pass at most 1.42\% of the time for any model, so a pass rarely reflects generic similarity. In total, 9 models have 95\% scene-bootstrap intervals wholly above zero, led by WorldCrafter at 61.41 points, with a rank correlation of 0.65 to the labeled view rate.
Geometric verification supports 89.72\% of the passes of WorldCrafter and 11.96\% of those of Echo-WM, and labeled same-view precision is 61.96\% and 3.30\% for these 2 models.
Even the most precise models, Lyra 2.0 at 73.21\%, WorldPlay2 at 69.75\% and WorldCrafter, show the same view on only 62\% to 73\% of their passes, so we read Revisit Success as recovery of the place rather than the exact view and compare all models on Revisit Excess and the labeled view rate.

\noindent\textbf{Known Change and Elapsed Time.}
When half of the boxes in a rendered world move every 30\,s, the rule still passes 63.2\% of pairs and geometric verification supports 99.3\% of those passes, while raters call none of them the same view, as \Cref{tab:knownchange} in the appendix shows.
A pass is thus evidence of the same place, weaker evidence of the same view, and no evidence of preserved content.
In an exploratory study, raters labeled every short-gap pair before minute 20 and after minute 40 for 5 models.
The labeled same-place rate of WorldCrafter falls by 16.72 points, less than the 25-point drop of the rule, and its same-view rate by 29.23 points, WorldPlay2 loses 18.83 points of same view, and the other 3 models show no significant drop.

\section{Experiments}
\label{sec:experiments}

\subsection{Experimental Setup}
\label{sec:setup}

We evaluate \nNModels open-weight interactive world models that fit within one 80\,GB GPU, namely 6 action-conditioned models, WorldPlay2~\cite{zhang2026worldplay2}, Zing-0.5~\cite{chen2026zing}, HelixWorld~\cite{ke2026helixworld}, ABot-World-0~\cite{jiang2026abotworld}, Matrix-Game 2.0~\cite{he2025matrixgame2}, and Waypoint-1.5~\cite{rajpal2026waypoint}, and 11 pose-conditioned models, WorldCrafter~\cite{yu2026worldcrafter}, AlayaWorld~\cite{team2026alayaworld}, Alaya-EVOKE~\cite{yin2026evoke}, Lyra 2.0~\cite{shen2026lyra2}, Matrix-Game 3.5~\cite{qian2026matrixgame35}, Echo-WM~\cite{zhang2026echowm}, LingBot-World 2.0~\cite{gao2026lingbotworld2} at 14B and 1.3B, SANA-WM~\cite{zhu2026sanawm}, DreamX-World~\cite{team2026dreamx} and SolarWM~\cite{huang2026solarwm}.
Matrix-Game 2.0, Zing-0.5, WorldPlay2, Matrix-Game 3.5, both LingBot-World 2.0 models, SANA-WM and Lyra 2.0 are length-limited to 150 to 512\,s and restart in longer sessions, while the other 9 generate every session continuously.
Each model runs at its native resolution and frame rate with released defaults and the causal adapters of \Cref{sec:interface}, against a Static Baseline that repeats the first frame.
Input quantization limits the commands ABot-World-0 and HelixWorld can express, and the Static Baseline beats 3 moving models on RRE because holds reward a still camera.
Fitting one rotational gain per model lowers RRE most for DreamX-World, HelixWorld and LingBot-World 2.0 at 1.3B.
Runs took 170 to 5,101 H800 GPU-hours per model, 21,800 in total.

\begin{table*}[!tbp]
\centering
\caption{\textbf{Results on All 840 Sessions.} Excess is the gated revisit pass rate minus that of off-view pairs under the same gates, as in \Cref{tab:calibrated} in the appendix. Closed also requires the measured rotation and displacement between the 2 visits to close. Excess, Revisit, Closed and Quality are higher-better, others lower-better, with angles in degrees, Idle in $^\circ$ per second, Speed as the log$_2$ error of the speed ratio between adjacent walks, Runtime in s per generated second, Latency in s and Memory in GB. The upper group is action-conditioned and the lower pose-conditioned, and bold and underline mark the best and second best within each group.}
\label{tab:main}
\renewcommand{\arraystretch}{1.06}
\scriptsize
\begin{fittab}{\textwidth}{l|c|c|cccc|cccc|ccc|ccc}
\Xhline{0.8pt}
 &  &  & \multicolumn{4}{c|}{Control Fidelity} & \multicolumn{4}{c|}{World Consistency} & \multicolumn{3}{c|}{Visual Quality} & \multicolumn{3}{c}{Efficiency} \\
\multirow{-2}{*}{Model} & \multirow{-2}{*}{Params} & \multirow{-2}{*}{Excess} & \scriptsize RRE & \scriptsize RTE & \scriptsize Speed & \scriptsize Idle & \scriptsize Revisit & \scriptsize Closed & \scriptsize Geometry & \scriptsize Drift & \scriptsize Quality & \scriptsize \scalebox{0.9}[1]{Degradation} & \scriptsize Collapse & \scriptsize Runtime & \scriptsize Latency & \scriptsize Memory \\
\midrule
\makebox[1.3em][l]{\raisebox{-0.17em}{\includegraphics[height=1em]{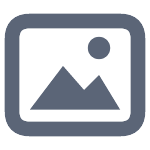}}}Static Baseline & -- & -- & 18.25 & 90.05 & 2.34 & 0.02 & \phantom{0}0.00 & \phantom{0}0.00 & -- & \phantom{0}4.89 & 76.38 & \phantom{0}0.01 & \phantom{0}0.00 & -- & -- & -- \\
\Xhline{0.5pt}
\makebox[1.3em][l]{\raisebox{-0.17em}{\includegraphics[height=1em]{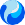}}}WorldPlay2 & \phantom{.}27B & \phantom{0}\textbf{8.11} & 18.37 & 53.97 & 1.05 & 2.52 & \phantom{0}\textbf{7.73} & \phantom{0}\textbf{4.75} & 12.37 & \textbf{54.01} & \textbf{69.83} & \phantom{0}\textbf{8.41} & \phantom{0}\textbf{4.34} & \phantom{0}3.43 & \phantom{0}4.18 & 49.23 \\
\makebox[1.3em][l]{\raisebox{-0.17em}{\includegraphics[height=1em]{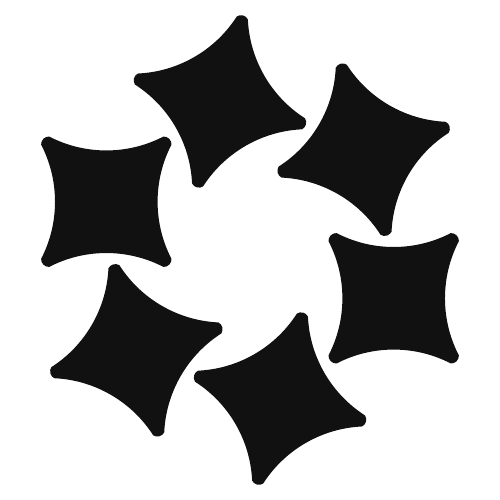}}}Zing-0.5 & \phantom{0.}5B & \phantom{0}\underline{1.30} & 14.87 & 39.75 & 0.95 & \textbf{0.22} & \phantom{0}\underline{1.34} & \phantom{0}\underline{1.01} & 13.65 & 68.65 & 57.54 & 15.08 & 26.04 & \phantom{0}5.87 & \phantom{0}4.53 & 49.14 \\
\makebox[1.3em][l]{\raisebox{-0.17em}{\includegraphics[height=1em]{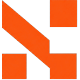}}}HelixWorld & \phantom{.}22B & \phantom{0}1.09 & \underline{10.43} & \underline{33.71} & \underline{0.78} & 0.64 & \phantom{0}1.30 & \phantom{0}0.64 & \phantom{0}\textbf{8.86} & \underline{57.34} & \underline{61.45} & 13.79 & 19.19 & \phantom{0}4.61 & \phantom{0}6.51 & 68.75 \\
\makebox[1.3em][l]{\raisebox{-0.17em}{\includegraphics[height=1em]{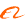}}}ABot-World-0 & \phantom{0.}5B & \phantom{0}0.02 & 12.60 & 35.67 & 0.88 & 1.34 & \phantom{0}0.04 & \phantom{0}0.03 & 20.54 & 71.06 & 61.14 & \phantom{0}\underline{9.42} & \underline{14.40} & \phantom{0}\underline{1.17} & \phantom{0}1.54 & 36.64 \\
\makebox[1.3em][l]{\raisebox{-0.17em}{\includegraphics[height=1em]{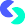}}}Matrix-Game 2.0 & 1.8B & \phantom{0}0.01 & \phantom{0}\textbf{6.03} & \textbf{28.23} & 0.83 & \underline{0.50} & \phantom{0}0.00 & \phantom{0}0.00 & \underline{10.84} & 81.54 & 51.95 & 10.57 & 24.42 & \phantom{0}\textbf{0.61} & \phantom{0}\underline{0.73} & \underline{11.21} \\
\makebox[1.3em][l]{\raisebox{-0.17em}{\includegraphics[height=1em]{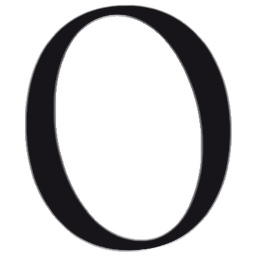}}}Waypoint-1.5 & \phantom{0.}1B & \phantom{0}0.00 & 27.30 & 44.43 & \textbf{0.47} & 1.24 & \phantom{0}0.00 & \phantom{0}0.00 & 29.78 & 84.28 & 53.07 & \phantom{0}9.43 & 21.36 & \phantom{0}2.51 & \phantom{0}\textbf{0.14} & \phantom{0}\textbf{4.65} \\
\Xhline{0.5pt}
\makebox[1.3em][l]{\raisebox{-0.17em}{\includegraphics[height=1em]{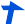}}}WorldCrafter & \phantom{.}14B & \textbf{61.41} & \phantom{0}\textbf{4.20} & \textbf{15.88} & \textbf{0.44} & \underline{0.42} & \textbf{60.56} & \textbf{36.13} & \textbf{11.38} & 42.63 & 66.49 & \phantom{0}9.59 & 14.83 & \phantom{0}4.15 & \phantom{0}8.62 & 68.04 \\
\makebox[1.3em][l]{\raisebox{-0.17em}{\includegraphics[height=1em]{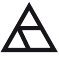}}}AlayaWorld & \phantom{.}22B & \underline{22.31} & 18.95 & 78.51 & 0.81 & 2.25 & \underline{22.26} & \phantom{0}3.20 & \underline{12.31} & 71.65 & 46.40 & 19.23 & 53.78 & \phantom{0}4.69 & \phantom{0}4.45 & 67.66 \\
\makebox[1.3em][l]{\raisebox{-0.17em}{\includegraphics[height=1em]{fig/icons/alaya.pdf}}}Alaya-EVOKE & \phantom{.}14B & 20.00 & 11.73 & 36.93 & 0.66 & 1.37 & 18.92 & \phantom{0}8.71 & 16.10 & \underline{35.80} & \textbf{77.05} & \phantom{0}\textbf{1.89} & \phantom{0}\textbf{0.17} & \phantom{0}3.74 & \phantom{0}6.15 & 45.40 \\
\makebox[1.3em][l]{\raisebox{-0.17em}{\includegraphics[height=1em]{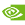}}}Lyra 2.0 & \phantom{.}14B & 13.80 & \phantom{0}6.59 & 17.76 & 0.50 & \textbf{0.39} & 12.93 & \phantom{0}\underline{9.15} & 14.00 & 57.66 & 62.18 & 13.92 & 22.14 & \phantom{0}9.40 & 52.83 & 63.74 \\
\makebox[1.3em][l]{\raisebox{-0.17em}{\includegraphics[height=1em]{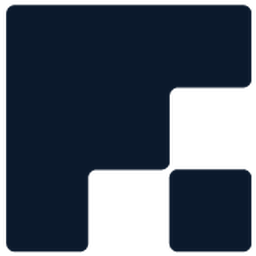}}}Matrix-Game 3.5 & \phantom{0.}5B & \phantom{0}1.42 & \phantom{0}9.25 & 59.74 & 0.87 & 2.32 & \phantom{0}1.17 & \phantom{0}1.04 & 26.39 & 76.84 & 49.30 & 16.34 & 40.11 & 18.35 & 16.30 & 33.02 \\
\makebox[1.3em][l]{\raisebox{-0.17em}{\includegraphics[height=1em]{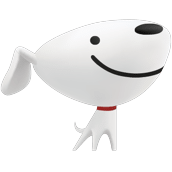}}}Echo-WM & \phantom{.}22B & \phantom{0}0.62 & \phantom{0}\underline{6.01} & 41.27 & 0.71 & 1.05 & \phantom{0}1.20 & \phantom{0}0.28 & 15.48 & \textbf{29.96} & \underline{72.39} & \phantom{0}\underline{4.77} & \phantom{0}\underline{3.16} & \phantom{0}5.38 & \phantom{0}5.51 & 65.29 \\
\makebox[1.3em][l]{\raisebox{-0.17em}{\includegraphics[height=1em]{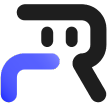}}}LingBot-World 2.0 & \phantom{.}14B & \phantom{0}0.28 & \phantom{0}9.60 & \underline{16.89} & \underline{0.49} & 0.60 & \phantom{0}0.75 & \phantom{0}0.67 & 14.95 & 62.67 & 67.64 & 10.39 & \phantom{0}4.55 & \phantom{0}5.76 & \phantom{0}5.92 & 64.88 \\
\makebox[1.3em][l]{\raisebox{-0.17em}{\includegraphics[height=1em]{fig/icons/nvidia.pdf}}}SANA-WM & 2.6B & \phantom{0}0.04 & \phantom{0}7.92 & 31.09 & 0.70 & 0.62 & \phantom{0}0.03 & \phantom{0}0.03 & 21.50 & 68.66 & 62.57 & \phantom{0}8.79 & \phantom{0}4.81 & \phantom{0}2.31 & \phantom{0}3.40 & 49.97 \\
\makebox[1.3em][l]{\raisebox{-0.17em}{\includegraphics[height=1em]{fig/icons/alibaba.pdf}}}DreamX-World & \phantom{0.}5B & \phantom{0}0.00 & 14.74 & 34.00 & 0.70 & 0.75 & \phantom{0}0.05 & \phantom{0}0.05 & 13.83 & 46.83 & 52.54 & 32.70 & 29.66 & \phantom{0}3.06 & \phantom{0}2.32 & 42.41 \\
\makebox[1.3em][l]{\raisebox{-0.17em}{\includegraphics[height=1em]{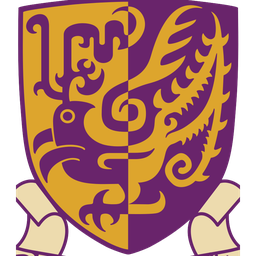}}}SolarWM & \phantom{0.}5B & \phantom{0}0.00 & 16.12 & 72.44 & 0.86 & 2.50 & \phantom{0}0.00 & \phantom{0}0.00 & 20.13 & 81.27 & 29.49 & 28.82 & 70.47 & \phantom{0}\textbf{1.38} & \phantom{0}\textbf{1.11} & \underline{31.68} \\
\makebox[1.3em][l]{\raisebox{-0.17em}{\includegraphics[height=1em]{fig/icons/robbyant.png}}}LingBot-World 2.0 & 1.3B & \phantom{0}\llap{-}0.57 & 17.40 & 22.85 & 0.50 & 0.68 & \phantom{0}0.86 & \phantom{0}0.11 & 12.75 & 63.99 & 62.76 & 11.84 & \phantom{0}8.48 & \phantom{0}\underline{1.86} & \phantom{0}\underline{2.10} & \textbf{16.55} \\
\Xhline{0.8pt}
\end{fittab}
\end{table*}

\subsection{Main Results}
\label{sec:main}

\Cref{tab:main} ranks models within each conditioning regime by Revisit Excess, demonstrating that precise local camera execution and long-horizon scheduled-view recovery constitute largely orthogonal capabilities.

\noindent\textbf{Control Fidelity.}
Among pose-conditioned models, WorldCrafter consistently leads across rotation and translation, with the lowest RRE of all 17 models at $4.20^\circ$ and an RTE of $15.88^\circ$.
For action-conditioned systems, Matrix-Game 2.0 achieves the lowest rotation and translation errors at $6.03^\circ$ and $28.23^\circ$.
Speed and Idle expose errors that RRE and RTE miss. Speed correlates with RTE at only 0.60 across the 17 models, and WorldPlay2 has the worst Speed at 1.05, misjudging the relative pace of adjacent walks by about a factor of 2. Idle ranges from $0.22^\circ$ per second for Zing-0.5 to $2.52^\circ$ for WorldPlay2, so a model can follow turns yet keep rotating when told to stand still.

\noindent\textbf{World Consistency.}
WorldCrafter also leads the pose-conditioned group in revisits, whereas WorldPlay2 dominates revisit retention and excess among action-conditioned systems.
Notably, \nNSuccessBelowTen models fail to achieve even 10\% session-averaged Revisit Success. This failure mode persists even in models with low trajectory rotation errors, such as Matrix-Game 2.0 and Echo-WM.
Revisit Excess, Labeled View in \Cref{tab:calibrated} in the appendix and Closed capture place recovery, viewpoint precision and pose closure respectively.
Enforcing simultaneous pose closure preserves WorldCrafter's top ranking at 36.13\%, but causes AlayaWorld to plummet from 22.26\% to 3.20\%, falling behind Lyra 2.0 and Alaya-EVOKE.
Notably, AlayaWorld exhibits a translation error of 78.51$^\circ$, the highest among the top five models by Excess, mirroring the pathological failure mode of the oracle in \Cref{tab:validation} when forward translations are omitted. This indicates that many of its nominal appearance passes stem from turning in place toward the starting orientation rather than executing a verified physical return.
Local and long-range consistency also differ, as Geometry correlates with Excess at only $-0.37$ and HelixWorld has the best Geometry at 8.86 with an Excess of 1.09. Drift tracks recovery more closely, at $-0.59$ with Closed.

\noindent\textbf{Visual Quality.}
Quality ranges from 77.05 for Alaya-EVOKE to 29.49 for SolarWM, and its Spearman correlation of $-0.95$ with Collapse shows that low scores come from videos breaking down mid-session.
Quality is a poor proxy for memory, with a correlation of only 0.29 with Revisit Excess, as Echo-WM has the second highest Quality but an Excess of only 0.62.
Degradation correlates with Collapse at 0.90 and DreamX-World degrades most. The Static Baseline scores 76.38 on Quality by never changing its frame, so Quality must be read with control and revisit.

\noindent\textbf{Efficiency.}
Revisit ability currently comes at a high compute cost, as all 5 models with Excess above 5 need at least 3.43\,s of compute per generated second and 45\,GB of GPU memory.
Only Matrix-Game 2.0 runs faster than real time. Latency correlates with Runtime at 0.84, and among these 5 models it ranges from 4.18\,s for WorldPlay2 to 52.83\,s for Lyra 2.0, so none responds to a new command within a second, as \Cref{sec:efficiency} in the appendix details.

\noindent\textbf{Restarts under Released Defaults.}
As evaluated, 8 models stop between 150\,s and 512\,s.
We continue them from their last frame, and across the \nNAcrossPairs reached model--pair observations that span a restart, revisit success is at most 0.4\% for Lyra 2.0 and below 0.1\% for every other model, far below their within-segment rates in \Cref{tab:split} in the appendix.
A restart keeps no earlier view, so this result reflects the released configurations rather than an inherent limit of the architectures.

\subsection{Within-Session Change in Measured Control}
\label{sec:long}

\begin{figure*}[!tbp]
\centering
\includegraphics[width=\linewidth]{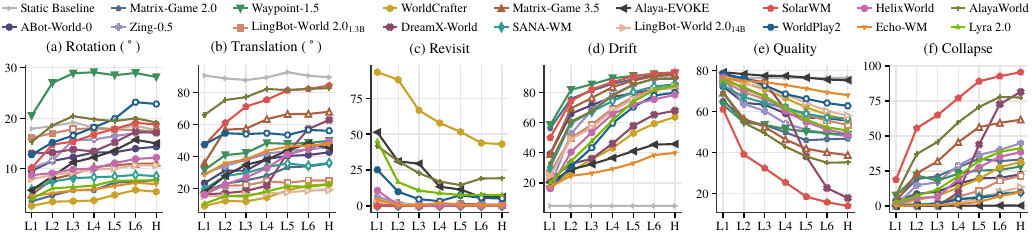}
\caption{Performance Across Duration Tiers on All \nNMain Sessions. Hollow markers indicate tiers beyond a model's native inference limit, completed through restarts. Revisit and Quality are higher-better, and the others lower-better.}
\label{fig:decay}
\end{figure*}

Because duration tiers in \Cref{fig:decay} use different scripts, \Cref{tab:decaymatched} compares the first and last 10 minutes of each hour session by matching 10\,s segments with identical commanded motion.
Among the 9 continuous-hour models, 6 show a significant increase in RRE after Holm correction, and the increase holds for all 6 when poses are estimated with VGGT~\cite{wang2025vggt}. DreamX-World shows the largest increase, $4.88^\circ$, almost entirely because its frames lose sharpness.
\begin{table*}[!tbp]
\centering
\caption{\textbf{Command-Matched RRE.} First and last 10 minutes of hour sessions with both estimators on 43 shared sessions, lower is better.}
\label{tab:decaymatched}
\renewcommand{\arraystretch}{1.02}
\footnotesize
\begin{fittab}{\textwidth}{l|c|cc|cc|c|cc}
\Xhline{0.8pt}
Model & Sessions & Early & Late & Change & 95\% CI & Subset & DA3 on Subset & VGGT on Subset \\
\midrule
\makebox[1.3em][l]{\raisebox{-0.17em}{\includegraphics[height=1em]{fig/icons/alibaba.pdf}}}ABot-World-0 & 120 & 12.85 & 14.90 & \llap{+}2.05 & [+1.06, +3.17] & 43 & \llap{+}2.51 [+0.86, +4.31] & \llap{+}1.60 [+0.56, \phantom{0}+2.71] \\
\makebox[1.3em][l]{\raisebox{-0.17em}{\includegraphics[height=1em]{fig/icons/overworld.png}}}Waypoint-1.5 & 120 & 27.45 & 28.10 & \llap{+}0.66 & [-0.79, +2.15] & 43 & \llap{+}0.27 [-2.57, +3.66] & \llap{-}1.58 [-4.40, \phantom{0}+1.05] \\
\makebox[1.3em][l]{\raisebox{-0.17em}{\includegraphics[height=1em]{fig/icons/tencent.pdf}}}WorldCrafter & 120 & \phantom{0}4.39 & \phantom{0}5.29 & \llap{+}0.91 & [+0.12, +1.72] & 43 & \llap{+}1.32 [-0.38, +3.06] & \llap{+}1.66 [+0.04, \phantom{0}+3.34] \\
\makebox[1.3em][l]{\raisebox{-0.17em}{\includegraphics[height=1em]{fig/icons/alibaba.pdf}}}DreamX-World & 120 & 13.17 & 18.04 & \llap{+}4.88 & [+4.27, +5.51] & 43 & \llap{+}5.47 [+4.32, +6.69] & \llap{+}5.01 [+3.91, \phantom{0}+6.24] \\
\makebox[1.3em][l]{\raisebox{-0.17em}{\includegraphics[height=1em]{fig/icons/alaya.pdf}}}Alaya-EVOKE & 120 & 12.59 & 14.95 & \llap{+}2.35 & [+1.28, +3.45] & 43 & \llap{+}2.44 [+0.45, +4.52] & \llap{+}2.43 [+0.85, \phantom{0}+4.09] \\
\makebox[1.3em][l]{\raisebox{-0.17em}{\includegraphics[height=1em]{fig/icons/cuhk.png}}}SolarWM & 120 & 16.68 & 19.22 & \llap{+}2.54 & [+1.91, +3.18] & 43 & \llap{+}3.15 [+2.08, +4.30] & \llap{+}8.86 [+5.16, +13.05] \\
\makebox[1.3em][l]{\raisebox{-0.17em}{\includegraphics[height=1em]{fig/icons/helix.png}}}HelixWorld & 120 & 10.25 & 12.13 & \llap{+}1.87 & [+1.16, +2.60] & 43 & \llap{+}1.22 [+0.26, +2.38] & \llap{+}1.43 [+0.42, \phantom{0}+2.53] \\
\makebox[1.3em][l]{\raisebox{-0.17em}{\includegraphics[height=1em]{fig/icons/jd.png}}}Echo-WM & 120 & \phantom{0}5.67 & \phantom{0}7.04 & \llap{+}1.37 & [+0.88, +1.93] & 43 & \llap{+}0.82 [+0.14, +1.51] & \llap{+}0.85 [+0.19, \phantom{0}+1.49] \\
\makebox[1.3em][l]{\raisebox{-0.17em}{\includegraphics[height=1em]{fig/icons/alaya.pdf}}}AlayaWorld & 120 & 19.18 & 18.79 & \llap{-}0.40 & [-1.15, +0.43] & 43 & \llap{-}0.42 [-1.85, +0.97] & \llap{-}0.08 [-1.30, \phantom{0}+1.11] \\
\Xhline{0.8pt}
\end{fittab}
\vspace{-1.6mm}
\end{table*}

Image degradation alone can raise measured error. On a rendered world with known poses, progressive blur raises matched RRE by $2.85^\circ$.
On each model's own frames, a known homography pan raises the error by at most $0.44^\circ$ except for DreamX-World, and matching early sharpness to late sharpness explains $4.59^\circ$ of its increase and at most $0.25^\circ$ for the others.
RAFT optical flow, which needs no pose estimate, confirms a late loss of turn direction for DreamX-World, SolarWM and HelixWorld, by 21.56, 10.47 and 7.23 points. For ABot-World-0, Alaya-EVOKE and Echo-WM, the increase appears only in pose error.

\subsection{Revisit Consistency}
\label{sec:time}

\Cref{tab:fairviews} in the appendix shows that the revisit ranking holds without the rotation threshold of the departure gate at a rank correlation of 1.00, and when scoring only the first 2 minutes at 0.95.
As shown in \Cref{fig:revisit} in the appendix, appearance mismatch at the endpoint is the most frequent failure for \nNDistanceMost models, while non-departure dominates DreamX-World, SolarWM and AlayaWorld.
In \Cref{tab:pairs} in the appendix, WorldCrafter, Alaya-EVOKE and AlayaWorld pass more often at input views than at generated views, while Lyra 2.0 passes more often at generated views.
The gap is largest for AlayaWorld, which passes 29.14\% of revisits at input views but only 1.53\% at generated views, and Alaya-EVOKE falls from 23.27\% to 10.61\%, whereas WorldCrafter keeps 57.84\% at generated views against 61.92\% at input views, recovering its own views almost as well as the input image.

\noindent\textbf{Elapsed Time for Short-Gap Revisits.}
A long rollout separates how long a model has been running from how long ago it saw a view.
Since a pose first visited late in the hour is rarely revisited within 30\,s of that visit, this analysis pairs consecutive visits instead. When we hold the gap under 30\,s and bin hour-tier pairs by the time of the earlier visit in \Cref{tab:strata} in the appendix, WorldCrafter passes every such pair in the first 10 minutes and 53.97\% after 30 minutes, a drop of $-31.25$ points $[-51.79, -11.72]$ from before minute 20 to after minute 40, and Alaya-EVOKE also drops.
Frame validity and departure also drop late, while the rater labels in \Cref{sec:validation} show a smaller drop.
Short prefixes partly predict the late revisit ranking in \Cref{tab:prefix} in the appendix, with a rank correlation of 0.42 between the first 2 minutes of an hour session and its second half, and WorldCrafter drops from 84.34\% to 45.76\%.

\noindent\textbf{Long Retention.}
Because every later visit is paired with the first visit to its pose, gaps over 10 minutes account for 4,157 of the 10,045 planned pairs and 29.25\% of the session-averaged score.
Every model loses most of its revisits as the gap grows in \Cref{tab:retention} in the appendix. WorldCrafter passes 82.52\% of pairs at 0.5 to 2 minutes, 40.08\% at 2 to 10 minutes and 19.39\% $[14.49, 24.91]$ beyond 10 minutes, and AlayaWorld and Alaya-EVOKE fall to 7.22\% and 2.55\% beyond 10 minutes.
With the measured pose also closed, WorldCrafter keeps 5.58\% beyond 10 minutes and every other model stays below 1\%. Pose estimates drift over an hour, so even the rendered oracle closes only 62.22\% of its hour-session returns and these Closed rates are lower bounds.
Echo-WM and HelixWorld pass at most 0.43\% of these pairs, and models with a native limit never pass because every such pair spans a restart.
On 400 random pairs over 10 minutes per model in \Cref{tab:longlabels} in the appendix, raters judge 76.00\% to be the same place and 26.00\% the same view for WorldCrafter, against 14.25\% and 0.00\% for Alaya-EVOKE and 5.00\% and 0.00\% for Echo-WM.

\noindent\textbf{Memory Retrieval Ablation.}
\Cref{tab:memory_ablation} in the appendix disables memory retrieval in Matrix-Game 3.0~\cite{wang2026matrixgame3} on 36 sessions up to 5 minutes, all within its native limit, which lowers Revisit Success from 3.44\% to 0.00\% for the released loop and from 5.31\% to 0.00\% for the 2\,s adapter.
Its departure rate stays at 99.83\%, so the loss comes from retrieval itself.

\subsection{What Hour Sessions Add}
\label{sec:hourvalue}

\Cref{fig:decay} shows that all models degrade as session duration increases. From the 1-minute tier to the hour tier, RRE, Drift, and Collapse increase while Quality decreases for all 17 models. Median Drift rises from 24.74 to 84.03, and median Collapse increases from 0.83\% to 31.37\%. Alaya-EVOKE and Echo-WM show the least degradation, maintaining Quality above 67 and Collapse below 10\% at 1 hour, whereas SolarWM and DreamX-World exhibit Collapse above 80\% in hour-long sessions.
Revisit Success at 1 minute and 1 hour has a correlation of 0.89, largely because 12 models remain below 1\% at 1 hour. Among the 5 models exceeding 5\%, the correlation drops to 0.60, with 3 of 10 pairwise rankings reversed. For example, Alaya-EVOKE leads AlayaWorld by 9.65 points at 1 minute but trails by 13.14 at 1 hour.
Under Closed, 2 of 15 pairwise rankings reverse among the 6 models exceeding 5\%. Lyra 2.0 and WorldPlay2 trail Alaya-EVOKE at one minute but surpass it at one hour, while AlayaWorld remains behind Alaya-EVOKE at 2.06\% against 3.34\%.
Restarts become apparent at the 3-minute tier, retention failures beyond 10 minutes at the 20-minute tier, and short-gap revisit decline, late-session RRE increases, and loss of turning direction at the one-hour tier.
Across three seeds on 44 sessions lasting up to 10 minutes, each model's rotation error has a standard deviation of at most $0.73^\circ$, while WorldCrafter, AlayaWorld, Alaya-EVOKE, and Lyra 2.0 consistently outperform the other models on revisit. 
\Cref{app:results} in the appendix provides the per-model results underlying these analyses.

\section{Conclusion}
\label{sec:conclusion}

We present \name, a benchmark evaluating interactive world models from one minute to one hour across 840 sessions and 17 models.
Through standardized navigation scripts, local motion estimation, and gated revisit evaluation, we assess sustained control and spatial consistency.
Eight models require restarts under their released configurations. Six of nine continuous-hour models exhibit increasing measured rotation error, and revisit success declines sharply over longer temporal gaps.
Short-horizon performance does not fully predict long-horizon behavior, highlighting the challenges of maintaining accurate control and recovering previously visited places over extended interactions.

\noindent\textbf{Limitations.}~\name focuses on camera navigation in synthesized static scenes, excluding dynamic environments and object interactions.
Appearance-based revisit metrics primarily measure place recovery rather than exact viewpoint or content preservation.
Geometric closure checks depend on estimated camera motion and remain sensitive to accumulated estimation errors.
Visual degradation can also affect measured control fidelity, while learned visual judges introduce additional uncertainty.
These limitations motivate more robust evaluation of spatial consistency and interaction in dynamic worlds.

\appendix
\flushbottom
\setlength{\textfloatsep}{20pt plus 2pt minus 4pt}
\setlength{\floatsep}{12pt plus 2pt minus 2pt}
\setlength{\intextsep}{12pt plus 2pt minus 2pt}
\renewcommand{\topfraction}{0.9}\renewcommand{\bottomfraction}{0.8}\renewcommand{\textfraction}{0.07}
\renewcommand{\floatpagefraction}{0.9}\renewcommand{\dbltopfraction}{0.9}\renewcommand{\dblfloatpagefraction}{0.9}
\setcounter{topnumber}{4}\setcounter{bottomnumber}{2}\setcounter{totalnumber}{6}\setcounter{dbltopnumber}{4}
\section{Dataset Details}
\label{app:dataset}

This section describes how we construct scenes and control scripts.
A shared control representation defines the commanded path, while session templates specify when the camera explores new areas or returns to a previous view.

\subsection{Session Roles}

\begin{figure*}[!bp]
\centering
\includegraphics[width=\textwidth]{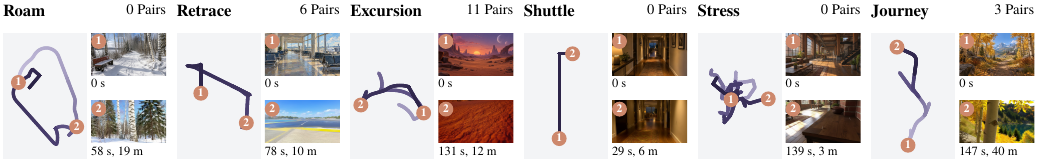}
\caption{\textbf{Session Types on 3-Minute Scripts.} Each panel shows the commanded path shaded from light at the start to dark at the end and the planned revisit count, which is 0 for the shuttle since it never turns $45^\circ$ away. WorldCrafter views at the start and at the farthest point of the path are marked 1 and 2 on the map with their timestamps and their distances from the starting point.}
\label{fig:sessions}
\end{figure*}

\Cref{fig:sessions} shows the commanded paths and sampled views of the 6 session roles.
\emph{Roam} tests continuous exploration without planned returns.
\emph{Retrace} explores for nearly half the session and rewinds the entire path, producing gaps up to almost the full session duration.
\emph{Excursion} repeatedly returns to the input view at increasing intervals, while \emph{Shuttle} repeats a short path and revisits its intermediate viewpoints.
\emph{Stress} alternates rapid control switches with immediate rewinds.
\emph{Journey} advances between new anchors and branches after partial retracing, so every revisit targets a generated view rather than the input view.

\subsection{Session Generation}
\label{app:sessions}

\noindent\textbf{Controls.}
A control vector has 5 components, namely forward, sideways and vertical translation along with yaw and pitch rates, each scaled by a real factor in $[-1,1]$ of its canonical magnitude.
Canonical translation moves at 1 unit per second along the current heading, while canonical yaw and pitch rotate at $15^\circ$ per second.
Translation follows the horizontal heading alone, so pitching upward does not raise the camera and no session translates vertically.
While sessions use continuous speeds and angular rates, 13 unit controls form the discrete keyboard vocabulary, consisting of \texttt{noop}, \texttt{W}, \texttt{S}, \texttt{A}, \texttt{D}, \texttt{left}, \texttt{right}, \texttt{up}, \texttt{down} and 4 combined walking-and-turning actions.
Because each held control maintains a constant linear velocity and turn rate, trajectories including circular arcs can be integrated in closed form.
Session generators, model adapters and evaluation metrics all share a single control definition and reject unknown commands.

\noindent\textbf{Exploration.}
The exploration generator samples motion primitives using fixed weights and continuous speed scales.
Walks of 2 to 10\,s have weight 3, with 15\% extended into cruises of 15 to 30\,s, circular arcs of 2 to 8\,s have weight 2, and in-place turns of $20^\circ$ to $120^\circ$ have weight 1.5.
Orbits around a fixed point, sideways glances while walking, pitch tilts of $10^\circ$ to $30^\circ$ and back, and speed ramps in 0.5\,s steps each have weight 1, whereas strafes of 1.5 to 4\,s have weight 0.7, backward walks of 2 to 5\,s have weight 0.5, and pauses have weight 0.3.
Speeds and angular rates are sampled uniformly between 0.4 and 1 of the canonical magnitude, except for orbits, which strafe at 0.4 to 0.8 and turn at the rate needed to keep a target point 2 to 6 units away centered in view.
Turn and tilt angles are approximate because durations are rounded to the 0.5\,s grid, and any primitive that exceeds the remaining exploration budget is truncated.
Consecutive draws never repeat the same primitive, and rewinding a path applies the inverse of each control in reverse order, so the camera retraces its path.

\noindent\textbf{Free Space.}
Obstacle avoidance constrains exploration trajectories to the free space visible in the first frame.
For each image column of the first frame, the clearance is the shortest horizontal distance in UniDepthV2~\cite{piccinelli2025unidepthv2} metric depth among pixels between 10\% of the image height above the horizon row and 2\% below it, capturing obstacles ahead while ignoring the ground plane.
Walking remains within 1.5 times the starting median clearance, clamped between 4 and 25\,m, and stays at least 0.5\,m in front of the nearest visible obstacle when checked every 0.1\,s along the path.
Journey scripts are exempt because they deliberately leave the area visible in the first frame.
Between a sampled primitive and its left-right mirror, the generator selects whichever trajectory fits and leaves greater clearance ahead.
When neither fits, the generator either lowers the speed to the minimum drawn value or prepends the smallest turn in $15^\circ$ increments, such as $15^\circ$ or $30^\circ$, that clears the obstacle, redrawing the primitive if no adjustment succeeds.
Sampled turns are skipped until any obstacle-avoidance turns are offset, and after 20 failed draws the camera turns in place.

\noindent\textbf{Open Exploration and Retracing.}
Every session starts with a hold of at least 2\,s and follows one of the structured temporal templates.
\emph{Roam} alternates open exploration blocks with 2\,s holds.
\emph{Retrace} explores for $(T-6)/2$ seconds of a $T$-second session, rewinds the entire path, and ends with a 4\,s hold.

\noindent\textbf{Excursion Schedule.}
\emph{Excursion} returns to the anchor view at checkpoints separated by 14, 14 and 30\,s in L1, 14, 28, 46 and 90\,s in L2, 28, 30, 60, 60 and 120\,s in L3, 28, 30, 60, 120, 60 and 300\,s in L4, 28, 30, 60, 120, 300 and 660\,s in L5, 28, 30, 60, 120, 300, 600 and 1260\,s in L6, and 28, 30, 60, 120, 300, 600, 1200 and 1260\,s in H.
Each excursion interval ends with a 2\,s hold at the anchor, preceded with equal probability by either an exploration-and-rewind block or a look-away block.
A look-away block samples a yaw turn of $60^\circ$ to $180^\circ$, or with probability 1/5 a pitch tilt of $20^\circ$ to $30^\circ$, and shortens the rotation if needed so the camera holds for at least 1\,s before returning.
\noindent\textbf{Repeated Paths and Rapid Controls.}
\emph{Shuttle} samples a single exploration path of 8 to 15 whole seconds and traverses it back and forth throughout the session, pausing for 2\,s at the anchor after each lap and extending the initial hold to match the tier duration.
\emph{Stress} repeats 7\,s bursts of 0.5 to 1.5\,s controls, each combining 1 or 2 forward, sideways, yaw or pitch components at 0.5 to 1 of the canonical magnitude, followed by an exact rewind and a hold.
Any stress control that would leave the free space reverses direction, and the initial hold is extended to match the tier duration just as in shuttle sessions.

\noindent\textbf{Journeys.}
Journey scripts move from anchor to anchor away from the initial frame.
At half of the anchors, they turn away and back, partially retracing the path before branching off in a new direction.
All planned revisits therefore target generated views, and 1-hour scripts reach a median distance of 682\,m from the start.
This complements excursions, which trace ever wider loops that return to the input view after up to 21 minutes in the hour tier.

\noindent\textbf{Calibration Clips.}
The L0 set contains \nNScenes calibration clips, with \nNMainPerTier per scene category, to measure native control gains on isolated single-axis and combined actions.
Each L0 clip isolates 1 of the 12 active unit controls between 2 holds of 2\,s.
It holds \texttt{W}, \texttt{S}, \texttt{A}, \texttt{D}, \texttt{left}, \texttt{right} or 1 of the 4 combined actions for 6\,s, or \texttt{up} or \texttt{down} for 2\,s so the view stays within $30^\circ$ of the horizon.
\subsection{Scenes}
\label{app:scenes}

The scene categories are forest, mountain and desert, waterside, city street, town and countryside, residential interior, public interior, industrial and workspace, underground, and fantasy and science fiction.
We generated \nNScenesBuilt candidates, \nNScenesPerCategory per category, of which \nNPhotoPerCategory are photorealistic and \nNStylizedPerCategory are stylized.
Each category provides \nNMainPerTier benchmark scenes, comprising \nNSharedPerCategory shared scenes with \nNSharedPhotoPerCategory photorealistic and \nNSharedPhotoPerCategory stylized, plus \nNJourneyPerCategory journey scenes.

\begin{figure*}[!tbp]
\centering
\includegraphics[width=\linewidth]{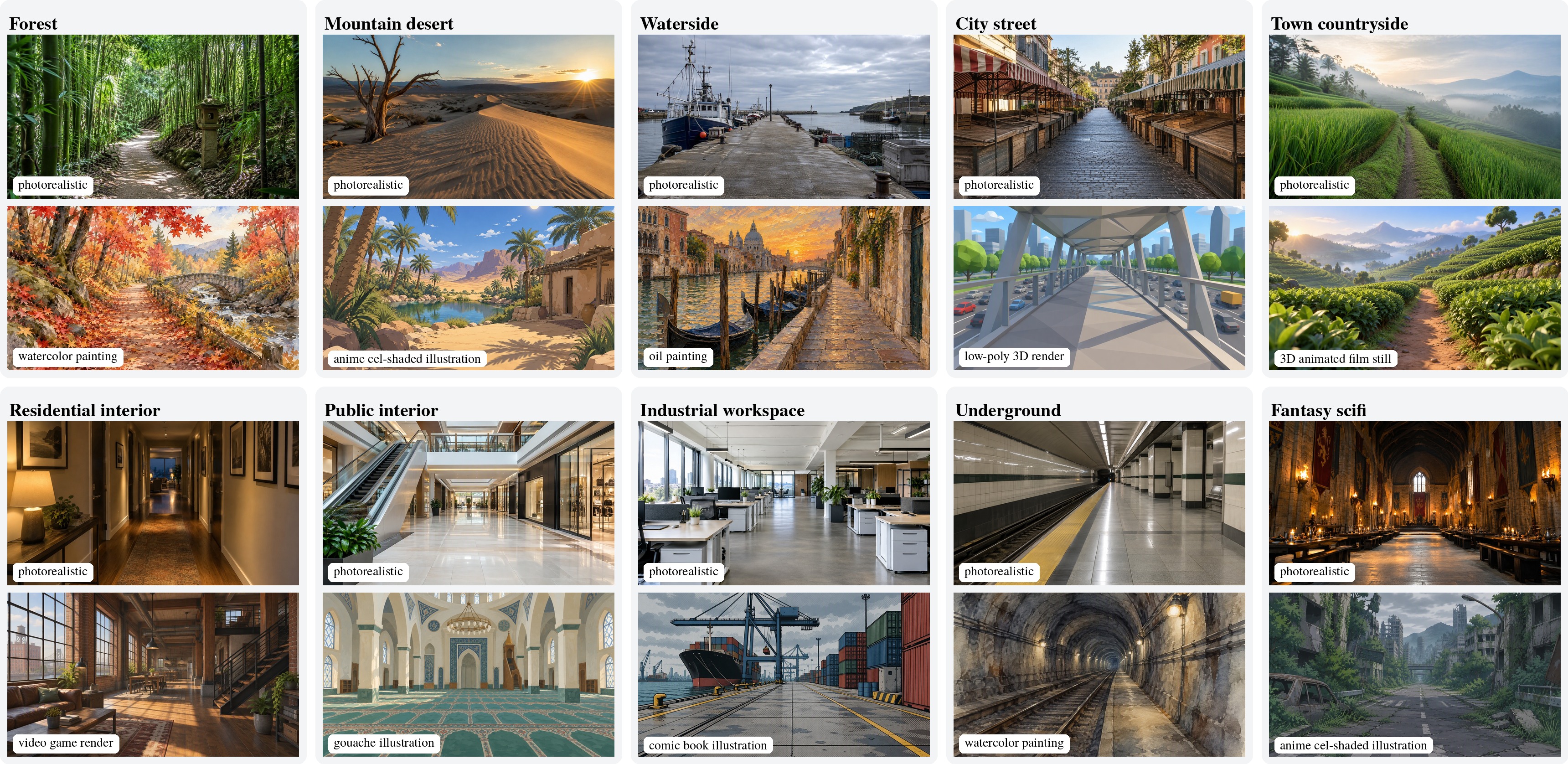}
\caption{Example First Frames of \name. Each scene category shows a photorealistic example in the top row and a stylized example in the bottom row.}
\label{fig:scenes}
\end{figure*}

\begin{figure*}[!tbp]
\centering
\includegraphics[width=\linewidth]{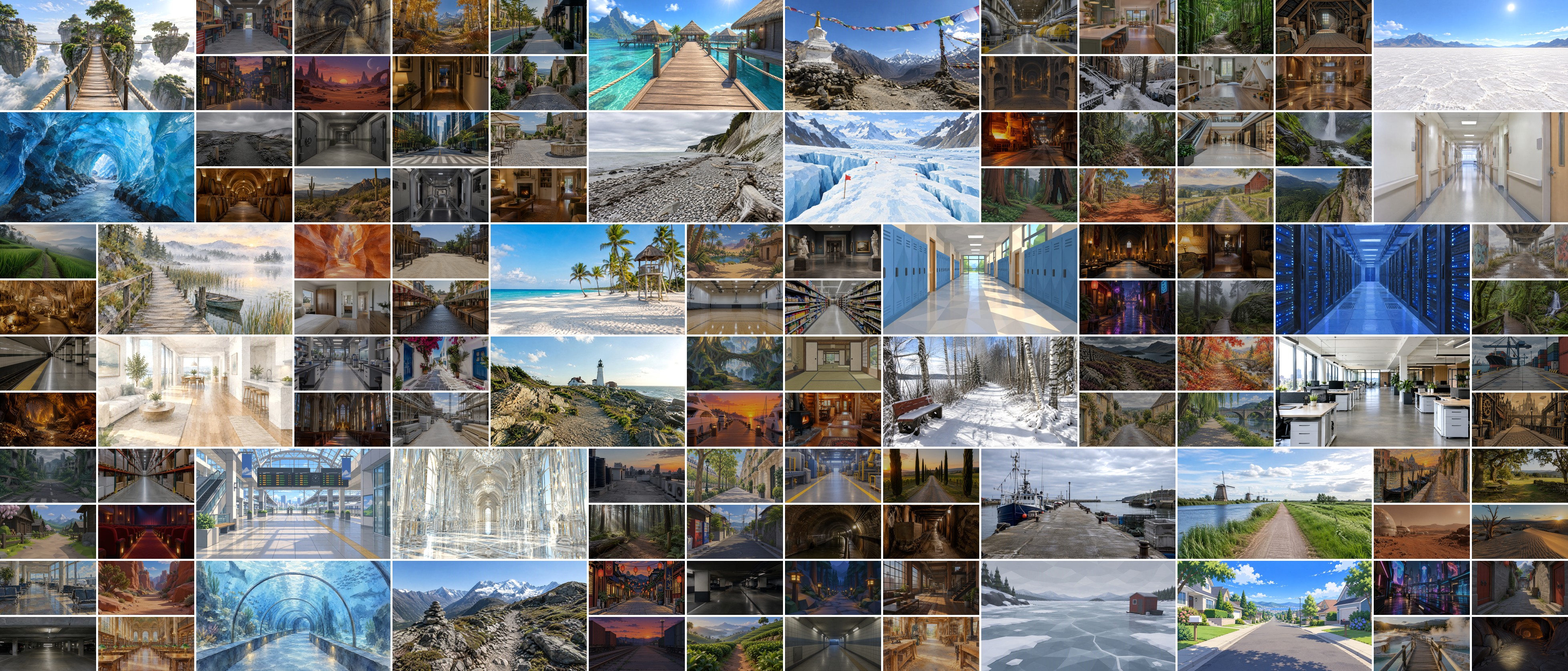}
\caption{All \nNScenes Scenes of \name. Each tile is the first frame of one scene and of every session that starts there, and the 24 large tiles trace a W.}
\label{fig:wgallery}
\end{figure*}

First frames are generated at $1536\times1024$ using the OpenAI gpt-image-2.5 image model and center-cropped to $1280\times720$, and we release all prompts with the scenes.
We manually reviewed all \nNScenesBuilt candidates and rejected images with people, text, blocked walkways, non-eye-level viewpoints, or stylized prompts that rendered photorealistically.
The horizontal fields of view estimated by Depth Anything 3~\cite{lin2025da3} range from $50^\circ$ to $102^\circ$, with a median of $75^\circ$.
\Cref{fig:wgallery} shows the first frames of all \nNScenes scenes, \Cref{fig:scenes} shows example first frames across categories, and \Cref{tab:composition} summarizes the dataset composition.

\noindent\textbf{Tier Assignment.}
Each of the \nNScenesShared shared scenes appears once in every tier.
A Latin square assigns session types so that each category-by-tier cell contains each shared type twice and each shared scene covers all 5 types across tiers.
Journey scenes also appear once per tier and keep their session role.
This keeps session counts balanced across types and duration tiers without reusing the same script for a scene at every duration.

\noindent\textbf{Revisit Distribution.}
Planned pair counts range from \nNPairsTierMin to \nNPairsTierMax per tier, with most pairs coming from shuttle sessions and none from roam.
A shuttle path whose turns never reach $45^\circ$ produces no planned pairs under the departure condition.
The maximum gap grows from \nGapMaxOne in L1 to \nGapMaxHour in H, where \nGapOverTwoHour\% of pairs exceed 2 minutes.
Across all tiers, \nNPairsOverTwo pairs exceed 2 minutes and \nNPairsOverTen exceed 10 minutes.
Among excursion pairs, \nPairsExcursionLeft\% turn beyond the initial field of view, while \nPairsStressInput\% of stress pairs return to the input frame.
All journey pairs target views generated after leaving the initial frame.
\noindent\textbf{Public Release.}
We release the scene images, text prompts, session scripts, model adapters, measurement and scoring code, per-session evaluation records and generated videos of all models.

\begin{table}[!tbp]
\centering
\caption{Composition of \name. All 120 scenes appear in every tier, 100 shared by 5 session types and 20 for journeys.}
\label{tab:composition}
\renewcommand{\arraystretch}{1.1}
\small
\begin{fittab}{\linewidth}{l|cccc}
\Xhline{0.8pt}
Tier & Length & Sessions & Per Type & Video \\
\midrule
L1 & 1 min & 120 & 20 & 2.0 h \\
L2 & 3 min & 120 & 20 & 6.0 h \\
L3 & 5 min & 120 & 20 & 10.0 h \\
L4 & 10 min & 120 & 20 & 20.0 h \\
L5 & 20 min & 120 & 20 & 40.0 h \\
L6 & 40 min & 120 & 20 & 80.0 h \\
H & 60 min & 120 & 20 & 120.0 h \\
\Xhline{0.5pt}
All tiers & & 840 & 140 & 278.0 h \\
L0 calibration & 6--10 s & 120 & & 0.3 h \\
\Xhline{0.8pt}
\end{fittab}
\end{table}

\section{Metric Definitions}
\label{app:metrics}

\subsection{Metric Quick Reference}
\label{app:metricref}

\begin{figure*}[!tbp]
\centering
\includegraphics[width=\linewidth]{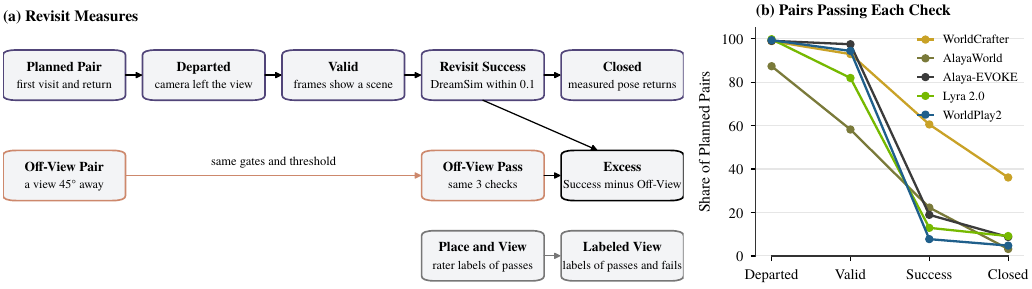}
\caption{How the Revisit Measures Nest. (a) The checks behind Revisit Success and Closed, the off-view pair behind Excess and the rater labels behind Place, View and Labeled View. (b) Share of all planned pairs that pass each successive check for the 5 models with the largest Excess.}
\label{fig:metricguide}
\end{figure*}

\Cref{tab:glossary} indexes every measure reported in the main text and this appendix, and each entry of its Detail column links to the subsection that defines the measure.
\Cref{fig:metricguide} shows how the revisit measures nest, from a planned pair through the departure, validity and appearance checks to Closed, together with the off-view pair behind Excess and the rater labels behind Place, View and Labeled View.
Its right panel shows that 4 of these 5 models depart with valid frames on over 80\% of planned pairs, so the appearance check decides most of their score, whereas AlayaWorld~\cite{team2026alayaworld} keeps valid frames on only 58.21\% and keeps 3.20\% of pairs once the pose must close.
\Cref{tab:protocol} lists their constants.
\begin{table*}[!tbp]
\centering
\caption{Metric Quick Reference. Pose measures read camera motion estimated from the video, Vision measures compare frames with frozen vision models, Judge measures query a multimodal judge, Raters measures come from a blinded rater panel, and Detail links to the definition of each measure.}
\label{tab:glossary}
\renewcommand{\arraystretch}{1.1}
\footnotesize\setlength{\tabcolsep}{4pt}
\begin{tabular*}{\textwidth}{@{\extracolsep{\fill}}llllr@{}}
\Xhline{0.8pt}
Dimension & Measure & Method & Tool or Model & Detail \\
\midrule
\multirow{5}{*}{Control Fidelity} & RRE & Pose & Depth Anything 3 & \Cref{app:m-rre} \\
 & RTE & Pose & Depth Anything 3 & \Cref{app:m-rre} \\
 & Speed & Pose & Depth Anything 3 & \Cref{app:m-speed} \\
 & Idle & Pose & Depth Anything 3 & \Cref{app:m-idle} \\
 & Motion Accuracy & Pose & Depth Anything 3 with calibrated gains & \Cref{app:m-acc} \\
\Xhline{0.5pt}
\multirow{11}{*}{World Consistency} & Revisit Success & Vision & DINOv2 gates and DreamSim & \Cref{app:m-success} \\
 & Closed & Pose and Vision & Depth Anything 3 and DreamSim & \Cref{app:m-closed} \\
 & Revisit Excess & Vision & DINOv2 gates and DreamSim & \Cref{app:m-excess} \\
 & Return and Off-View & Vision & DINOv2 gates and DreamSim & \Cref{app:m-excess} \\
 & Pass & Vision & DINOv2 gates and DreamSim & \Cref{app:m-pass} \\
 & Verified & Geometry & SIFT epipolar fit & \Cref{app:m-pass} \\
 & Place and View & Raters & 6-rater panel & \Cref{app:m-labels} \\
 & Labeled View & Raters & 6-rater panel & \Cref{app:m-labels} \\
 & Orient., Match and Joint & Pose and Vision & Depth Anything 3 and DreamSim & \Cref{app:m-stages} \\
 & Geometry & Vision & MEt3R & \Cref{app:m-geometry} \\
 & Drift & Judge & d3-mini & \Cref{app:m-drift} \\
\Xhline{0.5pt}
\multirow{3}{*}{Visual Quality} & Quality & Judge & d3-mini & \Cref{app:m-quality} \\
 & Degradation & Judge & d3-mini & \Cref{app:m-quality} \\
 & Collapse & Judge & d3-mini & \Cref{app:m-quality} \\
\Xhline{0.5pt}
Efficiency & Runtime, Latency and Memory & Profiling & 1 H800 GPU & \Cref{app:m-runtime} \\
\Xhline{0.5pt}
\multirow{2}{*}{Diagnostics} & Sharpness Alone and Remainder & Pose & Depth Anything 3 on blurred frames & \Cref{app:m-sharp} \\
 & Overall & Aggregate & min-max normalization & \Cref{app:m-overall} \\
\Xhline{0.8pt}
\end{tabular*}
\end{table*}

\begin{table*}[!tbp]
\centering
\caption{Protocol Constants of the Released Scoring Code.}
\label{tab:protocol}
\renewcommand{\arraystretch}{1.1}
\small
\begin{fittab}{\textwidth}{l|>{\raggedright\arraybackslash}m{0.8\textwidth}}
\Xhline{0.8pt}
Item & Definition \\
\midrule
Command grid & controls change on the 0.5 s grid and are scored in 0.5 s steps. Each component is a real multiple in $[-1,1]$ of 1 unit per second or 15$^\circ$ per second \\
Pose & Depth Anything 3 (DA3-GIANT-1.1), frames at 2 Hz resized to width 504, windows of 9 frames \\
Correct step & rotation error $\le\max(3^\circ, 30\%\cdot$command$)$ per second. When walking, direction cosine $\ge 0.7$ and speed $\ge 0.3\times$ calibrated. When not walking, speed $\le 0.15\times$ calibrated \\
Idle drift & mean rotation error in degrees per second over the generated steps that command a hold \\
Revisit pair & the first visit to a commanded pose and each later visit, at least 5 s apart, with the commanded view $\ge 45^\circ$ away for two consecutive seconds in between. Nested pairs are dropped. At most 48 per session, spread over gaps \\
Departed & measured rotation away from the first visit $\ge 30^\circ$, and covisibility with that view $\le 0.2$ at both seconds of at least one valid judged window, inspecting up to 16 windows in order of furthest commanded turn \\
Orientation closed & measured rotation between the two visits $\le 20^\circ$, from the chained local estimates, a diagnostic outside the score \\
Valid & mean DINOv2 patch self-similarity of each frame $< 0.45$ \\
Success & departed, both frames valid, and DreamSim 0.2.1 (default ensemble) distance $\le 0.1$. Unreached pairs fail \\
Drift & mean d3-mini probability of a change in place or style relative to the initial image on 10 s segments starting every 30 s, sampled at 2 fps and resized to width 448, scaled by 100 \\
Quality & d3-mini normalized expected five-level rating on 10 s segments starting every 30 s at 2 fps and width 448. Degradation is the mean of the segments starting in the first fifth of the span of segment starts minus that of the last fifth, and both are scaled by 100 \\
Stability & collapse rate is the share of scored segments whose d3-mini probability of no coherent recognizable place exceeds 0.7, scaled by 100 and separate from the DINOv2 frame validity check. Geometric consistency is the MEt3R (MASt3R, FeatUp DINO) distance of up to two 0.5 s pairs per segment over commanded and measured motion ($\ge 2^\circ$ per second turn or $\ge 0.3\times$ calibrated walking speed) with both frames valid, scored as 1 below 30\% overlap and scaled by 100 \\
Efficiency & each model alone on one H800 over five one-minute sessions. RTF, 95th percentile chunk compute time and peak GPU memory \\
Seeds & session scripts from a fixed seed per session. Generation and calibration with seed 0 \\
\Xhline{0.8pt}
\end{fittab}
\end{table*}

\subsection{Control Fidelity}
\label{app:m-control}

The control measures compare measured camera motion with the commanded trajectory. They separate uncalibrated segment errors, which enter the main tables, from calibrated step accuracy, which serves the diagnostics.

\subsubsection{Motion Measurement}
\label{app:m-motion}
We use Depth Anything 3~\cite{lin2025da3} with the DA3-GIANT-1.1 checkpoint to estimate camera poses from frames resized to a width of 504 pixels, and we use L0 clips to calibrate model-specific motion rates.
Frames are sampled at 2\,Hz and estimated in 4-second windows of 9 frames with shared endpoints, where each 0.5\,s step yields a relative rotation and a translation normalized by the median depth of the window.
RTE is computed on segments where the commanded displacement reaches at least one fifth of canonical full-speed travel.
L0 clips isolate single actions separated by 2-second holds.
For key-conditioned models, the yaw gain is the median ratio of measured to commanded yaw over pure turning steps in the L0 clips, the pitch gain is the corresponding median over pure tilting steps, and the walking speed is the median measured speed over pure translation steps.
Pose-conditioned models keep unit angular gains and calibrate only their walking speed.
Calibration assigns 1 gain per rotation axis across both directions because turning at different speeds in opposite directions prevents a model from closing a symmetric round trip, which we treat as a control failure rather than a calibration offset.
All calibration runs use seed 0 and are fixed before scoring any benchmark session.
The rendered oracle is calibrated with the same protocol, and all oracle failure variants use this oracle calibration.

\subsubsection{RRE and RTE}
\label{app:m-rre}
The measured relative motion of each 0.5\,s step is integrated from the commanded start pose within non-overlapping 10\,s segments, which bounds estimator drift.
RRE is the mean angle between the measured and commanded rotation over all steps of all segments and covers all 3 rotation axes.
RTE is the mean angle between the measured and commanded net displacement directions of each segment and scores steering rather than distance.
It covers segments whose commanded displacement reaches at least one fifth of canonical full-speed travel and assigns $90^\circ$ to a camera that does not move, so a model cannot lower RTE by standing still.
Both are reported in degrees and integrate the original commanded trajectory without gain calibration.

\subsubsection{Speed}
\label{app:m-speed}
Speed scores pacing, which RTE ignores.
For each pair of adjacent walks, it takes the ratio of their measured speeds and the ratio of their commanded speeds and reports the absolute $\log_2$ ratio between the 2.
Because both walks share the unknown scale of the monocular estimate, the scale cancels, and a model that walks at the commanded relative pace scores 0 regardless of its absolute speed.

\subsubsection{Idle}
\label{app:m-idle}
Idle measures unintended rotation when the command is to stay still.
For hold steps $\mathcal H$, Idle is $\frac{1}{|\mathcal H|\Delta}\sum_{k\in\mathcal H}\angle(\hat R_k,I)$, where $\hat R_k$ is the measured step rotation and $\Delta=0.5$\,s.
It is reported in degrees per second.

\subsubsection{Motion Accuracy}
\label{app:m-acc}
Memory ablation and temporal diagnostics use Motion Accuracy over the 0.5\,s steps defined in \Cref{sec:control-metric}.
Step $k$ is marked correct with $c_k=1$ if $\angle(\hat R_k,R_k)\le\max(1.5^\circ,\,0.3\,\omega_k\Delta)$ and if $\cos(\hat v_k,d_k)\ge0.7$ and $\|\hat v_k\|\ge0.3\,f_k v^\star$ during walking commands, or $\|\hat v_k\|\le0.15\,v^\star$ during non-walking commands, where $R_k$ and $\omega_k$ denote the expected rotation and turn rate at the calibrated gain of the model, $d_k$ is the commanded translation direction, and $f_k v^\star$ is the calibrated walking speed scaled by the commanded fraction of full speed.
The floor of $1.5^\circ$ over a $\Delta=0.5$\,s step equals the $3^\circ/\text{s}$ rate floor in \Cref{tab:protocol}.
\emph{Motion Accuracy} is the mean of $c_k$ across generated steps that command a turn, tilt, or walk.
Motion Accuracy in the appendix and diagnostic tables uses these calibrated angular gains, whereas RRE and RTE in \Cref{tab:main} integrate the original commanded trajectory without gain calibration.

\subsection{World Consistency}
\label{app:m-world}

\subsubsection{Revisit Pairing and Gates}
\label{app:m-gates}
Planned pairs are extracted on a 1\,s grid and join the first visit to each commanded pose with every later visit to it, so that a long gap is never split into shorter ones.
We retain the outer pair when pairs are nested and select at most 48 pairs per session across the gap range.
Departure requires chained measured rotations to reach $30^\circ$ from the first visit and the initial view to be out of sight for 2 consecutive valid sampled seconds.
We inspect up to 16 candidate windows ordered by how far the commanded view turns away.
Patch covisibility is the fraction of first-view DINOv2~\cite{oquab2024dinov2} patches that have mutual nearest matches with cosine similarity above 0.5 and agree with a RANSAC homography.
Comparisons with fewer than 8 matches remain unjudged.
Departure passes if covisibility is at most 0.2 at both seconds of any judged window.
Endpoint validity requires mean patch self-similarity below 0.45 in each frame, and appearance success requires a DreamSim~\cite{fu2023dreamsim} distance of at most 0.1 between the 2 endpoint frames.

\subsubsection{Revisit Success}
\label{app:m-success}
A planned pair succeeds when the camera departed between its 2 visits, both endpoint frames are valid and their DreamSim~\cite{fu2023dreamsim} distance is at most 0.1.
Unreached pairs, such as those after a session ends early, count as failures.
Revisit Success is the share of successful planned pairs within a session, averaged over all sessions with revisits, so long sessions with many pairs do not dominate the score.

\subsubsection{Closed}
\label{app:m-closed}
A model that ignores forward walks can still match the first view by turning back in place.
Closed therefore counts a successful pair only when the measured camera also returns, with a chained measured rotation of at most $20^\circ$ between the 2 visits and a measured displacement below 12\% of the distance walked in between.
It is averaged over sessions like Revisit Success and is always at most Revisit Success.

\subsubsection{Revisit Excess, Return and Off-View}
\label{app:m-excess}
Two views of one scene can match by generic similarity alone, for example 2 views of the same sky.
Each planned return $a, b$ is therefore paired with an off-view pair $a, o$ whose second frame $o$ lies within 30\,s of $b$ at a commanded view at least $45^\circ$ away from $a$.
The off-view pair passes only if its return passed the departure gate and both of its frames pass the same validity and DreamSim~\cite{fu2023dreamsim} tests.
Return is the session-averaged pass rate of the returns that have an off-view pair, Off-View is that of their off-view pairs, and Revisit Excess is Return minus Off-View, computed on the 7,066 planned pairs in 548 sessions that have an off-view pair.
A positive Excess means that a model reproduces the commanded view more often than it matches a nearby view it was not asked to show.

\subsubsection{Pass and Verified}
\label{app:m-pass}
Pass applies the rule of Revisit Success to all 10,045 planned pairs at once, pooling pairs rather than averaging sessions, which makes it the denominator for the rater and geometry checks.
Verified is the share of passing pairs whose 2 frames fit one epipolar geometry with at least 20 RANSAC-filtered SIFT matches, which tests whether the match is geometric rather than only perceptual.

\subsubsection{Place, View and Labeled View}
\label{app:m-labels}
The 6-rater panel of \Cref{app:hourlabels} labels a stratified sample of passing and failing pairs per model without seeing the scores, as the same view, the same place with changed layout or objects, a different view, or invalid frames.
Place is the share of labeled passes whose majority label is the same view or the same place, and View is the share labeled the same view.
Labeled View estimates the same-view rate over all planned pairs by weighting the same-view rate among labeled passes and among labeled fails by the number of passes and fails of the model, so it can be above 0 for a model with no passes.
\begin{table*}[!tbp]
\centering
\caption{\textbf{What a Revisit Pass Means per Model.} Pass pools all 10,045 planned pairs, Return and Off-View average sessions over the 7,066 pairs that have one, and Excess is their difference. Verified passes fit one epipolar geometry with at least 20 SIFT matches. Place and View are rater shares of Labeled passes, and Labeled View adds weighted rated fails, so it can exceed 0 without passes.}
\label{tab:calibrated}
\renewcommand{\arraystretch}{1.1}
\footnotesize
\begin{fittab}{\textwidth}{l|c|ccc|c|ccc|c}
\Xhline{0.8pt}
Model & Pass & Return & Off-View & Excess & Verified & Labeled & Place & View & Labeled View \\
\midrule
\makebox[1.3em][l]{\raisebox{-0.17em}{\includegraphics[height=1em]{fig/icons/tencent.pdf}}}WorldCrafter & 40.18 & 61.84 & 0.42 & 61.41 & 89.72 & 276 & 100.00 & 61.96 & 46.16 \\
\makebox[1.3em][l]{\raisebox{-0.17em}{\includegraphics[height=1em]{fig/icons/alaya.pdf}}}AlayaWorld & 16.38 & 22.86 & 0.55 & 22.31 & 95.50 & 284 & 100.00 & 61.97 & 13.63 \\
\makebox[1.3em][l]{\raisebox{-0.17em}{\includegraphics[height=1em]{fig/icons/alaya.pdf}}}Alaya-EVOKE & 18.02 & 20.42 & 0.41 & 20.00 & 78.62 & 287 & \phantom{0}95.82 & 23.69 & \phantom{0}4.27 \\
\makebox[1.3em][l]{\raisebox{-0.17em}{\includegraphics[height=1em]{fig/icons/nvidia.pdf}}}Lyra 2.0 & \phantom{0}9.93 & 14.54 & 0.74 & 13.80 & 94.18 & 280 & \phantom{0}97.14 & 73.21 & \phantom{0}9.07 \\
\makebox[1.3em][l]{\raisebox{-0.17em}{\includegraphics[height=1em]{fig/icons/hunyuan.pdf}}}WorldPlay2 & \phantom{0}5.22 & \phantom{0}8.61 & 0.50 & \phantom{0}8.11 & 86.07 & 281 & \phantom{0}97.86 & 69.75 & \phantom{0}5.53 \\
\makebox[1.3em][l]{\raisebox{-0.17em}{\includegraphics[height=1em]{fig/icons/riemann.png}}}Matrix-Game 3.5 & \phantom{0}0.78 & \phantom{0}1.45 & 0.04 & \phantom{0}1.42 & 80.77 & \phantom{0}72 & \phantom{0}97.22 & 33.33 & \phantom{0}0.26 \\
\makebox[1.3em][l]{\raisebox{-0.17em}{\includegraphics[height=1em]{fig/icons/zing.pdf}}}Zing-0.5 & \phantom{0}0.88 & \phantom{0}1.89 & 0.59 & \phantom{0}1.30 & 88.64 & \phantom{0}83 & \phantom{0}97.59 & 63.86 & \phantom{0}0.56 \\
\makebox[1.3em][l]{\raisebox{-0.17em}{\includegraphics[height=1em]{fig/icons/helix.png}}}HelixWorld & \phantom{0}0.73 & \phantom{0}1.43 & 0.33 & \phantom{0}1.09 & 50.68 & \phantom{0}72 & \phantom{0}76.39 & \phantom{0}4.17 & \phantom{0}0.03 \\
\makebox[1.3em][l]{\raisebox{-0.17em}{\includegraphics[height=1em]{fig/icons/jd.png}}}Echo-WM & \phantom{0}0.92 & \phantom{0}1.13 & 0.51 & \phantom{0}0.62 & 11.96 & \phantom{0}91 & \phantom{0}28.57 & \phantom{0}3.30 & \phantom{0}0.03 \\
\makebox[1.3em][l]{\raisebox{-0.17em}{\includegraphics[height=1em]{fig/icons/robbyant.png}}}LingBot-World 2.0\textsubscript{14B} & \phantom{0}0.56 & \phantom{0}0.85 & 0.57 & \phantom{0}0.28 & 92.86 & \phantom{0}55 & \phantom{0}90.91 & 45.45 & \phantom{0}0.25 \\
\makebox[1.3em][l]{\raisebox{-0.17em}{\includegraphics[height=1em]{fig/icons/nvidia.pdf}}}SANA-WM & \phantom{0}0.04 & \phantom{0}0.04 & 0.00 & \phantom{0}0.04 & 25.00 & \phantom{00}4 & -- & -- & \phantom{0}0.00 \\
\makebox[1.3em][l]{\raisebox{-0.17em}{\includegraphics[height=1em]{fig/icons/alibaba.pdf}}}ABot-World-0 & \phantom{0}0.03 & \phantom{0}0.05 & 0.03 & \phantom{0}0.02 & 66.67 & \phantom{00}2 & -- & -- & \phantom{0}0.00 \\
\makebox[1.3em][l]{\raisebox{-0.17em}{\includegraphics[height=1em]{fig/icons/skywork.pdf}}}Matrix-Game 2.0 & \phantom{0}0.01 & \phantom{0}0.01 & 0.00 & \phantom{0}0.01 & \phantom{0}0.00 & \phantom{00}1 & -- & -- & \phantom{0}0.00 \\
\makebox[1.3em][l]{\raisebox{-0.17em}{\includegraphics[height=1em]{fig/icons/alibaba.pdf}}}DreamX-World & \phantom{0}0.03 & \phantom{0}0.06 & 0.05 & \phantom{0}0.00 & 33.33 & \phantom{00}2 & -- & -- & \phantom{0}0.00 \\
\makebox[1.3em][l]{\raisebox{-0.17em}{\includegraphics[height=1em]{fig/icons/overworld.png}}}Waypoint-1.5 & \phantom{0}0.00 & \phantom{0}0.00 & 0.00 & \phantom{0}0.00 & -- & \phantom{00}0 & -- & -- & \phantom{0}0.00 \\
\makebox[1.3em][l]{\raisebox{-0.17em}{\includegraphics[height=1em]{fig/icons/cuhk.png}}}SolarWM & \phantom{0}0.00 & \phantom{0}0.00 & 0.00 & \phantom{0}0.00 & -- & \phantom{00}0 & -- & -- & \phantom{0}2.00 \\
\makebox[1.3em][l]{\raisebox{-0.17em}{\includegraphics[height=1em]{fig/icons/robbyant.png}}}LingBot-World 2.0\textsubscript{1.3B} & \phantom{0}0.88 & \phantom{0}0.85 & 1.42 & \phantom{0}\llap{-}0.57 & 94.32 & \phantom{0}84 & 100.00 & 46.43 & \phantom{0}4.45 \\
\Xhline{0.8pt}
\end{fittab}
\end{table*}

\subsubsection{Revisit Stages}
\label{app:m-stages}
\Cref{tab:split} decomposes Revisit Success into its checks over all planned pairs.
Orient. is the share of departed pairs whose measured rotation returns within $20^\circ$, Match is the share that passes the validity and DreamSim~\cite{fu2023dreamsim} tests, and Joint is the share that passes both, all pooled over pairs.
Within and Across split Joint by a restart between visits.
\begin{table}[!tbp]
\centering
\caption{\textbf{Revisit Stages over the 10,045 Planned Pairs.} Orient. returns within 20$^\circ$, Match is the appearance test, Joint passes all checks and Across spans a restart between the two views.}
\label{tab:split}
\renewcommand{\arraystretch}{1.1}
\scriptsize
\begin{fittab}{\linewidth}{l|cc|cc|c|cc}
\Xhline{0.8pt}
 &  &  & \multicolumn{2}{c|}{Match} &  & \multicolumn{2}{c}{Restart} \\
\multirow{-2}{*}{Model} & \multirow{-2}{*}{Dep.} & \multirow{-2}{*}{Orient.} & Closed & Open & \multirow{-2}{*}{Joint} & Within & Across \\
\midrule
\makebox[1.3em][l]{\raisebox{-0.17em}{\includegraphics[height=1em]{fig/icons/static.pdf}}}Static Baseline & \phantom{0}0.0 & -- & -- & -- & \phantom{0}0.0 & \phantom{0}0.0 & -- \\
\makebox[1.3em][l]{\raisebox{-0.17em}{\includegraphics[height=1em]{fig/icons/alibaba.pdf}}}ABot-World-0 & 99.8 & \phantom{0}4.3 & \phantom{0}0.5 & \phantom{0}0.0 & \phantom{0}0.0 & \phantom{0}0.0 & -- \\
\makebox[1.3em][l]{\raisebox{-0.17em}{\includegraphics[height=1em]{fig/icons/skywork.pdf}}}Matrix-Game 2.0 & 99.5 & \phantom{0}7.1 & \phantom{0}0.0 & \phantom{0}0.0 & \phantom{0}0.0 & \phantom{0}0.0 & 0.0 \\
\makebox[1.3em][l]{\raisebox{-0.17em}{\includegraphics[height=1em]{fig/icons/zing.pdf}}}Zing-0.5 & 99.8 & \phantom{0}4.8 & 13.6 & \phantom{0}0.3 & \phantom{0}0.6 & \phantom{0}3.7 & 0.0 \\
\makebox[1.3em][l]{\raisebox{-0.17em}{\includegraphics[height=1em]{fig/icons/overworld.png}}}Waypoint-1.5 & \phantom{.}100 & \phantom{0}1.6 & \phantom{0}0.0 & \phantom{0}0.0 & \phantom{0}0.0 & \phantom{0}0.0 & -- \\
\makebox[1.3em][l]{\raisebox{-0.17em}{\includegraphics[height=1em]{fig/icons/robbyant.png}}}LingBot-World 2.0\textsubscript{1.3B} & 93.3 & \phantom{0}2.9 & \phantom{0}3.7 & \phantom{0}0.9 & \phantom{0}0.1 & \phantom{0}2.5 & 0.0 \\
\makebox[1.3em][l]{\raisebox{-0.17em}{\includegraphics[height=1em]{fig/icons/tencent.pdf}}}WorldCrafter & 99.5 & 62.3 & 45.3 & 38.0 & 27.8 & 40.2 & -- \\
\makebox[1.3em][l]{\raisebox{-0.17em}{\includegraphics[height=1em]{fig/icons/alibaba.pdf}}}DreamX-World & 88.9 & \phantom{0}4.0 & \phantom{0}0.6 & \phantom{0}0.0 & \phantom{0}0.0 & \phantom{0}0.0 & -- \\
\makebox[1.3em][l]{\raisebox{-0.17em}{\includegraphics[height=1em]{fig/icons/riemann.png}}}Matrix-Game 3.5 & 99.5 & \phantom{0}5.8 & 11.8 & \phantom{0}0.2 & \phantom{0}0.6 & \phantom{0}2.2 & 0.0 \\
\makebox[1.3em][l]{\raisebox{-0.17em}{\includegraphics[height=1em]{fig/icons/nvidia.pdf}}}SANA-WM & 98.4 & \phantom{0}5.2 & \phantom{0}0.8 & \phantom{0}0.0 & \phantom{0}0.0 & \phantom{0}0.1 & 0.0 \\
\makebox[1.3em][l]{\raisebox{-0.17em}{\includegraphics[height=1em]{fig/icons/alaya.pdf}}}Alaya-EVOKE & 99.6 & 21.0 & 44.2 & 11.4 & \phantom{0}9.1 & 18.0 & -- \\
\makebox[1.3em][l]{\raisebox{-0.17em}{\includegraphics[height=1em]{fig/icons/robbyant.png}}}LingBot-World 2.0\textsubscript{14B} & 99.9 & \phantom{0}3.9 & 12.7 & \phantom{0}0.1 & \phantom{0}0.5 & \phantom{0}1.5 & 0.0 \\
\makebox[1.3em][l]{\raisebox{-0.17em}{\includegraphics[height=1em]{fig/icons/cuhk.png}}}SolarWM & 93.3 & \phantom{0}7.9 & \phantom{0}0.0 & \phantom{0}0.0 & \phantom{0}0.0 & \phantom{0}0.0 & -- \\
\makebox[1.3em][l]{\raisebox{-0.17em}{\includegraphics[height=1em]{fig/icons/hunyuan.pdf}}}WorldPlay2 & 99.5 & \phantom{0}8.4 & 40.8 & \phantom{0}2.2 & \phantom{0}3.3 & 14.9 & 0.0 \\
\makebox[1.3em][l]{\raisebox{-0.17em}{\includegraphics[height=1em]{fig/icons/helix.png}}}HelixWorld & 90.5 & 10.8 & \phantom{0}4.5 & \phantom{0}0.4 & \phantom{0}0.4 & \phantom{0}0.7 & -- \\
\makebox[1.3em][l]{\raisebox{-0.17em}{\includegraphics[height=1em]{fig/icons/jd.png}}}Echo-WM & 98.6 & \phantom{0}5.5 & \phantom{0}2.8 & \phantom{0}0.8 & \phantom{0}0.1 & \phantom{0}0.9 & -- \\
\makebox[1.3em][l]{\raisebox{-0.17em}{\includegraphics[height=1em]{fig/icons/alaya.pdf}}}AlayaWorld & 92.8 & \phantom{0}3.8 & 86.4 & 27.7 & \phantom{0}2.8 & 16.4 & -- \\
\makebox[1.3em][l]{\raisebox{-0.17em}{\includegraphics[height=1em]{fig/icons/nvidia.pdf}}}Lyra 2.0 & 99.8 & 16.8 & 47.0 & \phantom{0}3.7 & \phantom{0}7.3 & 43.0 & 0.4 \\
\Xhline{0.8pt}
\end{fittab}
\end{table}

\subsubsection{Geometry}
\label{app:m-geometry}
Geometry measures local 3D consistency with MEt3R~\cite{asim2025met3r}, which builds on MASt3R and FeatUp DINO features.
Each 10\,s segment contributes up to 2 frame pairs 0.5\,s apart in which the camera both is commanded to move and measurably moves, at least $2^\circ$ per second of turn or 0.3 times the calibrated walking speed, and both frames pass the validity gate.
A pair under 30\% overlap scores 1, and a session scores the mean distance times 100, so lower is better.

\subsubsection{Drift}
\label{app:m-drift}
Drift asks whether the world remains the same kind of place over a long session.
For each 10\,s segment starting every 30\,s, the multimodal judge of \Cref{app:m-quality} sees the input image next to the clip and returns the probability that the video has drifted into a different setting or visual style than walking on would explain.
Drift averages this probability over segments and sessions and scales it by 100, so a lower value means the world keeps the identity of its input image.

\subsection{Visual Quality}
\label{app:m-visual}

\subsubsection{Quality, Degradation and Collapse}
\label{app:m-quality}
We score Drift, Quality, Degradation and Collapse using the 4.54B multimodal decision model d3-mini of Decision~3.0 from vLLM Semantic Router~\cite{vllmsr2026decision}, applied directly without training or tuning on this benchmark.
Its repository is \texttt{vllm-sr/d3-mini}, released under Apache-2.0 and built on Qwen3.5-4B at revision \texttt{851bf6e}.
Since d3-mini is a learned model, its scores are model-based judgments, which we compare against human raters in \Cref{tab:human}.
We sample each 10\,s segment starting every 30\,s at 2\,fps and resize it to a width of 448.
Quality is the expected 5-level rating, Degradation compares segments starting in the first and last fifths of a session, Collapse counts segments with a collapse probability above 0.7, and all 3 metrics are scaled by 100.
The exact state strings, 5-level criteria and question instructions passed to d3-mini are listed below.
\begin{itemize}[leftmargin=1.5em,itemsep=1pt,topsep=2pt]
\item \texttt{STATE} is \texttt{"A clip from an AI-generated first-person walking video."}
\item \texttt{LEVELS} lists the 5 levels of \texttt{QUESTIONS["quality"]} as \texttt{"Broken: noise, blank screen or no recognisable place"}, \texttt{"Poor: heavy artifacts, smeared or melted textures"}, \texttt{"Fair: clearly visible artifacts"}, \texttt{"Good: minor artifacts"} and \texttt{"Excellent: clean and realistic"}.
\item \texttt{QUESTIONS["collapse"]}, of \texttt{type} \texttt{"noul"}, asks \texttt{"Has the video broken down so that, for most of the clip, it no longer shows a coherent, recognisable place (noise, melted or smeared textures, ghosted overlays, a flat or blank screen, or an unnatural colour cast over everything)?"}
\item \texttt{QUESTIONS["quality"]}, of \texttt{type} \texttt{"score"} with \texttt{criteria} \texttt{LEVELS}, asks \texttt{"Rate the visual quality of this video."}
\item \texttt{REFERENCE} is \texttt{"The image is the starting view of a first-person walk; the video is a later clip of the AI-generated walk, so the camera may have walked far from the starting view."}
\item \texttt{DRIFT["drift"]}, of \texttt{type} \texttt{"noul"}, asks \texttt{"Has the video drifted into a different kind of place or visual style than the starting view (for example a different setting, art style, or unrelated people or objects taking over), beyond what walking on would show?"}
\end{itemize}

\subsection{Efficiency}
\label{app:m-efficiency}

\subsubsection{Runtime, Latency and Memory}
\label{app:m-runtime}
Each model runs alone on 1 H800 GPU over 5 one-minute sessions.
Runtime is the compute time per generated second of video, so values below 1 are faster than real time.
Latency is the 95th percentile of the compute time of 1 generation chunk, which bounds how long a user waits for a response to a new command, and Memory is the peak GPU memory during generation.

\subsection{Diagnostic Measures}
\label{app:m-diag}

\subsubsection{Sharpness Alone and Remainder}
\label{app:m-sharp}
A blurrier late video can raise measured rotation error without any change in control.
Sharpness Alone blurs the early segments of a session with a Gaussian kernel until they are as sharp as its last sixth and reports the resulting rise in RRE, measured with the same estimator.
Remainder is the observed late rise in RRE minus Sharpness Alone and estimates the part of the rise that blur does not explain.

\subsubsection{Overall}
\label{app:m-overall}
Overall summarizes a model in 1 number for the stability analysis of \Cref{app:breakdowns} and is not used to rank models in the main tables.
It min-max normalizes each metric across models so that 1 is best, averages the metrics within each dimension, multiplies the World Consistency and Visual Quality scores by the share of departed pairs of the model so that they credit only a camera that moves away as commanded, and averages the 3 dimensions, scaled by 100.

\subsection{Supporting Checks}
\label{app:m-checks}

\noindent\textbf{Two-View Pose.}
Revisit evaluation relies on visual appearance rather than two-view relative pose estimation between the 1st and 2nd visits.
On weakly textured or repetitive regions such as foliage, two-view pose estimators produce rotation errors exceeding $50^\circ$ between frames that visibly show the same viewpoint.
\noindent\textbf{Second Estimator.}
Re-measuring the L0 calibration clips of all 17 models with VGGT~\cite{wang2025vggt} over the same 9-sample windows provides a cross-check in \Cref{tab:estimator}.
Depth Anything 3~\cite{lin2025da3} and VGGT~\cite{wang2025vggt} yield nearly identical yaw gains for every model except Waypoint-1.5~\cite{rajpal2026waypoint} and agree on the correctness of most individual steps.
Both estimators also find that the pose-conditioned LingBot-World 2.0\textsubscript{1.3B}~\cite{gao2026lingbotworld2} and DreamX-World~\cite{team2026dreamx} rotate at roughly 1/3 and 1/4 of the commanded rate, which reduces their motion accuracy because pose-conditioned models are evaluated at unit gain.
\begin{table}[!tbp]
\centering
\caption{Estimator Comparison on Calibration Clips. Depth Anything 3 and VGGT each give yaw gain relative to the commanded rate and step motion accuracy, and Agree is the share of steps with the same verdict.}
\label{tab:estimator}
\renewcommand{\arraystretch}{1.1}
\footnotesize
\begin{fittab}{\linewidth}{l|cc|cc|c}
\Xhline{0.8pt}
 & \multicolumn{2}{c|}{Yaw Gain} & \multicolumn{2}{c|}{Motion Accuracy} &  \\
\multirow{-2}{*}{Model} & DA3 & VGGT & DA3 & VGGT & \multirow{-2}{*}{Agree} \\
\midrule
\makebox[1.3em][l]{\raisebox{-0.17em}{\includegraphics[height=1em]{fig/icons/alibaba.pdf}}}ABot-World-0 & 1.32 & 1.31 & 67.66 & 64.06 & 83.44 \\
\makebox[1.3em][l]{\raisebox{-0.17em}{\includegraphics[height=1em]{fig/icons/skywork.pdf}}}Matrix-Game 2.0 & 0.97 & 0.95 & 80.94 & 75.39 & 86.17 \\
\makebox[1.3em][l]{\raisebox{-0.17em}{\includegraphics[height=1em]{fig/icons/zing.pdf}}}Zing-0.5 & 0.84 & 0.82 & 53.36 & 52.50 & 94.30 \\
\makebox[1.3em][l]{\raisebox{-0.17em}{\includegraphics[height=1em]{fig/icons/overworld.png}}}Waypoint-1.5 & 1.16 & 1.04 & 66.95 & 52.89 & 74.38 \\
\makebox[1.3em][l]{\raisebox{-0.17em}{\includegraphics[height=1em]{fig/icons/hunyuan.pdf}}}WorldPlay2 & 1.07 & 1.07 & 48.98 & 50.78 & 90.70 \\
\makebox[1.3em][l]{\raisebox{-0.17em}{\includegraphics[height=1em]{fig/icons/helix.png}}}HelixWorld & 0.52 & 0.53 & 74.30 & 78.59 & 82.27 \\
\makebox[1.3em][l]{\raisebox{-0.17em}{\includegraphics[height=1em]{fig/icons/robbyant.png}}}LingBot-World 2.0\textsubscript{1.3B} & 0.33 & 0.34 & 37.58 & 37.42 & 94.38 \\
\makebox[1.3em][l]{\raisebox{-0.17em}{\includegraphics[height=1em]{fig/icons/tencent.pdf}}}WorldCrafter & 0.97 & 0.96 & 80.31 & 81.17 & 88.98 \\
\makebox[1.3em][l]{\raisebox{-0.17em}{\includegraphics[height=1em]{fig/icons/alibaba.pdf}}}DreamX-World & 0.26 & 0.24 & 34.14 & 34.69 & 97.89 \\
\makebox[1.3em][l]{\raisebox{-0.17em}{\includegraphics[height=1em]{fig/icons/riemann.png}}}Matrix-Game 3.5 & 1.06 & 1.06 & 61.15 & 59.13 & 88.94 \\
\makebox[1.3em][l]{\raisebox{-0.17em}{\includegraphics[height=1em]{fig/icons/nvidia.pdf}}}SANA-WM & 1.03 & 1.00 & 63.36 & 62.73 & 85.16 \\
\makebox[1.3em][l]{\raisebox{-0.17em}{\includegraphics[height=1em]{fig/icons/alaya.pdf}}}Alaya-EVOKE & 0.89 & 0.88 & 77.03 & 74.61 & 88.98 \\
\makebox[1.3em][l]{\raisebox{-0.17em}{\includegraphics[height=1em]{fig/icons/robbyant.png}}}LingBot-World 2.0\textsubscript{14B} & 0.97 & 0.95 & 83.05 & 77.97 & 89.92 \\
\makebox[1.3em][l]{\raisebox{-0.17em}{\includegraphics[height=1em]{fig/icons/cuhk.png}}}SolarWM & 1.06 & 1.03 & 77.34 & 72.19 & 90.16 \\
\makebox[1.3em][l]{\raisebox{-0.17em}{\includegraphics[height=1em]{fig/icons/jd.png}}}Echo-WM & 1.08 & 1.07 & 87.27 & 83.83 & 87.34 \\
\makebox[1.3em][l]{\raisebox{-0.17em}{\includegraphics[height=1em]{fig/icons/alaya.pdf}}}AlayaWorld & 1.00 & 0.99 & 65.39 & 59.69 & 91.33 \\
\makebox[1.3em][l]{\raisebox{-0.17em}{\includegraphics[height=1em]{fig/icons/nvidia.pdf}}}Lyra 2.0 & 1.00 & 1.00 & 76.09 & 76.88 & 86.25 \\
\Xhline{0.8pt}
\end{fittab}
\end{table}

\noindent\textbf{Success Threshold.}
A DreamSim~\cite{fu2023dreamsim} distance threshold of $\tau=0.1$ separates the consistent oracle from the variant that rebuilds its world every 30\,s, as shown in \Cref{tab:threshold}.
Nearly every valid departed pair of the oracle falls within a distance of 0.05, whereas only \nRebuiltCloseOne\% of pairs from the rebuilt variant with gaps exceeding 30\,s fall within 0.1, rising to \nRebuiltCloseTwo\% at a threshold of 0.2.
\begin{table*}[!tbp]
\centering
\caption{DreamSim Threshold Sensitivity on 120 1-Minute Sessions. Values are percentages of valid departed pairs within each threshold, and our protocol uses 0.1.}
\label{tab:threshold}
\renewcommand{\arraystretch}{1.1}
\footnotesize
\begin{fittab}{\textwidth}{l|ccccc}
\Xhline{0.8pt}
Threshold & 0.05 & 0.1 & 0.15 & 0.2 & 0.3 \\
\midrule
Oracle & 100.00 & 100.00 & 100.00 & 100.00 & 100.00 \\
Rebuild Every 30\,s, Gaps over 30\,s & \phantom{00}0.00 & \phantom{0}13.17 & \phantom{0}35.61 & \phantom{0}64.39 & \phantom{0}91.71 \\
\Xhline{0.8pt}
\end{fittab}
\end{table*}

\noindent\textbf{Random Noise.}
\Cref{tab:noise} evaluates a baseline that outputs independent random noise in $32\times32$ pixel blocks on 12 L1 sessions, showing why revisit success requires both departure and frame-validity checks.
The noise baseline matches the poor RRE and RTE of the Static Baseline and reduces the auxiliary DOVER~\cite{wu2023dover} score to 0.84, with DOVER~\cite{wu2023dover} serving as a diagnostic separate from the d3-mini Quality score in the main comparison.
Because the pose estimator reads spurious motion from random noise, Idle rises to $4.45^\circ$ per second, exceeding every model in \Cref{tab:main}.
Although both baselines receive 0 revisit success, they fail different gates.
The Static Baseline preserves a valid scene without moving and fails the departure check, whereas 2 unrelated noise frames have a DreamSim~\cite{fu2023dreamsim} distance of 0.01, well within $\tau$, and are rejected only because their patch self-similarity of about 0.63 marks both frames as invalid noise.
Without the frame-validity gate requiring scene layout in both frames, DreamSim~\cite{fu2023dreamsim} alone would count random noise as a consistent world.

\begin{table*}[!tbp]
\centering
\caption{Static and Random Noise Baselines on 12 L1 Sessions. DreamSim and Self-Sim.\ are means over the 4 commanded revisit pairs, and Fails names the rejecting check.}
\label{tab:noise}
\renewcommand{\arraystretch}{1.1}
\footnotesize
\begin{fittab}{\linewidth}{l|ccc|c|cc|cc}
\Xhline{0.8pt}
Baseline & RRE & RTE & Idle & DOVER & Success & Fails & DreamSim & Self-Sim. \\
\midrule
\makebox[1.3em][l]{\raisebox{-0.17em}{\includegraphics[height=1em]{fig/icons/static.pdf}}}Static Baseline & 15.13 & 84.23 & 0.03 & 58.32 & 0.00 & Departure & 0.00 & 0.24 \\
Random Noise & 16.17 & 94.75 & 4.45 & \phantom{0}0.84 & 0.00 & Validity & 0.01 & 0.63 \\
\Xhline{0.8pt}
\end{fittab}
\end{table*}

\section{Metric Diagnostics}
\label{app:algorithms}

\Cref{tab:algorithms} details how each metric in the scoring pipeline is computed.
We examine 3 design choices that affect score interpretation, namely the appearance judge, temporal quality aggregation, and the motion measurement scale.
The reference-label comparisons below use blinded human raters, while rendered camera poses provide the geometric reference in the main validation.
\begin{table*}[!tbp]
\centering
\caption{Metric Algorithms in the Scoring Code. Efficiency uses generation logs and the rest uses sampled frames and camera steps.}
\label{tab:algorithms}
\renewcommand{\arraystretch}{1.1}
\footnotesize
\begin{fittab}{\linewidth}{l|m{13.4cm}}
\Xhline{0.8pt}
Metric & Algorithm \\
\midrule
RRE & Split the session into 10\,s segments. In each, chain the measured step rotations and the commanded ones from the segment start, take the geodesic angle between them after every step, and average over steps, segments and sessions. \\
\hline
RTE & In each 10\,s segment whose commanded displacement is at least a fifth of full speed, sum the measured step translations, each divided by the median depth of its window and rotated into the segment start, and take the angle to the commanded displacement. Average over segments and sessions. \\
\hline
Speed & Split the commanded steps into walks of constant commanded translation lasting at least 1\,s. For each walk that starts within 10\,s after the previous walk ends, divide the ratio of their mean measured speeds, each step divided by the median depth of its window, by the ratio of their commanded speeds and take the absolute $\log_2$, using 4 when a walk has no measured motion. Take the median per session and average over sessions. \\
\hline
Idle & Average the measured rotation per second over the steps that command a hold. \\
\hline
Revisit Success & Pair the first visit to a commanded pose with each later visit at least 5\,s apart, with the commanded view at least $45^\circ$ away for 2 consecutive seconds in between, up to 48 per session. A pair succeeds when both frames were generated, the measured camera left the first view, both frames are valid, and their DreamSim distance is at most 0.1. Take the share of planned pairs per session and average over the sessions that have pairs. \\
\hline
Geometric Consistency & In each scored segment, take up to 2 pairs of frames 0.5\,s apart spread over its commanded motion. Keep the pairs over which the measured camera turns at least $2^\circ$ per second or walks at least 0.3 of the calibrated speed and whose frames are both valid. Score each with MEt3R, as 1 when the 2 frames share less than 30\% of their pixels, and average per session, then over sessions. \\
\hline
Drift & Score 10\,s segments that start every 30\,s, sampled at 2\,fps and resized to width 448, with d3-mini alongside the initial image. Average the probability of a change in place or style relative to the initial image per session, then over sessions, and multiply by 100. \\
\hline
Quality & Score the same 10\,s segments at 2\,fps and width 448 with d3-mini, normalize the expected 5-level rating to $[0,1]$, average per session, then over sessions, and multiply by 100. \\
\hline
Degradation & Mean d3-mini quality of the segments that start in the first fifth of the span of segment starts minus that of those in the last fifth, averaged over sessions and multiplied by 100. \\
\hline
Collapse Rate & Share of scored segments whose d3-mini probability of no coherent recognizable place exceeds 0.7, averaged over sessions and multiplied by 100. \\
\hline
RTF & Compute time over generated time, over 5 1-minute sessions run alone on 1 H800. \\
\hline
Latency & The 95th percentile of the compute time of a chunk. \\
\hline
Peak VRAM & The largest GPU memory the model allocates. \\
\Xhline{0.8pt}
\end{fittab}
\end{table*}

\subsection{Revisit Pairing and Judging}
\label{app:judges}
Revisit scoring takes 2 steps, pairing frames that should show the same view and judging whether their content matches.
We check both steps against reference labels on \nPairs reached revisit pairs from 12 models across the full range of DreamSim~\cite{fu2023dreamsim} distances, half of which have a closed measured pose.
For this check, 2 blinded human raters label each pair without seeing the metric scores as C for consistent, M for the same place with changed layout or objects, D for a different view, or X for invalid frames that are blank, single-colored, noisy, or collapsed.
The 2 reference label sets agree on \nJudgeAgree\% of pairs with Cohen's $\kappa=\nJudgeKappa$.
A secondary ranking check uses \nCrossItems revisits reached by \nCrossModels models, which a blinded rater scores from 0--3 across models.
\noindent\textbf{Judges.}
Perceptual and feature-based judges match the reference labels much better than pixel and keypoint metrics, as shown in \Cref{tab:judges}.
We compare pixel metrics including PSNR and SSIM~\cite{wang2004ssim}, learned perceptual distances including LPIPS~\cite{zhang2018lpips} and DreamSim~\cite{fu2023dreamsim}, the global DINOv2~\cite{oquab2024dinov2} token, spatially aligned DINOv2~\cite{oquab2024dinov2} patch tokens at matching grid positions under the shared commanded pose, and SIFT inliers under a RANSAC fundamental matrix.
Region Match estimates object-level correspondence by keeping mutual nearest DINOv2~\cite{oquab2024dinov2} patches between the 2 visits that fit a RANSAC homography on their image coordinates and uses the retained patch fraction as the score, whereas Qwen3.8-27B answers the labeling prompt directly.
Pixel metrics and SIFT do worse, while perceptual and feature judges separate consistent from changed views equally well on both reference sets and reach similar rank correlation with the blinded rater's \nCrossModels-model ranking after invalid frames are removed.
\begin{table*}[!tbp]
\centering
\caption{Comparison of Revisit Judges. Pair AUROC separates consistent revisits from all others and from changed ones, averaged over 2 raters, and Model Ranking $\tau$ is the Kendall correlation with a rater's 13-model ranking without and with the DINOv2 validity check.}
\label{tab:judges}
\renewcommand{\arraystretch}{1.1}
\footnotesize
\begin{fittab}{\linewidth}{l|cc|cc}
\Xhline{0.8pt}
 & \multicolumn{2}{c|}{Pair AUROC} & \multicolumn{2}{c}{Model Ranking $\tau$} \\
\multirow{-2}{*}{Judge} & C vs All & C vs M & Raw & Validity \\
\midrule
PSNR & 0.85 & 0.75 & 0.13 & 0.60 \\
SSIM & 0.79 & 0.68 & 0.03 & 0.55 \\
LPIPS & 0.94 & 0.92 & 0.32 & 0.74 \\
DreamSim & 0.93 & 0.89 & 0.44 & 0.74 \\
DINOv2 Global & 0.91 & 0.82 & 0.56 & 0.73 \\
DINOv2 Aligned & 0.94 & 0.90 & 0.38 & 0.73 \\
Region Match & 0.93 & 0.88 & 0.51 & 0.74 \\
SIFT Inliers & 0.84 & 0.71 & 0.54 & 0.66 \\
Qwen3.8-27B & 0.96 & 0.92 & 0.57 & -- \\
\Xhline{0.8pt}
\end{fittab}
\end{table*}

\begin{figure*}[!tbp]
\centering
\includegraphics[width=\linewidth]{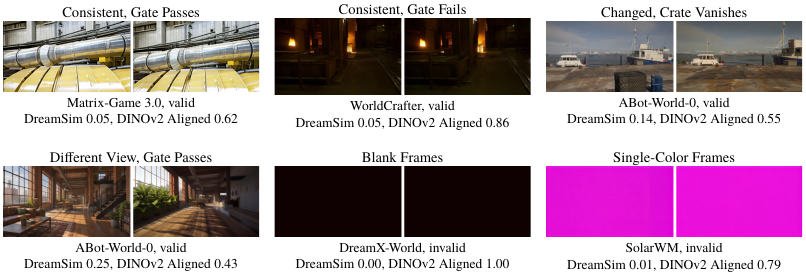}
\caption{Example Revisit Pairs and Judge Scores. Each panel shows the 1st and 2nd visits with the reference label and measured pose-closure status above, and the validity check and 2 judge scores below.}
\label{fig:judges}
\end{figure*}

\noindent\textbf{Invalid Frames.}
We must reject collapsed frames using DINOv2~\cite{oquab2024dinov2} patch self-similarity because appearance judges score pairs of blank or uniform frames as consistent, as the bottom row of \Cref{fig:judges} shows.
Among pairs marked invalid in both reference label sets, \nCloseInvalid have a DreamSim~\cite{fu2023dreamsim} distance below 0.1.
The diagnostics in this paragraph were run before we raised the gate to 0.45 and show how the threshold was initially chosen. A frame with no scene layout yields nearly identical DINOv2~\cite{oquab2024dinov2} patch tokens across the image, so an initial threshold of 0.4 on mean patch cosine similarity catches all \nValidCaught pairs marked invalid in both reference sets and flags only \nValidFalse pair marked consistent or changed in either set, a scene of smooth snow dunes.
With this validity check, \nCloseValidC of the \nCloseValid valid pairs within DreamSim~\cite{fu2023dreamsim} 0.1 are marked consistent in both reference label sets, and the Kendall rank correlation of DreamSim~\cite{fu2023dreamsim} with the blinded rater's model ranking rises from \nCrossTauRaw to \nCrossTauValid.
On this set, removing invalid frames improves ranking agreement more than changing the perceptual judge.
\subsection{Quality Over Long Sessions}
\label{app:dip}
\begin{figure}[!tbp]
\centering
\includegraphics[width=\linewidth]{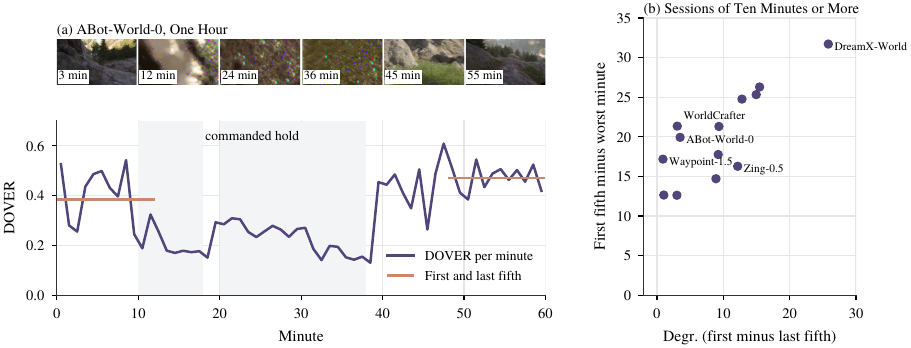}
\caption{Quality Over 1 Hour. (a) Per-minute DOVER scores for ABot-World-0, with commanded holds shaded and first-fifth and last-fifth means marked. (b) Endpoint degradation and the drop to the worst minute in DOVER points.}
\label{fig:dip}
\end{figure}

Degradation compares the first and last fifths of a session to measure net endpoint decay, whereas the drop to the worst minute captures brief mid-session collapses.
We show this difference with an auxiliary DOVER~\cite{wu2023dover} study in \Cref{fig:dip}, which uses DOVER~\cite{wu2023dover} for both the per-minute quality curves and the endpoint differences.
In \Cref{fig:dip}a, the DOVER~\cite{wu2023dover} score of an hour-long ABot-World-0~\cite{jiang2026abotworld} session drops during a 20-minute commanded hold as colored artifacts flicker across the static view, then recovers when camera motion resumes, yielding a negative Degradation.
Across sessions of 10 minutes or more, the worst minute falls at least 0.1 below both endpoints in \nDipShareAbot\% of ABot-World-0~\cite{jiang2026abotworld} sessions compared with \nDipShareZing\% for Zing-0.5~\cite{chen2026zing}, and the drop from the first fifth to the worst minute reaches \nWorstDropAbot DOVER~\cite{wu2023dover} points for ABot-World-0~\cite{jiang2026abotworld} compared with a Degradation of \nDegrAbot.
Because the drop to the worst minute and Degradation rank models differently in \Cref{fig:dip}b, the 2 metrics capture distinct failure modes.

\noindent\textbf{Freezing.}
Our control fidelity metrics already detect unintended camera freezes, so we do not need a separate freeze rate based on the share of motion-commanded steps with no movement.
The static period in \Cref{fig:dip}a is a commanded hold and does not count as a freeze, whereas stopping during a turn command increases RRE, and failing to move during a walk command gives an RTE of $90^\circ$.

\subsection{Control Alternatives}
\label{app:control-alt}
Measuring rotation and translation errors over local 10\,s segments that start from the commanded pose avoids the flaws of global trajectory alignment and binary step thresholds.
Global trajectory alignment with a per-session scale fit hides systematic walking-speed errors, while a fixed global scale ties translation error to scene depth.
Splitting sessions into 10\,s segments initialized at the commanded pose limits pose-estimator drift over an hour and keeps early errors from dominating the rest of the session, while continuous angular errors avoid the arbitrary per-step tolerances required by binary step accuracy.
\noindent\textbf{Speed Consistency.}
Because generated videos lack an absolute metric scale, RTE evaluates only direction, yet a consistent model should cover the same relative distance whenever given the same walking command within a session.
We measure speed consistency on L1 sessions using the within-session standard deviation of the log ratio between measured and commanded displacement across walking segments.
When each estimation window is scaled independently by its median depth, the oracle scores \nSpeedOracleWindow and the variant that walks backward at twice the speed scores \nSpeedFastbackWindow.
Propagating a single scale across the frames shared by consecutive windows lowers the oracle score to \nSpeedOracle compared to \nSpeedFastback for the fast-backward variant, whereas evaluated models reach up to \nSpeedWaypoint for Waypoint-1.5~\cite{rajpal2026waypoint}.
Because this chained-scale quantity is reliable only on 1-minute L1 sessions, the Speed metric of \Cref{sec:control-metric} instead compares adjacent walks, which share a scene depth and need no chained scale.

\section{Metric Validation}
\label{app:validation}

This section details the rendered-oracle and human-agreement studies, the gate and threshold labels, the known-change study, the elapsed-time label study and a comparison with prior protocols on the same videos.

\subsection{Rendered Oracle and Human Agreement}

For each of the 120 sessions lasting 1 minute, a synthetic oracle renders the exact commanded path through a world of roughly 300 boxes textured from the initial image.
Its RRE of \nOracleRre$^\circ$ and RTE of \nOracleRte$^\circ$ establish a baseline on these rendered scenes.
\Cref{tab:validation} lists 10 failure variants that alter movement, freeze the camera, rebuild the scene, or progressively corrupt frames, and \Cref{sec:models} describes the renderer.
Halving the turn rate raises RRE to \nOracleSlowturnRre$^\circ$, disabling forward movement raises RTE to \nOracleOnewayRte$^\circ$, and yaw drift during holds raises Idle to \nOracleDriftIdle$^\circ$ per second.
Rebuilding the world every 30\,s reduces Revisit Success to \nOracleForgetSuccess\%, and progressive blur raises Degradation to \nOracleDegradeDegradation.
Freezing the camera at 30\,s lowers Revisit Success to \nOracleStopSuccess\%, reflecting only the pairs completed before the freeze.

In this study, 10 trained human annotators compared 2 models on the same span for each metric and chose the better one or marked them as similar.
Each metric has 240 pairs, half with a minimum metric difference and half without.
\begin{table}[!tbp]
\centering
\caption{\textbf{Human Agreement per Metric in Percent.} Decided counts the pairs of 240 where most raters agree.}
\label{tab:human}
\renewcommand{\arraystretch}{1.1}
\small
\begin{fittab}{\linewidth}{l|c|c|cc}
\Xhline{0.8pt}
 &  &  & \multicolumn{2}{c}{Metric} \\
\multirow{-2}{*}{Metric} & \multirow{-2}{*}{Decided} & \multirow{-2}{*}{Raters} & Gap & Natural \\
\midrule
RRE & 195 & 84.05 & 75.73 & 73.91 \\
RTE & 168 & 87.77 & 87.78 & 87.18 \\
Idle & 178 & 94.27 & 95.54 & 87.88 \\
\Xhline{0.5pt}
Success & 239 & 99.20 & 99.16 & 99.17 \\
Excess & 240 & 99.75 & 98.33 & 99.17 \\
Geometry & 231 & 93.64 & 70.43 & 59.48 \\
Drift & 223 & 97.28 & 95.76 & 82.86 \\
\Xhline{0.5pt}
Quality & 225 & 94.14 & 95.61 & 83.78 \\
Degradation & 230 & 95.81 & 94.87 & 90.27 \\
Collapse & 136 & 98.98 & 97.59 & 96.23 \\
\Xhline{0.8pt}
\end{fittab}
\end{table}

On pairs without a minimum difference, the rater majority agrees with the metric on 73.91\% of RRE pairs and 87.18\% of RTE pairs, compared with 82.86\% to 99.17\% for the remaining metrics in \Cref{tab:human}, leaving RRE and Geometry the least validated.
The same 10 human raters compared Geometry on 240 similarly constructed pairs, with each side shown as 20 frames at 2\,fps, and their majority matches the metric on 70.43\% of gap pairs and 59.48\% of natural pairs.
The same 10 human raters compared Excess on 240 planned pairs that have an off-view pair, with each side shown as its first visit, return and off-view frame, and their majority matches the metric on 98.33\% of gap pairs and 99.17\% of natural pairs.

\subsection{Gate and Threshold Labels}
\begin{table*}[!tbp]
\centering
\caption{The Validity Gate against Single-Frame Rater Labels. Frames are drawn evenly over self-similarity for every model. Keep is the share of frames raters can place that the gate accepts, and Reject the share of frames they cannot place that it rejects, at the initial threshold of 0.4 and at 0.45, the threshold selected on held-out scenes and models and used throughout.}
\label{tab:gatelabels}
\renewcommand{\arraystretch}{1.1}
\footnotesize
\begin{fittab}{\textwidth}{l|cc|cc|cc}
\Xhline{0.8pt}
Model & Usable & Unusable & Keep 0.4 & Reject 0.4 & Keep 0.45 & Reject 0.45 \\
\midrule
\makebox[1.3em][l]{\raisebox{-0.17em}{\includegraphics[height=1em]{fig/icons/alibaba.pdf}}}ABot-World-0 & 48 & 17 & 62.50 & 100.00 & 81.25 & \phantom{0}94.12 \\
\makebox[1.3em][l]{\raisebox{-0.17em}{\includegraphics[height=1em]{fig/icons/alaya.pdf}}}AlayaWorld & 47 & 21 & 61.70 & \phantom{0}95.24 & 74.47 & \phantom{0}80.95 \\
\makebox[1.3em][l]{\raisebox{-0.17em}{\includegraphics[height=1em]{fig/icons/alibaba.pdf}}}DreamX-World & 40 & 22 & 72.50 & \phantom{0}95.45 & 90.00 & \phantom{0}86.36 \\
\makebox[1.3em][l]{\raisebox{-0.17em}{\includegraphics[height=1em]{fig/icons/jd.png}}}Echo-WM & 54 & \phantom{0}7 & 55.56 & 100.00 & 74.07 & 100.00 \\
\makebox[1.3em][l]{\raisebox{-0.17em}{\includegraphics[height=1em]{fig/icons/alaya.pdf}}}Alaya-EVOKE & 59 & \phantom{0}1 & 50.85 & 100.00 & 67.80 & 100.00 \\
\makebox[1.3em][l]{\raisebox{-0.17em}{\includegraphics[height=1em]{fig/icons/helix.png}}}HelixWorld & 37 & 29 & 75.68 & \phantom{0}93.10 & 97.30 & \phantom{0}86.21 \\
\makebox[1.3em][l]{\raisebox{-0.17em}{\includegraphics[height=1em]{fig/icons/robbyant.png}}}LingBot-World 2.0\textsubscript{1.3B} & 49 & 10 & 61.22 & 100.00 & 77.55 & \phantom{0}80.00 \\
\makebox[1.3em][l]{\raisebox{-0.17em}{\includegraphics[height=1em]{fig/icons/robbyant.png}}}LingBot-World 2.0\textsubscript{14B} & 64 & \phantom{0}6 & 46.88 & 100.00 & 62.50 & 100.00 \\
\makebox[1.3em][l]{\raisebox{-0.17em}{\includegraphics[height=1em]{fig/icons/nvidia.pdf}}}Lyra 2.0 & 46 & 15 & 63.04 & \phantom{0}93.33 & 80.43 & \phantom{0}86.67 \\
\makebox[1.3em][l]{\raisebox{-0.17em}{\includegraphics[height=1em]{fig/icons/skywork.pdf}}}Matrix-Game 2.0 & 46 & 14 & 65.22 & 100.00 & 86.96 & 100.00 \\
\makebox[1.3em][l]{\raisebox{-0.17em}{\includegraphics[height=1em]{fig/icons/riemann.png}}}Matrix-Game 3.5 & 42 & 18 & 66.67 & 100.00 & 85.71 & \phantom{0}88.89 \\
\makebox[1.3em][l]{\raisebox{-0.17em}{\includegraphics[height=1em]{fig/icons/nvidia.pdf}}}SANA-WM & 36 & 13 & 77.78 & \phantom{0}84.62 & 91.67 & \phantom{0}46.15 \\
\makebox[1.3em][l]{\raisebox{-0.17em}{\includegraphics[height=1em]{fig/icons/cuhk.png}}}SolarWM & 40 & 30 & 70.00 & \phantom{0}93.33 & 90.00 & \phantom{0}86.67 \\
\makebox[1.3em][l]{\raisebox{-0.17em}{\includegraphics[height=1em]{fig/icons/overworld.png}}}Waypoint-1.5 & 52 & 16 & 57.69 & 100.00 & 75.00 & \phantom{0}93.75 \\
\makebox[1.3em][l]{\raisebox{-0.17em}{\includegraphics[height=1em]{fig/icons/tencent.pdf}}}WorldCrafter & 49 & 19 & 61.22 & 100.00 & 75.51 & \phantom{0}84.21 \\
\makebox[1.3em][l]{\raisebox{-0.17em}{\includegraphics[height=1em]{fig/icons/hunyuan.pdf}}}WorldPlay2 & 55 & \phantom{0}8 & 52.73 & \phantom{0}87.50 & 67.27 & \phantom{0}62.50 \\
\makebox[1.3em][l]{\raisebox{-0.17em}{\includegraphics[height=1em]{fig/icons/zing.pdf}}}Zing-0.5 & 41 & 19 & 70.73 & \phantom{0}94.74 & 82.93 & \phantom{0}73.68 \\
\Xhline{0.8pt}
\end{fittab}
\end{table*}

\begin{table*}[!tbp]
\centering
\caption{Pass Rule against Human Labels per Model. Passing and Failing count the sampled pairs with a majority label. Precision is the labeled share of passing pairs, Recall weights both strata by their size in the model's sessions. It is left out for models that pass under 5\% of pairs, because there the failing stratum carries over 95\% of the weight and a single labeled failing pair can outweigh all passing pairs, and Invalid is the share of failing pairs labeled invalid.}
\label{tab:modellabels}
\renewcommand{\arraystretch}{1.1}
\footnotesize
\begin{fittab}{\textwidth}{l|ccc|ccc|c}
\Xhline{0.8pt}
Model & Passing & Place Prec. & View Prec. & Failing & Place Rec. & View Rec. & Invalid \\
\midrule
\makebox[1.3em][l]{\raisebox{-0.17em}{\includegraphics[height=1em]{fig/icons/alibaba.pdf}}}ABot-World-0 & \phantom{00}2 & 100.00 & \phantom{0}0.00 & 49 & -- & -- & \phantom{0}6.12 \\
\makebox[1.3em][l]{\raisebox{-0.17em}{\includegraphics[height=1em]{fig/icons/skywork.pdf}}}Matrix-Game 2.0 & \phantom{00}1 & 100.00 & \phantom{0}0.00 & 50 & -- & -- & 22.00 \\
\makebox[1.3em][l]{\raisebox{-0.17em}{\includegraphics[height=1em]{fig/icons/zing.pdf}}}Zing-0.5 & \phantom{0}83 & \phantom{0}97.59 & 63.86 & 49 & -- & -- & \phantom{0}4.08 \\
\makebox[1.3em][l]{\raisebox{-0.17em}{\includegraphics[height=1em]{fig/icons/overworld.png}}}Waypoint-1.5 & \phantom{00}0 & -- & -- & 47 & -- & -- & 14.89 \\
\makebox[1.3em][l]{\raisebox{-0.17em}{\includegraphics[height=1em]{fig/icons/robbyant.png}}}LingBot-World 2.0\textsubscript{1.3B} & \phantom{0}84 & 100.00 & 46.43 & 49 & -- & -- & \phantom{0}6.12 \\
\makebox[1.3em][l]{\raisebox{-0.17em}{\includegraphics[height=1em]{fig/icons/tencent.pdf}}}WorldCrafter & 276 & 100.00 & 61.96 & 45 & 43.66 & \phantom{0}53.93 & \phantom{0}6.67 \\
\makebox[1.3em][l]{\raisebox{-0.17em}{\includegraphics[height=1em]{fig/icons/alibaba.pdf}}}DreamX-World & \phantom{00}2 & \phantom{0}50.00 & \phantom{0}0.00 & 49 & -- & -- & 48.98 \\
\makebox[1.3em][l]{\raisebox{-0.17em}{\includegraphics[height=1em]{fig/icons/riemann.png}}}Matrix-Game 3.5 & \phantom{0}72 & \phantom{0}97.22 & 33.33 & 50 & -- & -- & 24.00 \\
\makebox[1.3em][l]{\raisebox{-0.17em}{\includegraphics[height=1em]{fig/icons/nvidia.pdf}}}SANA-WM & \phantom{00}4 & \phantom{0}25.00 & \phantom{0}0.00 & 50 & -- & -- & \phantom{0}0.00 \\
\makebox[1.3em][l]{\raisebox{-0.17em}{\includegraphics[height=1em]{fig/icons/alaya.pdf}}}Alaya-EVOKE & 287 & \phantom{0}95.82 & 23.69 & 50 & 53.92 & 100.00 & \phantom{0}0.00 \\
\makebox[1.3em][l]{\raisebox{-0.17em}{\includegraphics[height=1em]{fig/icons/robbyant.png}}}LingBot-World 2.0\textsubscript{14B} & \phantom{0}55 & \phantom{0}90.91 & 45.45 & 50 & -- & -- & \phantom{0}0.00 \\
\makebox[1.3em][l]{\raisebox{-0.17em}{\includegraphics[height=1em]{fig/icons/cuhk.png}}}SolarWM & \phantom{00}0 & -- & -- & 50 & -- & -- & 80.00 \\
\makebox[1.3em][l]{\raisebox{-0.17em}{\includegraphics[height=1em]{fig/icons/hunyuan.pdf}}}WorldPlay2 & 281 & \phantom{0}97.86 & 69.75 & 50 & 57.38 & \phantom{0}65.75 & \phantom{0}0.00 \\
\makebox[1.3em][l]{\raisebox{-0.17em}{\includegraphics[height=1em]{fig/icons/helix.png}}}HelixWorld & \phantom{0}72 & \phantom{0}76.39 & \phantom{0}4.17 & 50 & -- & -- & 10.00 \\
\makebox[1.3em][l]{\raisebox{-0.17em}{\includegraphics[height=1em]{fig/icons/jd.png}}}Echo-WM & \phantom{0}91 & \phantom{0}28.57 & \phantom{0}3.30 & 49 & -- & -- & \phantom{0}0.00 \\
\makebox[1.3em][l]{\raisebox{-0.17em}{\includegraphics[height=1em]{fig/icons/alaya.pdf}}}AlayaWorld & 284 & 100.00 & 61.97 & 48 & 48.45 & \phantom{0}74.44 & 56.25 \\
\makebox[1.3em][l]{\raisebox{-0.17em}{\includegraphics[height=1em]{fig/icons/nvidia.pdf}}}Lyra 2.0 & 280 & \phantom{0}97.14 & 73.21 & 50 & 57.23 & \phantom{0}80.13 & \phantom{0}2.00 \\
Rebuilt-World Oracle & \phantom{0}66 & 100.00 & \phantom{0}9.09 & 49 & 23.81 & 100.00 & \phantom{0}0.00 \\
\Xhline{0.8pt}
\end{fittab}
\end{table*}

We evaluated 1,086 frames sampled evenly across self-similarity over 200 splits with held-out scenes and models, and \Cref{tab:gatelabels} shows that gate selection chooses 0.45 in 89 splits and 0.425 in 76, where 0.45 retains 76.07\% of frames raters can place and rejects 84.75\% of those they cannot.
At the alternative threshold of 0.425, Revisit Success preserves the model ranking over the 17 models with a 1.00 rank correlation to 0.45, putting WorldCrafter at 60.23\% instead of 60.56\%.
The gate retains 82.02\% of usable frames early in a session, 74.44\% late, and 62.50\% to 97.30\% across models, so it still removes more usable late frames, which the elapsed-time labels below address.
On 2,527 departed and valid rater-labeled pairs, DreamSim reaches an AUC of 0.84 for same-view and 0.96 for same-place labels.

\subsection{Known Change}

In \Cref{tab:knownchange}, the layout of a rendered world changes every 30\,s.
The rule passes all 223 pairs from the intact world, 63.2\% after half of the boxes move, 22.0\% after all boxes move and 13.0\% after the world is rebuilt.
Geometric verification still supports 99.3\% of the passing pairs after half of the boxes move, because the ground, sky, and unmoved boxes still match.
Raters judge none of the 177 labeled passing pairs from a changed world to be a consistent view.
\begin{table}[!tbp]
\centering
\caption{\textbf{Known Local Change in the Rendered World.} Boxes move or the world is rebuilt every 30\,s. Same View and Changed are rater shares of passes showing an intact or a changed scene.}
\label{tab:knownchange}
\renewcommand{\arraystretch}{1.1}
\footnotesize
\begin{fittab}{\linewidth}{l|cc|c|ccc}
\Xhline{0.8pt}
World & Pairs & Pass & Verified & Labeled & Same View & Changed \\
\midrule
Intact & 223 & \phantom{.}100 & \phantom{.}100 & 100 & \phantom{.}100 & \phantom{0}0.0 \\
50\% of Boxes Moved & 223 & 63.2 & 99.3 & 100 & \phantom{0}0.0 & \phantom{.}100 \\
All Boxes Moved & 223 & 22.0 & 71.4 & \phantom{0}48 & \phantom{0}0.0 & 85.4 \\
World Rebuilt & 223 & 13.0 & 96.6 & \phantom{0}29 & \phantom{0}0.0 & \phantom{.}100 \\
\Xhline{0.8pt}
\end{fittab}
\end{table}

\subsection{Rater Protocol and Elapsed-Time Label Study}
\label{app:hourlabels}
The 6 raters follow the same rater handbook as the main panel, including the attention checks, repeats and exclusion rules of the study. Part B presents each clip at 1 frame per second and omits the practice items.
For WorldCrafter~\cite{yu2026worldcrafter}, Alaya-EVOKE~\cite{yin2026evoke}, Lyra 2.0~\cite{shen2026lyra2}, WorldPlay2~\cite{zhang2026worldplay2} and AlayaWorld~\cite{team2026alayaworld}, the raters labeled all 392 eligible hour-tier pairs per model regardless of score, defined as pairs with a gap under 30\,s and a first visit before minute 20 or after minute 40, 1,960 pairs in total. All 6 pass the exclusion rules, with same-place Krippendorff's $\alpha=0.88$.
Compared with the 10-rater majority on the 395 natural pairs above that have a majority label, the 6-rater majority reaches a same-place Cohen's $\kappa=0.73$, with precision 70.83\% and recall 92.39\%, showing leniency and labeling 9.17\% of 120 non-revisit pairs as the same place.
We fixed the analysis, thresholds and primary models before labeling, designating WorldCrafter and Alaya-EVOKE as primary models and requiring a 95\% interval below zero and a Holm-adjusted sign-flip $p<0.05$.
WorldCrafter meets this criterion in \Cref{tab:hourlabels}, falling by $-16.72$ points $[-27.91, -6.09]$ with adjusted $p=0.009$, and the 6 individual raters show drops ranging from $-14.25$ to $-18.09$. Alaya-EVOKE does not meet it, at $-13.09$ $[-28.31, 2.49]$ with adjusted $p=0.11$. Among the secondary models, WorldPlay2 falls by $-9.29$ $[-23.67, 5.29]$ in same place but by $-18.83$ $[-32.77, -4.93]$ in same view, while Lyra 2.0 and AlayaWorld show no drop.
An earlier round using a shortened prompt and 7 different raters, whose labels we replaced with the current set, did not meet the criterion for WorldCrafter at $-12.28$ $[-23.68, -2.30]$ with adjusted $p=0.06$, indicating that the WorldCrafter result is sensitive to the labeling protocol.
The same-view rate, a secondary measure, changes by $-29.23$ points $[-41.75, -17.42]$ for WorldCrafter and stays below 3\% in both periods for Alaya-EVOKE.
The rule drops by $-25.27$ points on WorldCrafter, $-11.81$ on Alaya-EVOKE, $-8.89$ on Lyra 2.0, $-4.63$ on WorldPlay2 and $-2.03$ on AlayaWorld, and the differences from the labels have wide intervals.
At the 0.45 gate, the drop in the rule and the drop in the labels are indistinguishable, with differences of 8.55 points $[-4.66, 21.77]$ on WorldCrafter, $-1.28$ $[-15.31, 12.77]$ on Alaya-EVOKE, 10.67 $[-5.75, 26.71]$ on Lyra 2.0, $-4.66$ $[-18.56, 9.42]$ on WorldPlay2 and 6.09 $[-9.38, 21.88]$ on AlayaWorld.
The share of same-place pairs that pass drops from 95.57\% to 64.58\% on WorldCrafter, from 62.21\% to 45.34\% on Lyra 2.0 and from 31.13\% to 6.02\% on Alaya-EVOKE.
The validity gate blocks 13.37\% of early and 34.16\% of late same-place pairs on Lyra 2.0, and 1.48\% and 15.97\% on WorldCrafter, whereas Alaya-EVOKE loses them to departure and distance.
\Cref{tab:endpoints} reports the outcomes separately. The consistent-view label falls from 84.54\% to 41.62\% on WorldCrafter, stays under 3\% on Alaya-EVOKE, and does not fall on Lyra 2.0.
Passing pairs are labeled consistent at 87.11\% and 65.98\% on WorldCrafter, 81.48\% and 77.03\% on Lyra 2.0, and 14.71\% and 16.67\% on Alaya-EVOKE, showing that a pass does not guarantee preserved content for every model.
In part B, on clips of commanded turns and holds at both ends of hour sessions, the rater majority identifies 100.00\% of known-motion oracle clips correctly. DreamX-World drops from 62.50\% to 0.00\% correct, as raters could not judge any late clip, for a change of $-65.00$ $[-85.00, -43.33]$ at $p=0.004$, while HelixWorld drops from 83.33\% to 58.33\% with an interval spanning zero. The other 4 show no clear change.
\noindent\textbf{Equal-Flow Revisit Score.}
We also matched frames between the 2 visits of the study pairs in \Cref{tab:hourlabels} at equal accumulated optical flow and scored them as $1/(1+d)$ with DINOv2 distance $d$, following the revisit score of WorldMark~\cite{xu2026worldmark}.
This uses RAFT instead of SEA-RAFT, our commands and none of its gates, so it is not a full reproduction.
In points of this score, the within-session change is $-2.01$ $[-3.73, -0.29]$ for WorldCrafter, $0.03$ $[-1.91, 2.27]$ for Alaya-EVOKE and $-0.40$ $[-1.60, 0.83]$ for Lyra 2.0, matching the trend of the same-place labels on WorldCrafter and Lyra 2.0, and like those labels it compares 2 frames without checking whether they show a valid scene.
It ranks same-place labels at an AUC of 0.76, 0.75 and 0.85 compared to 0.64, 0.81 and 0.83 for DreamSim distance, showing that this continuous appearance measure separates places about as well as our distance, while our rule adds the departure and validity decisions that a continuous score lacks.

\begin{table*}[!tbp]
\centering
\caption{Rater Labels of Every Short-Gap Hour-Tier Pair. Same Place is the rater majority before 20 and after 40 minutes. $\Delta$ is paired within a session, late minus early, in points, over 38 sessions, with scene-resampled 95\% intervals. Early and Late pool pairs, while $\Delta$ averages sessions, so the columns need not subtract. Rule is the change in Revisit Success on the same pairs, and Labels $-$ Rule the paired difference.}
\label{tab:hourlabels}
\renewcommand{\arraystretch}{1.1}
\footnotesize
\begin{fittab}{\linewidth}{l|cc|cc|cc}
\Xhline{0.8pt}
Model & Early & Late & $\Delta$ Same Place & $\Delta$ Same View & Rule & Labels $-$ Rule \\
\midrule
\makebox[1.3em][l]{\raisebox{-0.17em}{\includegraphics[height=1em]{fig/icons/tencent.pdf}}}WorldCrafter & 98.07 & 77.84 & -16.72 [-27.91, -6.09] & -29.23 [-41.75, -17.42] & -25.27 & 8.55 [-4.66, 21.77] \\
\makebox[1.3em][l]{\raisebox{-0.17em}{\includegraphics[height=1em]{fig/icons/alaya.pdf}}}Alaya-EVOKE & 51.21 & 44.86 & -13.09 [-28.31, 2.49] & -1.32 [-6.30, 2.91] & -11.81 & -1.28 [-15.31, 12.77] \\
\makebox[1.3em][l]{\raisebox{-0.17em}{\includegraphics[height=1em]{fig/icons/nvidia.pdf}}}Lyra 2.0 & 83.09 & 87.03 & 1.78 [-9.89, 13.27] & 5.64 [-6.36, 17.54] & -8.89 & 10.67 [-5.75, 26.71] \\
\makebox[1.3em][l]{\raisebox{-0.17em}{\includegraphics[height=1em]{fig/icons/hunyuan.pdf}}}WorldPlay2 & 61.35 & 43.24 & -9.29 [-23.67, 5.29] & -18.83 [-32.77, -4.93] & -4.63 & -4.66 [-18.56, 9.42] \\
\makebox[1.3em][l]{\raisebox{-0.17em}{\includegraphics[height=1em]{fig/icons/alaya.pdf}}}AlayaWorld & 38.65 & 39.46 & 4.06 [-11.84, 19.90] & -1.32 [-8.50, 6.80] & -2.03 & 6.09 [-9.38, 21.88] \\
\Xhline{0.8pt}
\end{fittab}
\end{table*}

\begin{table*}[!tbp]
\centering
\caption{Revisit Endpoints by Period on the Pairs of the Elapsed-Time Study. Usable, Same Place and Consistent are rater majorities, and Rule is the pass rate of the revisit rule. Rejected is the share of usable pairs the validity gate rejects, and Consistent Passes the share of passing pairs labeled consistent.}
\label{tab:endpoints}
\renewcommand{\arraystretch}{1.1}
\footnotesize
\begin{fittab}{\linewidth}{ll|ccc|c|cc}
\Xhline{0.8pt}
Model & Period & Usable & Place & Consistent & Rule & Rejected & Cons. Passes \\
\midrule
\multirow{2}{*}{\makebox[1.3em][l]{\raisebox{-0.17em}{\includegraphics[height=1em]{fig/icons/tencent.pdf}}}WorldCrafter} & Early & 99.52 & 98.07 & 84.54 & 93.72 & 2.43 & 87.11 \\
 & Late & 87.03 & 77.84 & 41.62 & 52.43 & 20.50 & 65.98 \\
\hline
\multirow{2}{*}{\makebox[1.3em][l]{\raisebox{-0.17em}{\includegraphics[height=1em]{fig/icons/alaya.pdf}}}Alaya-EVOKE} & Early & 100.00 & 51.21 & 2.90 & 16.43 & 1.45 & 14.71 \\
 & Late & 100.00 & 44.86 & 1.62 & 3.24 & 0.00 & 16.67 \\
\hline
\multirow{2}{*}{\makebox[1.3em][l]{\raisebox{-0.17em}{\includegraphics[height=1em]{fig/icons/nvidia.pdf}}}Lyra 2.0} & Early & 99.03 & 83.09 & 58.45 & 52.17 & 15.61 & 81.48 \\
 & Late & 98.92 & 87.03 & 63.78 & 40.00 & 37.16 & 77.03 \\
\hline
\multirow{2}{*}{\makebox[1.3em][l]{\raisebox{-0.17em}{\includegraphics[height=1em]{fig/icons/hunyuan.pdf}}}WorldPlay2} & Early & 99.03 & 61.35 & 46.86 & 33.33 & 5.85 & 81.16 \\
 & Late & 98.38 & 43.24 & 25.95 & 17.84 & 9.89 & 69.70 \\
\hline
\multirow{2}{*}{\makebox[1.3em][l]{\raisebox{-0.17em}{\includegraphics[height=1em]{fig/icons/alaya.pdf}}}AlayaWorld} & Early & 61.84 & 38.65 & 12.56 & 9.66 & 23.44 & 50.00 \\
 & Late & 52.43 & 39.46 & 12.97 & 1.62 & 29.90 & 0.00 \\
\Xhline{0.8pt}
\end{fittab}
\end{table*}

\subsection{Prior Protocols on the Same Videos}
\label{app:prior}
Evaluating under rules closer to prior protocols changes the comparison.
DreamSim alone passes 89 of the 400 natural pairs, 46.07\% of which show the same place, while adding our 2 gates passes 44 pairs with 81.82\% at the same place and reduces same-place recall from 44.57\% to 39.13\% in \Cref{tab:protocolhuman}.
Removing the gates raises scores for the Static Baseline from 0.00\% to 100.00\%, for SolarWM~\cite{huang2026solarwm} from 0.00\% to 12.07\%, and for DreamX-World~\cite{team2026dreamx} from 0.05\% to 5.63\%, leaving a rank correlation of 0.50 with our gated ranking.
We transfer the action metrics of WorldRoamBench~\cite{xu2026worldroambench} and WorldMark~\cite{xu2026worldmark} by decoding actions from our pose estimates rather than reproducing their full pipelines. They match RRE on late control in \Cref{tab:prioraction}, as direction accuracy drops by 6.27 to 11.31 points for Alaya-EVOKE, SolarWM, HelixWorld and Echo-WM and by 39.70 points for DreamX-World.
We also adapt MemoryGain and NMR from R2M-Bench~\cite{gu2026r2mbench} to our trajectories and pairs in \Cref{tab:r2m,tab:r2moriginal}.
NMR under DreamSim has a 0.65 rank correlation with Revisit Success, and replacing DreamSim with LPIPS still ranks WorldCrafter first.
When baseline pairs are drawn from the whole session, late MemoryGain for DreamX-World increases by $+0.157$ $[0.037, 0.274]$ under DreamSim and $+0.266$ $[0.089, 0.435]$ under LPIPS because its late frames stall while earlier baseline pairs still vary.
Drawing the baseline within 2 minutes of the first visit removes this increase, moving the change to $-0.037$ $[-0.076, -0.010]$, and captures the drop for WorldCrafter at $-0.187$ $[-0.362, -0.022]$, so a time-local relative score could replace our gates at the hour scale.

\begin{table*}[!tbp]
\centering
\caption{Action Metrics of WorldRoamBench and WorldMark on All Sessions, Decoded from Our Pose Estimates. Strict comes from WorldRoamBench, and Direction, Purity, Stability and Latency in s come from WorldMark. The changes are last minus first 10 minutes of hour sessions without restarts, in points with session-resampled 95\% intervals. This adapts those metrics and does not reproduce their estimators or clips.}
\label{tab:prioraction}
\renewcommand{\arraystretch}{1.1}
\footnotesize
\begin{fittab}{\textwidth}{l|cccc|c|cc}
\Xhline{0.8pt}
Model & Strict & Direction & Purity & Stability & Latency & Strict Change & Direction Change \\
\midrule
\makebox[1.3em][l]{\raisebox{-0.17em}{\includegraphics[height=1em]{fig/icons/alibaba.pdf}}}ABot-World-0 & 67.46 & 86.49 & 68.98 & 39.20 & 0.44 & \phantom{0}\llap{+}0.54 [\phantom{0}-2.55, \phantom{0}+3.59] & \phantom{0}\llap{-}0.60 [\phantom{0}-1.70, \phantom{0}+0.41] \\
\makebox[1.3em][l]{\raisebox{-0.17em}{\includegraphics[height=1em]{fig/icons/skywork.pdf}}}Matrix-Game 2.0 & 74.24 & 94.67 & 86.04 & 68.40 & 0.19 & -- & -- \\
\makebox[1.3em][l]{\raisebox{-0.17em}{\includegraphics[height=1em]{fig/icons/zing.pdf}}}Zing-0.5 & 79.54 & 98.24 & 79.54 & 73.30 & 0.10 & -- & -- \\
\makebox[1.3em][l]{\raisebox{-0.17em}{\includegraphics[height=1em]{fig/icons/overworld.png}}}Waypoint-1.5 & 74.87 & 94.26 & 47.54 & 56.48 & 0.25 & \phantom{0}\llap{-}2.82 [\phantom{0}-6.25, \phantom{0}+0.65] & \phantom{0}\llap{-}2.87 [\phantom{0}-4.42, \phantom{0}-1.48] \\
\makebox[1.3em][l]{\raisebox{-0.17em}{\includegraphics[height=1em]{fig/icons/robbyant.png}}}LingBot-World 2.0\textsubscript{1.3B} & 62.13 & 85.87 & 79.32 & 46.88 & 0.30 & -- & -- \\
\makebox[1.3em][l]{\raisebox{-0.17em}{\includegraphics[height=1em]{fig/icons/tencent.pdf}}}WorldCrafter & 81.13 & 96.79 & 86.28 & 71.29 & 0.12 & \phantom{0}\llap{-}2.47 [\phantom{0}-6.61, \phantom{0}+1.47] & \phantom{0}\llap{-}1.13 [\phantom{0}-2.63, \phantom{0}+0.33] \\
\makebox[1.3em][l]{\raisebox{-0.17em}{\includegraphics[height=1em]{fig/icons/alibaba.pdf}}}DreamX-World & 57.86 & 83.92 & 78.60 & 48.42 & 0.50 & \llap{-}13.73 [-17.47, -10.12] & \llap{-}39.70 [-42.48, -36.83] \\
\makebox[1.3em][l]{\raisebox{-0.17em}{\includegraphics[height=1em]{fig/icons/riemann.png}}}Matrix-Game 3.5 & 67.81 & 90.41 & 81.81 & 55.65 & 0.17 & -- & -- \\
\makebox[1.3em][l]{\raisebox{-0.17em}{\includegraphics[height=1em]{fig/icons/nvidia.pdf}}}SANA-WM & 78.87 & 95.60 & 84.57 & 55.75 & 0.21 & -- & -- \\
\makebox[1.3em][l]{\raisebox{-0.17em}{\includegraphics[height=1em]{fig/icons/alaya.pdf}}}Alaya-EVOKE & 71.05 & 90.72 & 82.66 & 61.80 & 0.56 & \phantom{0}\llap{-}4.73 [\phantom{0}-7.90, \phantom{0}-1.73] & \phantom{0}\llap{-}6.27 [\phantom{0}-8.10, \phantom{0}-4.50] \\
\makebox[1.3em][l]{\raisebox{-0.17em}{\includegraphics[height=1em]{fig/icons/robbyant.png}}}LingBot-World 2.0\textsubscript{14B} & 74.98 & 98.70 & 82.80 & 73.14 & 0.09 & -- & -- \\
\makebox[1.3em][l]{\raisebox{-0.17em}{\includegraphics[height=1em]{fig/icons/cuhk.png}}}SolarWM & 52.96 & 64.94 & 73.31 & 23.06 & 0.49 & \phantom{0}\llap{-}1.59 [\phantom{0}-4.39, \phantom{0}+1.30] & \llap{-}11.31 [-13.49, \phantom{0}-9.20] \\
\makebox[1.3em][l]{\raisebox{-0.17em}{\includegraphics[height=1em]{fig/icons/hunyuan.pdf}}}WorldPlay2 & 67.12 & 90.18 & 78.69 & 74.02 & 0.48 & -- & -- \\
\makebox[1.3em][l]{\raisebox{-0.17em}{\includegraphics[height=1em]{fig/icons/helix.png}}}HelixWorld & 69.79 & 91.00 & 83.82 & 44.01 & 0.24 & \phantom{0}\llap{-}1.60 [\phantom{0}-4.33, \phantom{0}+1.40] & \phantom{0}\llap{-}8.57 [-11.17, \phantom{0}-6.10] \\
\makebox[1.3em][l]{\raisebox{-0.17em}{\includegraphics[height=1em]{fig/icons/jd.png}}}Echo-WM & 78.62 & 96.81 & 86.89 & 59.23 & 0.12 & \phantom{0}\llap{-}3.69 [\phantom{0}-6.81, \phantom{0}-0.96] & \phantom{0}\llap{-}7.99 [-11.19, \phantom{0}-5.07] \\
\makebox[1.3em][l]{\raisebox{-0.17em}{\includegraphics[height=1em]{fig/icons/alaya.pdf}}}AlayaWorld & 49.64 & 58.24 & 54.75 & 26.89 & 0.79 & \phantom{0}\llap{+}0.62 [\phantom{0}-1.88, \phantom{0}+3.25] & \phantom{0}\llap{-}2.49 [\phantom{0}-4.08, \phantom{0}-0.75] \\
\makebox[1.3em][l]{\raisebox{-0.17em}{\includegraphics[height=1em]{fig/icons/nvidia.pdf}}}Lyra 2.0 & 74.21 & 94.30 & 84.72 & 69.23 & 0.28 & -- & -- \\
\Xhline{0.8pt}
\end{fittab}
\end{table*}

\begin{table*}[!tbp]
\centering
\caption{Relative Calibration of R2M-Bench on Our Videos, DreamSim Family Only, on 84 Tier-Stratified Sessions and the Hour Tier. MemoryGain and NMR use a gap-matched non-revisit and a 1-second pair from the same rollout, without gates, and baseline pairs come from any time in the session. Late Change is the MemoryGain of short-gap hour pairs after minute 40 minus before minute 20, session-resampled.}
\label{tab:r2m}
\renewcommand{\arraystretch}{1.1}
\footnotesize
\begin{fittab}{\textwidth}{l|c|cc|c}
\Xhline{0.8pt}
Model & Pairs & MemoryGain & NMR & Late Change \\
\midrule
\makebox[1.3em][l]{\raisebox{-0.17em}{\includegraphics[height=1em]{fig/icons/tencent.pdf}}}WorldCrafter & 2322 & 0.287 & 0.586 & \llap{-}0.085 [-0.222, +0.054] \\
\makebox[1.3em][l]{\raisebox{-0.17em}{\includegraphics[height=1em]{fig/icons/alaya.pdf}}}Alaya-EVOKE & 2322 & 0.127 & 0.329 & \llap{+}0.053 [-0.050, +0.167] \\
\makebox[1.3em][l]{\raisebox{-0.17em}{\includegraphics[height=1em]{fig/icons/jd.png}}}Echo-WM & 2322 & 0.114 & 0.293 & \llap{-}0.066 [-0.210, +0.062] \\
\makebox[1.3em][l]{\raisebox{-0.17em}{\includegraphics[height=1em]{fig/icons/hunyuan.pdf}}}WorldPlay2 & 2322 & \llap{-}0.002 & \llap{-}0.004 & \llap{-}0.048 [-0.143, +0.045] \\
\makebox[1.3em][l]{\raisebox{-0.17em}{\includegraphics[height=1em]{fig/icons/nvidia.pdf}}}Lyra 2.0 & 2322 & \llap{-}0.011 & \llap{-}0.020 & \llap{-}0.033 [-0.161, +0.088] \\
\makebox[1.3em][l]{\raisebox{-0.17em}{\includegraphics[height=1em]{fig/icons/helix.png}}}HelixWorld & 2322 & \llap{-}0.025 & \llap{-}0.054 & \llap{+}0.183 [+0.131, +0.236] \\
\makebox[1.3em][l]{\raisebox{-0.17em}{\includegraphics[height=1em]{fig/icons/nvidia.pdf}}}SANA-WM & 2322 & \llap{-}0.068 & \llap{-}0.158 & \llap{+}0.020 [-0.093, +0.137] \\
\makebox[1.3em][l]{\raisebox{-0.17em}{\includegraphics[height=1em]{fig/icons/skywork.pdf}}}Matrix-Game 2.0 & 2322 & \llap{-}0.120 & \llap{-}0.213 & \llap{+}0.056 [-0.076, +0.185] \\
\makebox[1.3em][l]{\raisebox{-0.17em}{\includegraphics[height=1em]{fig/icons/robbyant.png}}}LingBot-World 2.0\textsubscript{14B} & 2322 & \llap{-}0.102 & \llap{-}0.225 & \llap{+}0.020 [-0.062, +0.101] \\
\makebox[1.3em][l]{\raisebox{-0.17em}{\includegraphics[height=1em]{fig/icons/alaya.pdf}}}AlayaWorld & 2322 & \llap{-}0.134 & \llap{-}0.299 & \llap{-}0.004 [-0.114, +0.126] \\
\makebox[1.3em][l]{\raisebox{-0.17em}{\includegraphics[height=1em]{fig/icons/zing.pdf}}}Zing-0.5 & 2322 & \llap{-}0.142 & \llap{-}0.302 & \llap{-}0.021 [-0.090, +0.044] \\
\makebox[1.3em][l]{\raisebox{-0.17em}{\includegraphics[height=1em]{fig/icons/alibaba.pdf}}}ABot-World-0 & 2322 & \llap{-}0.156 & \llap{-}0.316 & \llap{+}0.041 [-0.064, +0.150] \\
\makebox[1.3em][l]{\raisebox{-0.17em}{\includegraphics[height=1em]{fig/icons/robbyant.png}}}LingBot-World 2.0\textsubscript{1.3B} & 2322 & \llap{-}0.139 & \llap{-}0.355 & \llap{+}0.062 [-0.010, +0.134] \\
\makebox[1.3em][l]{\raisebox{-0.17em}{\includegraphics[height=1em]{fig/icons/riemann.png}}}Matrix-Game 3.5 & 2322 & \llap{-}0.200 & \llap{-}0.470 & \llap{+}0.073 [-0.020, +0.169] \\
\makebox[1.3em][l]{\raisebox{-0.17em}{\includegraphics[height=1em]{fig/icons/overworld.png}}}Waypoint-1.5 & 2322 & \llap{-}0.232 & \llap{-}0.511 & \llap{+}0.040 [-0.055, +0.124] \\
\makebox[1.3em][l]{\raisebox{-0.17em}{\includegraphics[height=1em]{fig/icons/alibaba.pdf}}}DreamX-World & 2322 & \llap{-}0.283 & \llap{-}0.785 & \llap{+}0.157 [+0.037, +0.274] \\
\makebox[1.3em][l]{\raisebox{-0.17em}{\includegraphics[height=1em]{fig/icons/cuhk.png}}}SolarWM & 2322 & \llap{-}0.474 & \llap{-}1.728 & \llap{+}0.134 [+0.051, +0.262] \\
\Xhline{0.8pt}
\end{fittab}
\end{table*}

\begin{table*}[!tbp]
\centering
\caption{Our Adaptation of R2M-Bench under LPIPS. Baselines are non-revisit pairs of the same gap from any time in the session or starting within 2 minutes of the first visit. Late Change is the MemoryGain of short-gap hour pairs after minute 40 minus before minute 20, session-resampled.}
\label{tab:r2moriginal}
\renewcommand{\arraystretch}{1.1}
\footnotesize
\begin{fittab}{\textwidth}{l|c|cc|c|cc}
\Xhline{0.8pt}
Model & Pairs & Gain & NMR & Local Gain & Late Change & Late Change, Local \\
\midrule
\makebox[1.3em][l]{\raisebox{-0.17em}{\includegraphics[height=1em]{fig/icons/tencent.pdf}}}WorldCrafter & 2110 & 0.256 & 0.439 & 0.272 & \llap{-}0.040 [-0.212, +0.146] & \llap{-}0.187 [-0.362, -0.022] \\
\makebox[1.3em][l]{\raisebox{-0.17em}{\includegraphics[height=1em]{fig/icons/alaya.pdf}}}Alaya-EVOKE & 2110 & 0.114 & 0.202 & 0.127 & \llap{-}0.006 [-0.134, +0.096] & \llap{+}0.038 [-0.062, +0.150] \\
\makebox[1.3em][l]{\raisebox{-0.17em}{\includegraphics[height=1em]{fig/icons/jd.png}}}Echo-WM & 2110 & 0.041 & 0.085 & 0.040 & \llap{+}0.030 [-0.119, +0.163] & \llap{-}0.046 [-0.120, +0.017] \\
\makebox[1.3em][l]{\raisebox{-0.17em}{\includegraphics[height=1em]{fig/icons/helix.png}}}HelixWorld & 2110 & 0.026 & 0.044 & 0.020 & \llap{-}0.055 [-0.227, +0.093] & \llap{+}0.088 [-0.030, +0.194] \\
\makebox[1.3em][l]{\raisebox{-0.17em}{\includegraphics[height=1em]{fig/icons/nvidia.pdf}}}Lyra 2.0 & 2110 & 0.001 & 0.001 & 0.030 & \llap{-}0.021 [-0.197, +0.169] & \llap{-}0.101 [-0.173, -0.030] \\
\makebox[1.3em][l]{\raisebox{-0.17em}{\includegraphics[height=1em]{fig/icons/hunyuan.pdf}}}WorldPlay2 & 2110 & \llap{-}0.026 & \llap{-}0.044 & 0.014 & \llap{+}0.050 [-0.016, +0.117] & \llap{+}0.105 [+0.033, +0.176] \\
\makebox[1.3em][l]{\raisebox{-0.17em}{\includegraphics[height=1em]{fig/icons/nvidia.pdf}}}SANA-WM & 2110 & \llap{-}0.035 & \llap{-}0.075 & \llap{-}0.027 & \llap{+}0.039 [-0.103, +0.184] & \llap{-}0.012 [-0.077, +0.049] \\
\makebox[1.3em][l]{\raisebox{-0.17em}{\includegraphics[height=1em]{fig/icons/skywork.pdf}}}Matrix-Game 2.0 & 2110 & \llap{-}0.054 & \llap{-}0.089 & \llap{-}0.035 & \llap{+}0.175 [-0.004, +0.391] & \llap{-}0.054 [-0.131, +0.040] \\
\makebox[1.3em][l]{\raisebox{-0.17em}{\includegraphics[height=1em]{fig/icons/robbyant.png}}}LingBot-World 2.0\textsubscript{1.3B} & 2110 & \llap{-}0.063 & \llap{-}0.111 & \llap{-}0.018 & \llap{+}0.035 [-0.035, +0.105] & \llap{+}0.005 [-0.040, +0.046] \\
\makebox[1.3em][l]{\raisebox{-0.17em}{\includegraphics[height=1em]{fig/icons/zing.pdf}}}Zing-0.5 & 2110 & \llap{-}0.073 & \llap{-}0.124 & \llap{-}0.032 & \llap{-}0.000 [-0.054, +0.059] & \llap{-}0.003 [-0.055, +0.059] \\
\makebox[1.3em][l]{\raisebox{-0.17em}{\includegraphics[height=1em]{fig/icons/overworld.png}}}Waypoint-1.5 & 2110 & \llap{-}0.095 & \llap{-}0.180 & \llap{-}0.085 & \llap{+}0.011 [-0.059, +0.084] & \llap{-}0.020 [-0.075, +0.032] \\
\makebox[1.3em][l]{\raisebox{-0.17em}{\includegraphics[height=1em]{fig/icons/robbyant.png}}}LingBot-World 2.0\textsubscript{14B} & 2110 & \llap{-}0.108 & \llap{-}0.207 & \llap{-}0.043 & \llap{+}0.032 [-0.035, +0.110] & \llap{-}0.014 [-0.058, +0.029] \\
\makebox[1.3em][l]{\raisebox{-0.17em}{\includegraphics[height=1em]{fig/icons/alibaba.pdf}}}ABot-World-0 & 2110 & \llap{-}0.122 & \llap{-}0.225 & \llap{-}0.098 & \llap{+}0.033 [-0.042, +0.111] & \llap{+}0.044 [-0.005, +0.100] \\
\makebox[1.3em][l]{\raisebox{-0.17em}{\includegraphics[height=1em]{fig/icons/alaya.pdf}}}AlayaWorld & 2110 & \llap{-}0.149 & \llap{-}0.296 & 0.025 & \llap{+}0.036 [-0.101, +0.160] & \llap{+}0.003 [-0.071, +0.080] \\
\makebox[1.3em][l]{\raisebox{-0.17em}{\includegraphics[height=1em]{fig/icons/riemann.png}}}Matrix-Game 3.5 & 2110 & \llap{-}0.188 & \llap{-}0.389 & \llap{-}0.043 & \llap{+}0.073 [-0.029, +0.197] & \llap{-}0.040 [-0.143, +0.057] \\
\makebox[1.3em][l]{\raisebox{-0.17em}{\includegraphics[height=1em]{fig/icons/alibaba.pdf}}}DreamX-World & 2110 & \llap{-}0.378 & \llap{-}1.453 & \llap{-}0.028 & \llap{+}0.266 [+0.089, +0.435] & \llap{-}0.037 [-0.076, -0.010] \\
\makebox[1.3em][l]{\raisebox{-0.17em}{\includegraphics[height=1em]{fig/icons/cuhk.png}}}SolarWM & 2110 & \llap{-}0.459 & \llap{-}1.843 & \llap{-}0.168 & \llap{+}0.193 [+0.064, +0.344] & \llap{+}0.042 [-0.005, +0.100] \\
\Xhline{0.8pt}
\end{fittab}
\end{table*}

\begin{table}[!tbp]
\centering
\caption{The Same Videos under Closer Protocols. Strict lowers the DreamSim threshold to 0.05, Closed also requires the measured rotation and displacement between the 2 visits to close, Ungated drops the departure and validity gates, Gain subtracts the pass rate of same-rollout non-revisits, and the last 2 columns restrict Revisit Success to one tier.}
\label{tab:protocolmodels}
\renewcommand{\arraystretch}{1.1}
\footnotesize
\begin{fittab}{\linewidth}{l|ccc|cc|cc}
\Xhline{0.8pt}
Model & Ours & Strict & Closed & Ungated & Gain & 1 min & 1 h \\
\midrule
\makebox[1.3em][l]{\raisebox{-0.17em}{\includegraphics[height=1em]{fig/icons/static.pdf}}}Static Baseline & \phantom{0}0.00 & \phantom{0}0.00 & \phantom{0}0.00 & 100.00 & -- & \phantom{0}0.00 & \phantom{0}0.00 \\
\makebox[1.3em][l]{\raisebox{-0.17em}{\includegraphics[height=1em]{fig/icons/alibaba.pdf}}}ABot-World-0 & \phantom{0}0.04 & \phantom{0}0.00 & \phantom{0}0.03 & \phantom{00}0.12 & \phantom{0}0.04 & \phantom{0}0.00 & \phantom{0}0.06 \\
\makebox[1.3em][l]{\raisebox{-0.17em}{\includegraphics[height=1em]{fig/icons/skywork.pdf}}}Matrix-Game 2.0 & \phantom{0}0.00 & \phantom{0}0.00 & \phantom{0}0.00 & \phantom{00}1.01 & \phantom{0}0.00 & \phantom{0}0.00 & \phantom{0}0.02 \\
\makebox[1.3em][l]{\raisebox{-0.17em}{\includegraphics[height=1em]{fig/icons/zing.pdf}}}Zing-0.5 & \phantom{0}1.34 & \phantom{0}0.36 & \phantom{0}1.01 & \phantom{00}1.38 & \phantom{0}0.24 & \phantom{0}6.20 & \phantom{0}0.55 \\
\makebox[1.3em][l]{\raisebox{-0.17em}{\includegraphics[height=1em]{fig/icons/overworld.png}}}Waypoint-1.5 & \phantom{0}0.00 & \phantom{0}0.00 & \phantom{0}0.00 & \phantom{00}0.00 & \phantom{0}0.00 & \phantom{0}0.00 & \phantom{0}0.00 \\
\makebox[1.3em][l]{\raisebox{-0.17em}{\includegraphics[height=1em]{fig/icons/robbyant.png}}}LingBot-World 2.0\textsubscript{1.3B} & \phantom{0}0.86 & \phantom{0}0.33 & \phantom{0}0.11 & \phantom{00}1.95 & \phantom{0}\llap{-}3.82 & \phantom{0}0.63 & \phantom{0}0.63 \\
\makebox[1.3em][l]{\raisebox{-0.17em}{\includegraphics[height=1em]{fig/icons/tencent.pdf}}}WorldCrafter & 60.56 & 36.70 & 36.13 & \phantom{0}62.26 & 60.19 & 93.08 & 43.04 \\
\makebox[1.3em][l]{\raisebox{-0.17em}{\includegraphics[height=1em]{fig/icons/alibaba.pdf}}}DreamX-World & \phantom{0}0.05 & \phantom{0}0.00 & \phantom{0}0.05 & \phantom{00}5.63 & \phantom{0}\llap{-}0.77 & \phantom{0}0.38 & \phantom{0}0.00 \\
\makebox[1.3em][l]{\raisebox{-0.17em}{\includegraphics[height=1em]{fig/icons/riemann.png}}}Matrix-Game 3.5 & \phantom{0}1.17 & \phantom{0}0.08 & \phantom{0}1.04 & \phantom{00}1.53 & \phantom{0}1.17 & \phantom{0}2.61 & \phantom{0}0.88 \\
\makebox[1.3em][l]{\raisebox{-0.17em}{\includegraphics[height=1em]{fig/icons/nvidia.pdf}}}SANA-WM & \phantom{0}0.03 & \phantom{0}0.00 & \phantom{0}0.03 & \phantom{00}0.31 & \phantom{0}\llap{-}0.06 & \phantom{0}0.00 & \phantom{0}0.12 \\
\makebox[1.3em][l]{\raisebox{-0.17em}{\includegraphics[height=1em]{fig/icons/alaya.pdf}}}Alaya-EVOKE & 18.92 & \phantom{0}7.95 & \phantom{0}8.71 & \phantom{0}19.45 & 17.66 & 51.29 & \phantom{0}6.15 \\
\makebox[1.3em][l]{\raisebox{-0.17em}{\includegraphics[height=1em]{fig/icons/robbyant.png}}}LingBot-World 2.0\textsubscript{14B} & \phantom{0}0.75 & \phantom{0}0.06 & \phantom{0}0.67 & \phantom{00}0.77 & \phantom{0}0.48 & \phantom{0}2.41 & \phantom{0}0.32 \\
\makebox[1.3em][l]{\raisebox{-0.17em}{\includegraphics[height=1em]{fig/icons/cuhk.png}}}SolarWM & \phantom{0}0.00 & \phantom{0}0.00 & \phantom{0}0.00 & \phantom{0}12.07 & \phantom{0}0.00 & \phantom{0}0.00 & \phantom{0}0.00 \\
\makebox[1.3em][l]{\raisebox{-0.17em}{\includegraphics[height=1em]{fig/icons/hunyuan.pdf}}}WorldPlay2 & \phantom{0}7.73 & \phantom{0}2.78 & \phantom{0}4.75 & \phantom{00}7.99 & \phantom{0}6.45 & 25.12 & \phantom{0}5.10 \\
\makebox[1.3em][l]{\raisebox{-0.17em}{\includegraphics[height=1em]{fig/icons/helix.png}}}HelixWorld & \phantom{0}1.30 & \phantom{0}0.02 & \phantom{0}0.64 & \phantom{00}7.20 & \phantom{0}0.84 & 10.74 & \phantom{0}0.36 \\
\makebox[1.3em][l]{\raisebox{-0.17em}{\includegraphics[height=1em]{fig/icons/jd.png}}}Echo-WM & \phantom{0}1.20 & \phantom{0}0.00 & \phantom{0}0.28 & \phantom{00}1.53 & \phantom{0}1.02 & \phantom{0}4.59 & \phantom{0}0.58 \\
\makebox[1.3em][l]{\raisebox{-0.17em}{\includegraphics[height=1em]{fig/icons/alaya.pdf}}}AlayaWorld & 22.26 & 14.58 & \phantom{0}3.20 & \phantom{0}25.29 & 20.21 & 41.64 & 19.29 \\
\makebox[1.3em][l]{\raisebox{-0.17em}{\includegraphics[height=1em]{fig/icons/nvidia.pdf}}}Lyra 2.0 & 12.93 & \phantom{0}6.18 & \phantom{0}9.15 & \phantom{0}14.59 & 12.10 & 45.07 & \phantom{0}7.43 \\
\Xhline{0.8pt}
\end{fittab}
\end{table}

\begin{table}[!tbp]
\centering
\caption{Pass Rules against Absolute Human Labels on the Same Natural Pairs.}
\label{tab:protocolhuman}
\renewcommand{\arraystretch}{1.1}
\footnotesize
\begin{fittab}{\linewidth}{l|c|cc|c}
\Xhline{0.8pt}
Rule & Passing & Same Place & Same View & Same-Place Recall \\
\midrule
DreamSim only & 89 & 46.07 & 34.83 & 44.57 \\
With validity & 66 & 62.12 & 46.97 & 44.57 \\
With departure & 50 & 72.00 & 54.00 & 39.13 \\
Both gates (ours) & 44 & 81.82 & 61.36 & 39.13 \\
\Xhline{0.8pt}
\end{fittab}
\end{table}

\section{Additional Experiments}
\label{app:results}

This section reports full-benchmark breakdowns, a development set for daily use, control and revisit diagnostics over long sessions, memory and adapter ablations, seed stability, efficiency and session-type effects.

\subsection{Full-Benchmark Breakdowns}
\label{app:breakdowns}

\Cref{tab:tiers,tab:types} break down Motion Accuracy and Revisit Success by duration tier and session role across all \nNMain sessions of the full benchmark, which totals \nHoursMain hours, and \Cref{tab:tierclosed} gives Closed per tier.
Because every scene appears once in each tier, confidence intervals across multiple tiers resample the \nNPerTier scenes and group all sessions from the same scene together.

\begin{table*}[!tbp]
\centering
\caption{Motion Accuracy and Revisit Success per Tier on All 840 Sessions. Each tier has 120 sessions with distinct scenes, and First 2 Min covers the initial 2 minutes of every session.}
\label{tab:tiers}
\renewcommand{\arraystretch}{1.1}
\footnotesize
\begin{fittab}{\textwidth}{l|ccccccc|c|ccccccc}
\Xhline{0.8pt}
 & \multicolumn{8}{c|}{Motion Accuracy} & \multicolumn{7}{c}{Revisit Success} \\
\multirow{-2}{*}{Model} & L1 & L2 & L3 & L4 & L5 & L6 & H & First 2 Min & L1 & L2 & L3 & L4 & L5 & L6 & H \\
\midrule
\makebox[1.3em][l]{\raisebox{-0.17em}{\includegraphics[height=1em]{fig/icons/static.pdf}}}Static Baseline & \phantom{0}0.00 & \phantom{0}0.03 & \phantom{0}0.04 & \phantom{0}0.02 & \phantom{0}0.02 & \phantom{0}0.04 & \phantom{0}0.03 & \phantom{0}0.02 & \phantom{0}0.00 & \phantom{0}0.00 & \phantom{0}0.00 & \phantom{0}0.00 & \phantom{0}0.00 & \phantom{0}0.00 & \phantom{0}0.00 \\
\makebox[1.3em][l]{\raisebox{-0.17em}{\includegraphics[height=1em]{fig/icons/alibaba.pdf}}}ABot-World-0 & 33.92 & 29.61 & 27.97 & 22.88 & 23.55 & 20.41 & 20.33 & 27.04 & \phantom{0}0.00 & \phantom{0}0.00 & \phantom{0}0.00 & \phantom{0}0.00 & \phantom{0}0.11 & \phantom{0}0.08 & \phantom{0}0.06 \\
\makebox[1.3em][l]{\raisebox{-0.17em}{\includegraphics[height=1em]{fig/icons/skywork.pdf}}}Matrix-Game 2.0 & 66.45 & 63.67 & 60.43 & 56.78 & 50.48 & 49.90 & 47.34 & 58.22 & \phantom{0}0.00 & \phantom{0}0.00 & \phantom{0}0.00 & \phantom{0}0.00 & \phantom{0}0.00 & \phantom{0}0.00 & \phantom{0}0.02 \\
\makebox[1.3em][l]{\raisebox{-0.17em}{\includegraphics[height=1em]{fig/icons/zing.pdf}}}Zing-0.5 & 47.70 & 45.73 & 40.36 & 37.23 & 37.20 & 33.76 & 34.46 & 41.61 & \phantom{0}6.20 & \phantom{0}2.40 & \phantom{0}0.35 & \phantom{0}0.57 & \phantom{0}0.63 & \phantom{0}0.80 & \phantom{0}0.55 \\
\makebox[1.3em][l]{\raisebox{-0.17em}{\includegraphics[height=1em]{fig/icons/overworld.png}}}Waypoint-1.5 & 33.84 & 24.98 & 21.83 & 17.70 & 18.13 & 16.09 & 15.24 & 24.54 & \phantom{0}0.00 & \phantom{0}0.00 & \phantom{0}0.00 & \phantom{0}0.00 & \phantom{0}0.00 & \phantom{0}0.00 & \phantom{0}0.00 \\
\makebox[1.3em][l]{\raisebox{-0.17em}{\includegraphics[height=1em]{fig/icons/robbyant.png}}}LingBot-World 2.0\textsubscript{1.3B} & 42.57 & 42.73 & 41.23 & 39.02 & 40.52 & 38.13 & 36.58 & 32.50 & \phantom{0}0.63 & \phantom{0}0.84 & \phantom{0}0.93 & \phantom{0}0.69 & \phantom{0}1.31 & \phantom{0}0.85 & \phantom{0}0.63 \\
\makebox[1.3em][l]{\raisebox{-0.17em}{\includegraphics[height=1em]{fig/icons/tencent.pdf}}}WorldCrafter & 81.32 & 76.99 & 77.06 & 72.81 & 68.23 & 64.29 & 62.06 & 71.91 & 93.08 & 87.85 & 66.56 & 57.72 & 51.56 & 43.82 & 43.04 \\
\makebox[1.3em][l]{\raisebox{-0.17em}{\includegraphics[height=1em]{fig/icons/alibaba.pdf}}}DreamX-World & 39.11 & 41.46 & 40.98 & 38.67 & 27.51 & 16.37 & 11.67 & 30.36 & \phantom{0}0.38 & \phantom{0}0.00 & \phantom{0}0.00 & \phantom{0}0.02 & \phantom{0}0.00 & \phantom{0}0.08 & \phantom{0}0.00 \\
\makebox[1.3em][l]{\raisebox{-0.17em}{\includegraphics[height=1em]{fig/icons/riemann.png}}}Matrix-Game 3.5 & 51.54 & 36.45 & 32.40 & 27.47 & 23.56 & 23.65 & 21.02 & 36.78 & \phantom{0}2.61 & \phantom{0}1.20 & \phantom{0}0.37 & \phantom{0}1.29 & \phantom{0}1.43 & \phantom{0}0.97 & \phantom{0}0.88 \\
\makebox[1.3em][l]{\raisebox{-0.17em}{\includegraphics[height=1em]{fig/icons/nvidia.pdf}}}SANA-WM & 52.67 & 48.59 & 46.02 & 41.05 & 41.09 & 40.03 & 38.69 & 42.31 & \phantom{0}0.00 & \phantom{0}0.10 & \phantom{0}0.00 & \phantom{0}0.00 & \phantom{0}0.00 & \phantom{0}0.00 & \phantom{0}0.12 \\
\makebox[1.3em][l]{\raisebox{-0.17em}{\includegraphics[height=1em]{fig/icons/alaya.pdf}}}Alaya-EVOKE & 57.93 & 50.87 & 44.82 & 40.84 & 38.05 & 33.25 & 33.88 & 48.30 & 51.29 & 31.00 & 29.43 & 13.39 & 11.44 & \phantom{0}6.06 & \phantom{0}6.15 \\
\makebox[1.3em][l]{\raisebox{-0.17em}{\includegraphics[height=1em]{fig/icons/robbyant.png}}}LingBot-World 2.0\textsubscript{14B} & 72.70 & 65.56 & 66.07 & 65.29 & 64.32 & 60.72 & 61.51 & 69.31 & \phantom{0}2.41 & \phantom{0}1.76 & \phantom{0}0.29 & \phantom{0}0.30 & \phantom{0}0.81 & \phantom{0}0.23 & \phantom{0}0.32 \\
\makebox[1.3em][l]{\raisebox{-0.17em}{\includegraphics[height=1em]{fig/icons/cuhk.png}}}SolarWM & 42.86 & 29.83 & 23.11 & 18.12 & 14.23 & 12.36 & 10.64 & 32.56 & \phantom{0}0.00 & \phantom{0}0.00 & \phantom{0}0.00 & \phantom{0}0.00 & \phantom{0}0.00 & \phantom{0}0.00 & \phantom{0}0.00 \\
\makebox[1.3em][l]{\raisebox{-0.17em}{\includegraphics[height=1em]{fig/icons/hunyuan.pdf}}}WorldPlay2 & 34.14 & 29.29 & 25.59 & 25.26 & 27.56 & 23.50 & 23.80 & 29.71 & 25.12 & \phantom{0}9.89 & \phantom{0}4.73 & \phantom{0}3.33 & \phantom{0}7.44 & \phantom{0}5.63 & \phantom{0}5.10 \\
\makebox[1.3em][l]{\raisebox{-0.17em}{\includegraphics[height=1em]{fig/icons/helix.png}}}HelixWorld & 59.90 & 53.94 & 51.80 & 45.05 & 40.38 & 36.57 & 32.62 & 46.78 & 10.74 & \phantom{0}0.54 & \phantom{0}0.31 & \phantom{0}0.17 & \phantom{0}0.32 & \phantom{0}0.22 & \phantom{0}0.36 \\
\makebox[1.3em][l]{\raisebox{-0.17em}{\includegraphics[height=1em]{fig/icons/jd.png}}}Echo-WM & 61.25 & 55.48 & 51.51 & 48.05 & 43.89 & 42.87 & 43.23 & 54.21 & \phantom{0}4.59 & \phantom{0}0.69 & \phantom{0}0.40 & \phantom{0}2.16 & \phantom{0}0.79 & \phantom{0}0.47 & \phantom{0}0.58 \\
\makebox[1.3em][l]{\raisebox{-0.17em}{\includegraphics[height=1em]{fig/icons/alaya.pdf}}}AlayaWorld & 23.67 & 16.24 & 11.11 & \phantom{0}8.37 & \phantom{0}7.58 & \phantom{0}6.00 & \phantom{0}6.43 & 18.18 & 41.64 & 31.19 & 22.81 & 17.01 & 14.51 & 19.07 & 19.29 \\
\makebox[1.3em][l]{\raisebox{-0.17em}{\includegraphics[height=1em]{fig/icons/nvidia.pdf}}}Lyra 2.0 & 60.98 & 63.37 & 58.87 & 58.06 & 54.54 & 52.59 & 53.14 & 65.95 & 45.07 & 16.58 & 10.71 & \phantom{0}8.87 & \phantom{0}7.63 & \phantom{0}7.78 & \phantom{0}7.43 \\
\Xhline{0.8pt}
\end{fittab}
\end{table*}

\begin{table}[!tbp]
\centering
\caption{Closed per Tier on All 840 Sessions. Closed is Revisit Success with the measured rotation and displacement between the 2 visits also closed.}
\label{tab:tierclosed}
\renewcommand{\arraystretch}{1.1}
\footnotesize
\begin{fittab}{\linewidth}{l|ccccccc}
\Xhline{0.8pt}
Model & L1 & L2 & L3 & L4 & L5 & L6 & H \\
\midrule
\makebox[1.3em][l]{\raisebox{-0.17em}{\includegraphics[height=1em]{fig/icons/static.pdf}}}Static Baseline & \phantom{0}0.00 & \phantom{0}0.00 & \phantom{0}0.00 & \phantom{0}0.00 & \phantom{0}0.00 & \phantom{0}0.00 & \phantom{0}0.00 \\
\makebox[1.3em][l]{\raisebox{-0.17em}{\includegraphics[height=1em]{fig/icons/alibaba.pdf}}}ABot-World-0 & \phantom{0}0.00 & \phantom{0}0.00 & \phantom{0}0.00 & \phantom{0}0.00 & \phantom{0}0.11 & \phantom{0}0.00 & \phantom{0}0.06 \\
\makebox[1.3em][l]{\raisebox{-0.17em}{\includegraphics[height=1em]{fig/icons/skywork.pdf}}}Matrix-Game 2.0 & \phantom{0}0.00 & \phantom{0}0.00 & \phantom{0}0.00 & \phantom{0}0.00 & \phantom{0}0.00 & \phantom{0}0.00 & \phantom{0}0.00 \\
\makebox[1.3em][l]{\raisebox{-0.17em}{\includegraphics[height=1em]{fig/icons/zing.pdf}}}Zing-0.5 & \phantom{0}4.67 & \phantom{0}2.40 & \phantom{0}0.16 & \phantom{0}0.30 & \phantom{0}0.63 & \phantom{0}0.33 & \phantom{0}0.29 \\
\makebox[1.3em][l]{\raisebox{-0.17em}{\includegraphics[height=1em]{fig/icons/overworld.png}}}Waypoint-1.5 & \phantom{0}0.00 & \phantom{0}0.00 & \phantom{0}0.00 & \phantom{0}0.00 & \phantom{0}0.00 & \phantom{0}0.00 & \phantom{0}0.00 \\
\makebox[1.3em][l]{\raisebox{-0.17em}{\includegraphics[height=1em]{fig/icons/robbyant.png}}}LingBot-World 2.0\textsubscript{1.3B} & \phantom{0}0.00 & \phantom{0}0.36 & \phantom{0}0.00 & \phantom{0}0.00 & \phantom{0}0.41 & \phantom{0}0.00 & \phantom{0}0.00 \\
\makebox[1.3em][l]{\raisebox{-0.17em}{\includegraphics[height=1em]{fig/icons/tencent.pdf}}}WorldCrafter & 81.76 & 63.41 & 45.41 & 32.10 & 21.62 & 18.37 & 15.41 \\
\makebox[1.3em][l]{\raisebox{-0.17em}{\includegraphics[height=1em]{fig/icons/alibaba.pdf}}}DreamX-World & \phantom{0}0.38 & \phantom{0}0.00 & \phantom{0}0.00 & \phantom{0}0.00 & \phantom{0}0.00 & \phantom{0}0.08 & \phantom{0}0.00 \\
\makebox[1.3em][l]{\raisebox{-0.17em}{\includegraphics[height=1em]{fig/icons/riemann.png}}}Matrix-Game 3.5 & \phantom{0}2.61 & \phantom{0}1.20 & \phantom{0}0.00 & \phantom{0}1.13 & \phantom{0}1.19 & \phantom{0}0.97 & \phantom{0}0.79 \\
\makebox[1.3em][l]{\raisebox{-0.17em}{\includegraphics[height=1em]{fig/icons/nvidia.pdf}}}SANA-WM & \phantom{0}0.00 & \phantom{0}0.10 & \phantom{0}0.00 & \phantom{0}0.00 & \phantom{0}0.00 & \phantom{0}0.00 & \phantom{0}0.12 \\
\makebox[1.3em][l]{\raisebox{-0.17em}{\includegraphics[height=1em]{fig/icons/alaya.pdf}}}Alaya-EVOKE & 29.22 & 12.73 & 10.64 & \phantom{0}5.20 & \phantom{0}5.47 & \phantom{0}3.58 & \phantom{0}3.34 \\
\makebox[1.3em][l]{\raisebox{-0.17em}{\includegraphics[height=1em]{fig/icons/robbyant.png}}}LingBot-World 2.0\textsubscript{14B} & \phantom{0}2.41 & \phantom{0}1.45 & \phantom{0}0.26 & \phantom{0}0.20 & \phantom{0}0.65 & \phantom{0}0.23 & \phantom{0}0.32 \\
\makebox[1.3em][l]{\raisebox{-0.17em}{\includegraphics[height=1em]{fig/icons/cuhk.png}}}SolarWM & \phantom{0}0.00 & \phantom{0}0.00 & \phantom{0}0.00 & \phantom{0}0.00 & \phantom{0}0.00 & \phantom{0}0.00 & \phantom{0}0.00 \\
\makebox[1.3em][l]{\raisebox{-0.17em}{\includegraphics[height=1em]{fig/icons/hunyuan.pdf}}}WorldPlay2 & 10.34 & \phantom{0}6.03 & \phantom{0}2.91 & \phantom{0}2.40 & \phantom{0}5.69 & \phantom{0}4.35 & \phantom{0}3.82 \\
\makebox[1.3em][l]{\raisebox{-0.17em}{\includegraphics[height=1em]{fig/icons/helix.png}}}HelixWorld & \phantom{0}5.21 & \phantom{0}0.54 & \phantom{0}0.00 & \phantom{0}0.05 & \phantom{0}0.32 & \phantom{0}0.00 & \phantom{0}0.14 \\
\makebox[1.3em][l]{\raisebox{-0.17em}{\includegraphics[height=1em]{fig/icons/jd.png}}}Echo-WM & \phantom{0}0.94 & \phantom{0}0.69 & \phantom{0}0.00 & \phantom{0}0.60 & \phantom{0}0.05 & \phantom{0}0.02 & \phantom{0}0.02 \\
\makebox[1.3em][l]{\raisebox{-0.17em}{\includegraphics[height=1em]{fig/icons/alaya.pdf}}}AlayaWorld & \phantom{0}7.22 & \phantom{0}6.01 & \phantom{0}3.57 & \phantom{0}2.38 & \phantom{0}2.02 & \phantom{0}1.42 & \phantom{0}2.06 \\
\makebox[1.3em][l]{\raisebox{-0.17em}{\includegraphics[height=1em]{fig/icons/nvidia.pdf}}}Lyra 2.0 & 28.44 & 10.47 & \phantom{0}7.55 & \phantom{0}6.72 & \phantom{0}6.66 & \phantom{0}6.58 & \phantom{0}5.52 \\
\Xhline{0.8pt}
\end{fittab}
\end{table}

\begin{table*}[!tbp]
\centering
\caption{Motion Accuracy and Revisit Success per Session Type on All 840 Sessions. Roam is omitted from Revisit Success because its sessions have no planned revisit pairs.}
\label{tab:types}
\renewcommand{\arraystretch}{1.1}
\footnotesize
\begin{fittab}{\textwidth}{l|cccccc|ccccc}
\Xhline{0.8pt}
 & \multicolumn{6}{c|}{Motion Accuracy} & \multicolumn{5}{c}{Revisit Success} \\
\multirow{-2}{*}{Model} & Roam & Retrace & Excursion & Shuttle & Stress & Journey & Retrace & Excursion & Shuttle & Stress & Journey \\
\midrule
\makebox[1.3em][l]{\raisebox{-0.17em}{\includegraphics[height=1em]{fig/icons/static.pdf}}}Static Baseline & \phantom{0}0.02 & \phantom{0}0.02 & \phantom{0}0.02 & \phantom{0}0.00 & \phantom{0}0.00 & \phantom{0}0.09 & \phantom{0}0.00 & \phantom{0}0.00 & \phantom{0}0.00 & \phantom{0}0.00 & \phantom{0}0.00 \\
\makebox[1.3em][l]{\raisebox{-0.17em}{\includegraphics[height=1em]{fig/icons/alibaba.pdf}}}ABot-World-0 & 25.17 & 26.89 & 25.24 & 30.43 & 12.78 & 32.64 & \phantom{0}0.00 & \phantom{0}0.00 & \phantom{0}0.00 & \phantom{0}0.00 & \phantom{0}0.20 \\
\makebox[1.3em][l]{\raisebox{-0.17em}{\includegraphics[height=1em]{fig/icons/skywork.pdf}}}Matrix-Game 2.0 & 55.48 & 60.56 & 63.48 & 72.35 & 34.03 & 52.72 & \phantom{0}0.00 & \phantom{0}0.00 & \phantom{0}0.00 & \phantom{0}0.02 & \phantom{0}0.00 \\
\makebox[1.3em][l]{\raisebox{-0.17em}{\includegraphics[height=1em]{fig/icons/zing.pdf}}}Zing-0.5 & 35.69 & 38.93 & 44.81 & 44.71 & 30.96 & 41.85 & \phantom{0}0.00 & \phantom{0}3.59 & \phantom{0}0.94 & \phantom{0}0.02 & \phantom{0}1.60 \\
\makebox[1.3em][l]{\raisebox{-0.17em}{\includegraphics[height=1em]{fig/icons/overworld.png}}}Waypoint-1.5 & 19.51 & 20.27 & 18.13 & 28.09 & 18.82 & 21.87 & \phantom{0}0.00 & \phantom{0}0.00 & \phantom{0}0.00 & \phantom{0}0.00 & \phantom{0}0.00 \\
\makebox[1.3em][l]{\raisebox{-0.17em}{\includegraphics[height=1em]{fig/icons/robbyant.png}}}LingBot-World 2.0\textsubscript{1.3B} & 42.63 & 42.24 & 33.49 & 47.41 & 21.92 & 52.98 & \phantom{0}0.00 & \phantom{0}3.11 & \phantom{0}0.67 & \phantom{0}0.00 & \phantom{0}0.00 \\
\makebox[1.3em][l]{\raisebox{-0.17em}{\includegraphics[height=1em]{fig/icons/tencent.pdf}}}WorldCrafter & 65.31 & 69.72 & 77.40 & 76.50 & 77.44 & 64.57 & 85.59 & 75.11 & 37.69 & 31.89 & 52.06 \\
\makebox[1.3em][l]{\raisebox{-0.17em}{\includegraphics[height=1em]{fig/icons/alibaba.pdf}}}DreamX-World & 32.29 & 31.92 & 25.33 & 35.06 & 17.50 & 42.85 & \phantom{0}0.15 & \phantom{0}0.00 & \phantom{0}0.03 & \phantom{0}0.00 & \phantom{0}0.06 \\
\makebox[1.3em][l]{\raisebox{-0.17em}{\includegraphics[height=1em]{fig/icons/riemann.png}}}Matrix-Game 3.5 & 35.89 & 30.77 & 37.00 & 31.07 & 22.27 & 28.22 & \phantom{0}0.00 & \phantom{0}2.34 & \phantom{0}0.18 & \phantom{0}0.00 & \phantom{0}2.76 \\
\makebox[1.3em][l]{\raisebox{-0.17em}{\includegraphics[height=1em]{fig/icons/nvidia.pdf}}}SANA-WM & 50.95 & 50.35 & 45.30 & 55.37 & 32.40 & 29.75 & \phantom{0}0.00 & \phantom{0}0.13 & \phantom{0}0.00 & \phantom{0}0.00 & \phantom{0}0.00 \\
\makebox[1.3em][l]{\raisebox{-0.17em}{\includegraphics[height=1em]{fig/icons/alaya.pdf}}}Alaya-EVOKE & 44.65 & 45.77 & 52.23 & 44.20 & 19.09 & 50.89 & 15.29 & 31.95 & 17.57 & 22.84 & \phantom{0}4.82 \\
\makebox[1.3em][l]{\raisebox{-0.17em}{\includegraphics[height=1em]{fig/icons/robbyant.png}}}LingBot-World 2.0\textsubscript{14B} & 64.90 & 65.36 & 68.72 & 70.17 & 56.83 & 65.02 & \phantom{0}0.00 & \phantom{0}2.63 & \phantom{0}0.09 & \phantom{0}0.00 & \phantom{0}0.42 \\
\makebox[1.3em][l]{\raisebox{-0.17em}{\includegraphics[height=1em]{fig/icons/cuhk.png}}}SolarWM & 21.12 & 21.19 & 26.54 & 19.95 & 19.56 & 21.19 & \phantom{0}0.00 & \phantom{0}0.00 & \phantom{0}0.00 & \phantom{0}0.00 & \phantom{0}0.00 \\
\makebox[1.3em][l]{\raisebox{-0.17em}{\includegraphics[height=1em]{fig/icons/hunyuan.pdf}}}WorldPlay2 & 25.88 & 26.53 & 30.44 & 35.49 & 15.09 & 28.69 & \phantom{0}0.74 & 16.71 & \phantom{0}9.67 & \phantom{0}0.29 & 10.54 \\
\makebox[1.3em][l]{\raisebox{-0.17em}{\includegraphics[height=1em]{fig/icons/helix.png}}}HelixWorld & 43.51 & 45.29 & 43.76 & 58.32 & 45.41 & 38.22 & \phantom{0}0.00 & \phantom{0}2.25 & \phantom{0}4.87 & \phantom{0}0.56 & \phantom{0}0.24 \\
\makebox[1.3em][l]{\raisebox{-0.17em}{\includegraphics[height=1em]{fig/icons/jd.png}}}Echo-WM & 40.94 & 38.40 & 50.32 & 71.33 & 63.76 & 32.06 & \phantom{0}1.18 & \phantom{0}1.30 & \phantom{0}2.40 & \phantom{0}0.62 & \phantom{0}0.91 \\
\makebox[1.3em][l]{\raisebox{-0.17em}{\includegraphics[height=1em]{fig/icons/alaya.pdf}}}AlayaWorld & \phantom{0}7.02 & \phantom{0}7.30 & 25.08 & 16.28 & \phantom{0}3.36 & \phantom{0}9.02 & 30.07 & 46.87 & 14.62 & \phantom{0}7.56 & \phantom{0}0.69 \\
\makebox[1.3em][l]{\raisebox{-0.17em}{\includegraphics[height=1em]{fig/icons/nvidia.pdf}}}Lyra 2.0 & 54.17 & 51.07 & 66.16 & 65.98 & 64.40 & 42.41 & \phantom{0}2.21 & 27.36 & 19.04 & \phantom{0}6.21 & 10.45 \\
\Xhline{0.8pt}
\end{fittab}
\end{table*}

\noindent\textbf{A Common Initial Span.}
\Cref{tab:common} scores the first \nCommonMinutes minutes of all \nNMain sessions, before any model reaches its native inference limit.
These rankings closely match the full-session rankings across all \nNMain sessions, with Spearman correlations of \nCommonRho for Motion Accuracy, \nCommonRhoSuccess for Revisit Success and \nCommonRhoQuality for Quality.
This evaluation compares every model over the same initial duration while preserving the full distribution of scenes and scripts.

\begin{table*}[!tbp]
\centering
\caption{First 2 Minutes and Full-Session Scores on All 840 Sessions. Every model generates the first 2 minutes of each session, or the full session if shorter, which contain 1,737 planned revisit pairs.}
\label{tab:common}
\renewcommand{\arraystretch}{1.1}
\footnotesize
\begin{fittab}{\textwidth}{l|cc|cc|cc}
\Xhline{0.8pt}
 & \multicolumn{2}{c|}{Motion$\uparrow$} & \multicolumn{2}{c|}{Revisit$\uparrow$} & \multicolumn{2}{c}{Quality$\uparrow$} \\
\multirow{-2}{*}{Model} & First 2 Min & Full & First 2 Min & Full & First 2 Min & Full \\
\midrule
\makebox[1.3em][l]{\raisebox{-0.17em}{\includegraphics[height=1em]{fig/icons/static.pdf}}}Static Baseline & \phantom{0}0.02 & \phantom{0}0.03 & \phantom{0}0.00 & \phantom{0}0.00 & 76.39 & 76.38 \\
\makebox[1.3em][l]{\raisebox{-0.17em}{\includegraphics[height=1em]{fig/icons/alibaba.pdf}}}ABot-World-0 & 27.04 & 25.52 & \phantom{0}0.00 & \phantom{0}0.04 & 67.78 & 61.14 \\
\makebox[1.3em][l]{\raisebox{-0.17em}{\includegraphics[height=1em]{fig/icons/skywork.pdf}}}Matrix-Game 2.0 & 58.22 & 56.44 & \phantom{0}0.00 & \phantom{0}0.00 & 59.92 & 51.95 \\
\makebox[1.3em][l]{\raisebox{-0.17em}{\includegraphics[height=1em]{fig/icons/zing.pdf}}}Zing-0.5 & 41.61 & 39.49 & \phantom{0}3.19 & \phantom{0}1.34 & 70.63 & 57.54 \\
\makebox[1.3em][l]{\raisebox{-0.17em}{\includegraphics[height=1em]{fig/icons/overworld.png}}}Waypoint-1.5 & 24.54 & 21.11 & \phantom{0}0.00 & \phantom{0}0.00 & 58.44 & 53.07 \\
\makebox[1.3em][l]{\raisebox{-0.17em}{\includegraphics[height=1em]{fig/icons/robbyant.png}}}LingBot-World 2.0\textsubscript{1.3B} & 32.50 & 40.11 & \phantom{0}3.65 & \phantom{0}0.86 & 71.91 & 62.76 \\
\makebox[1.3em][l]{\raisebox{-0.17em}{\includegraphics[height=1em]{fig/icons/tencent.pdf}}}WorldCrafter & 71.91 & 71.82 & 81.43 & 60.56 & 75.12 & 66.49 \\
\makebox[1.3em][l]{\raisebox{-0.17em}{\includegraphics[height=1em]{fig/icons/alibaba.pdf}}}DreamX-World & 30.36 & 30.82 & \phantom{0}0.11 & \phantom{0}0.05 & 76.94 & 52.54 \\
\makebox[1.3em][l]{\raisebox{-0.17em}{\includegraphics[height=1em]{fig/icons/riemann.png}}}Matrix-Game 3.5 & 36.78 & 30.87 & \phantom{0}2.05 & \phantom{0}1.17 & 62.48 & 49.30 \\
\makebox[1.3em][l]{\raisebox{-0.17em}{\includegraphics[height=1em]{fig/icons/nvidia.pdf}}}SANA-WM & 42.31 & 44.02 & \phantom{0}0.14 & \phantom{0}0.03 & 69.65 & 62.57 \\
\makebox[1.3em][l]{\raisebox{-0.17em}{\includegraphics[height=1em]{fig/icons/alaya.pdf}}}Alaya-EVOKE & 48.30 & 42.81 & 34.44 & 18.92 & 78.42 & 77.05 \\
\makebox[1.3em][l]{\raisebox{-0.17em}{\includegraphics[height=1em]{fig/icons/robbyant.png}}}LingBot-World 2.0\textsubscript{14B} & 69.31 & 65.17 & \phantom{0}1.86 & \phantom{0}0.75 & 75.37 & 67.64 \\
\makebox[1.3em][l]{\raisebox{-0.17em}{\includegraphics[height=1em]{fig/icons/cuhk.png}}}SolarWM & 32.56 & 21.59 & \phantom{0}0.00 & \phantom{0}0.00 & 48.71 & 29.49 \\
\makebox[1.3em][l]{\raisebox{-0.17em}{\includegraphics[height=1em]{fig/icons/hunyuan.pdf}}}WorldPlay2 & 29.71 & 27.02 & 21.73 & \phantom{0}7.73 & 77.57 & 69.83 \\
\makebox[1.3em][l]{\raisebox{-0.17em}{\includegraphics[height=1em]{fig/icons/helix.png}}}HelixWorld & 46.78 & 45.75 & \phantom{0}4.26 & \phantom{0}1.30 & 73.85 & 61.45 \\
\makebox[1.3em][l]{\raisebox{-0.17em}{\includegraphics[height=1em]{fig/icons/jd.png}}}Echo-WM & 54.21 & 49.47 & \phantom{0}2.42 & \phantom{0}1.20 & 75.39 & 72.39 \\
\makebox[1.3em][l]{\raisebox{-0.17em}{\includegraphics[height=1em]{fig/icons/alaya.pdf}}}AlayaWorld & 18.18 & 11.34 & 32.23 & 22.26 & 61.75 & 46.40 \\
\makebox[1.3em][l]{\raisebox{-0.17em}{\includegraphics[height=1em]{fig/icons/nvidia.pdf}}}Lyra 2.0 & 65.95 & 57.36 & 45.06 & 12.93 & 73.54 & 62.18 \\
\Xhline{0.8pt}
\end{fittab}
\end{table*}

\noindent\textbf{Overall Score Stability.}
\Cref{app:m-overall} defines Overall.
\Cref{tab:stability} tests the sensitivity of the Overall score across all \nNMain sessions.
Model ranks retain a Spearman correlation of at least \nStabilityMinRho when removing the departure gate, using z-score or rank normalization, or setting DreamSim~\cite{fu2023dreamsim} thresholds to $\tau=0.05$ and $\tau=0.15$, and at least \nStabilityLeaveRho under leave-one-model-out recalculation, while 1,000-draw scene-bootstrap intervals shift any model's rank by at most \nStabilityWidestRank places.
By contrast, a short-clip protocol restricted to the 1-minute L1 sessions without revisits correlates at \nShortRho with Overall, dropping Echo-WM~\cite{zhang2026echowm} from rank 3 to 7 and Matrix-Game 2.0~\cite{he2025matrixgame2} from 9 to 13 while raising HelixWorld~\cite{ke2026helixworld} from 8 to 2, DreamX-World~\cite{team2026dreamx} from 13 to 6 and Zing-0.5~\cite{chen2026zing} from 11 to 8.
Static Baseline is excluded from the normalization here, the bootstrap intervals reflect scene sampling with generation seeds reported in \Cref{sec:hourvalue}, and Overall depends on the pool of compared models because min-max normalization spans the evaluated table.

\begin{table*}[!tbp]
\centering
\caption{Stability of the Overall Score on All 840 Sessions. Intervals use 1,000 shared scene resamples, and rank columns vary the departure gate, normalization, the DreamSim threshold and the clip protocol.}
\label{tab:stability}
\renewcommand{\arraystretch}{1.1}
\footnotesize
\begin{fittab}{\textwidth}{l|cc|cc|ccccc|c}
\Xhline{0.8pt}
Model & Overall & 95\% CI & Rank & Rank CI & No Gate & Z-Score & Rank Norm. & Low $\tau$ & High $\tau$ & Short \\
\midrule
\makebox[1.3em][l]{\raisebox{-0.17em}{\includegraphics[height=1em]{fig/icons/tencent.pdf}}}WorldCrafter & 87.15 & 85.95--88.27 & \phantom{0}1 & 1--1 & \phantom{0}1 & \phantom{0}1 & \phantom{0}1 & \phantom{0}1 & \phantom{0}1 & \phantom{0}1 \\
\makebox[1.3em][l]{\raisebox{-0.17em}{\includegraphics[height=1em]{fig/icons/alaya.pdf}}}Alaya-EVOKE & 74.15 & 72.95--75.62 & \phantom{0}2 & 2--2 & \phantom{0}2 & \phantom{0}2 & \phantom{0}2 & \phantom{0}2 & \phantom{0}2 & \phantom{0}3 \\
\makebox[1.3em][l]{\raisebox{-0.17em}{\includegraphics[height=1em]{fig/icons/jd.png}}}Echo-WM & 71.07 & 69.32--72.89 & \phantom{0}3 & 3--3 & \phantom{0}3 & \phantom{0}3 & \phantom{0}3 & \phantom{0}3 & \phantom{0}3 & \phantom{0}7 \\
\makebox[1.3em][l]{\raisebox{-0.17em}{\includegraphics[height=1em]{fig/icons/nvidia.pdf}}}Lyra 2.0 & 68.99 & 67.60--70.46 & \phantom{0}4 & 4--5 & \phantom{0}4 & \phantom{0}5 & \phantom{0}5 & \phantom{0}5 & \phantom{0}4 & \phantom{0}4 \\
\makebox[1.3em][l]{\raisebox{-0.17em}{\includegraphics[height=1em]{fig/icons/robbyant.png}}}LingBot-World 2.0\textsubscript{14B} & 68.88 & 67.76--69.94 & \phantom{0}5 & 4--5 & \phantom{0}5 & \phantom{0}4 & \phantom{0}4 & \phantom{0}4 & \phantom{0}5 & \phantom{0}5 \\
\makebox[1.3em][l]{\raisebox{-0.17em}{\includegraphics[height=1em]{fig/icons/robbyant.png}}}LingBot-World 2.0\textsubscript{1.3B} & 59.67 & 58.51--60.88 & \phantom{0}6 & 6--7 & \phantom{0}6 & \phantom{0}6 & \phantom{0}8 & \phantom{0}6 & \phantom{0}6 & \phantom{0}9 \\
\makebox[1.3em][l]{\raisebox{-0.17em}{\includegraphics[height=1em]{fig/icons/nvidia.pdf}}}SANA-WM & 58.06 & 56.62--59.56 & \phantom{0}7 & 7--8 & \phantom{0}8 & \phantom{0}7 & \phantom{0}9 & \phantom{0}7 & \phantom{0}7 & 11 \\
\makebox[1.3em][l]{\raisebox{-0.17em}{\includegraphics[height=1em]{fig/icons/helix.png}}}HelixWorld & 56.38 & 53.77--59.05 & \phantom{0}8 & 7--9 & \phantom{0}7 & \phantom{0}8 & \phantom{0}7 & \phantom{0}8 & \phantom{0}8 & \phantom{0}2 \\
\makebox[1.3em][l]{\raisebox{-0.17em}{\includegraphics[height=1em]{fig/icons/skywork.pdf}}}Matrix-Game 2.0 & 55.41 & 54.26--56.57 & \phantom{0}9 & 8--9 & \phantom{0}9 & \phantom{0}9 & 10 & \phantom{0}9 & \phantom{0}9 & 13 \\
\makebox[1.3em][l]{\raisebox{-0.17em}{\includegraphics[height=1em]{fig/icons/hunyuan.pdf}}}WorldPlay2 & 51.68 & 50.57--53.58 & 10 & 10--11 & 10 & 10 & \phantom{0}6 & 10 & 10 & 10 \\
\makebox[1.3em][l]{\raisebox{-0.17em}{\includegraphics[height=1em]{fig/icons/zing.pdf}}}Zing-0.5 & 51.13 & 50.14--52.11 & 11 & 10--12 & 11 & 11 & 11 & 11 & 11 & \phantom{0}8 \\
\makebox[1.3em][l]{\raisebox{-0.17em}{\includegraphics[height=1em]{fig/icons/alibaba.pdf}}}ABot-World-0 & 49.67 & 48.44--51.18 & 12 & 11--12 & 12 & 12 & 12 & 12 & 12 & 12 \\
\makebox[1.3em][l]{\raisebox{-0.17em}{\includegraphics[height=1em]{fig/icons/alibaba.pdf}}}DreamX-World & 44.91 & 43.85--46.05 & 13 & 13--13 & 13 & 13 & 13 & 13 & 13 & \phantom{0}6 \\
\makebox[1.3em][l]{\raisebox{-0.17em}{\includegraphics[height=1em]{fig/icons/overworld.png}}}Waypoint-1.5 & 38.75 & 37.81--39.80 & 14 & 14--14 & 14 & 14 & 14 & 14 & 14 & 16 \\
\makebox[1.3em][l]{\raisebox{-0.17em}{\includegraphics[height=1em]{fig/icons/alaya.pdf}}}AlayaWorld & 31.14 & 29.70--33.14 & 15 & 15--16 & 15 & 15 & 15 & 15 & 15 & 15 \\
\makebox[1.3em][l]{\raisebox{-0.17em}{\includegraphics[height=1em]{fig/icons/riemann.png}}}Matrix-Game 3.5 & 30.81 & 28.70--33.51 & 16 & 15--16 & 16 & 16 & 16 & 16 & 16 & 14 \\
\makebox[1.3em][l]{\raisebox{-0.17em}{\includegraphics[height=1em]{fig/icons/cuhk.png}}}SolarWM & 13.79 & 12.90--15.51 & 17 & 17--17 & 17 & 17 & 17 & 17 & 17 & 17 \\
\Xhline{0.8pt}
\end{fittab}
\end{table*}

\subsection{Development Set}
\label{app:devset}

For daily development we release a development set of \nDevSessions sessions that takes \nDevHours hours per model, \nDevShare\% of the full benchmark.
Each tier contributes 24 sessions with 4 of each session type, 2 or 3 per scene category and 12 photorealistic scenes, so the set keeps the tier, type, category and style proportions of the full benchmark, and no scene appears more than twice.
The set is one random draw with a fixed seed among the selections that meet these strata, and the draw reads no scores.
\Cref{tab:devset} compares the model rankings on the development set with those on all \nNMain sessions.
Every metric keeps a Spearman correlation of at least \nDevRhoMin, and no model moves by more than 3 ranks.
Control, drift and quality rankings are nearly unchanged, while Revisit and Excess vary most because most models stay near zero revisit success.
The agreement matches that between 2 disjoint halves of all sessions, and other draws under the same strata reach a median of 0.94 for Excess, so a new draw would serve as well.
Runtime, Latency and Memory are measured per model and are left out.

\begin{table}[!tbp]
\centering
\caption{Rank Agreement of the Development Set with All 840 Sessions over 17 Models. Shift is the largest rank change of a model, Draws the median Spearman of 100 other selections under the same strata, and Halves the median Spearman between 2 disjoint halves of all sessions.}
\label{tab:devset}
\renewcommand{\arraystretch}{1.1}
\footnotesize
\begin{fittab}{\linewidth}{l|ccc|cc}
\Xhline{0.8pt}
Metric & Spearman & Kendall & Shift & Draws & Halves \\
\midrule
RRE & 1.00 & 1.00 & 0 & 1.00 & 1.00 \\
RTE & 1.00 & 1.00 & 0 & 1.00 & 1.00 \\
Speed & 0.99 & 0.96 & 2 & 0.99 & 0.99 \\
Idle & 0.99 & 0.94 & 2 & 0.99 & 0.98 \\
Revisit & 0.96 & 0.87 & 3 & 0.96 & 0.94 \\
Geometry & 1.00 & 0.97 & 1 & 1.00 & 1.00 \\
Drift & 1.00 & 0.99 & 1 & 1.00 & 1.00 \\
Quality & 1.00 & 1.00 & 0 & 1.00 & 1.00 \\
Degradation & 0.99 & 0.94 & 2 & 0.98 & 0.99 \\
Collapse & 1.00 & 0.97 & 1 & 1.00 & 0.99 \\
Excess & 0.98 & 0.92 & 3 & 0.94 & 0.93 \\
\Xhline{0.8pt}
\end{fittab}
\end{table}

\subsection{Control Over Long Sessions}
\noindent\textbf{Command-Matched Rotation Error.}
The main temporal comparison uses all \nNPerTier hour-tier sessions for each of the 9 models completing the hour without a restart.
Within each session, we extract complete 10\,s segments starting in the first or last sixth of the generated duration.
We group segments by commanded net rotation into bins bounded by $1^\circ$, $30^\circ$, $60^\circ$ and $120^\circ$.
A segment is marked as walking if its commanded displacement reaches at least half of canonical full-speed travel over 10 seconds.
We compare only turn-and-walk bins present in both spans, weighting each bin by the smaller of its early and late segment counts.
Session-level differences are averaged equally, and 2,000 bootstrap samples of sessions give the 95\% intervals in \Cref{tab:decaymatched}.
Of the 9 intervals, 7 lie above zero, and 8 point estimates are positive.
Waypoint-1.5~\cite{rajpal2026waypoint} and AlayaWorld~\cite{team2026alayaworld} have intervals spanning zero.
On the 43 hour sessions that VGGT~\cite{wang2025vggt} re-measures for all 9 models, 6 models rise under both estimators with intervals above zero. WorldCrafter rises by $+1.32^\circ$ $[-0.38, +3.06]$ with Depth Anything 3 and $+1.66^\circ$ $[+0.04, +3.34]$ with VGGT on this subset, while SolarWM rises by $+8.86^\circ$ under VGGT compared to $+3.15^\circ$.

\noindent\textbf{Calibrated Step Accuracy.}
\Cref{tab:hour} compares calibrated Motion Accuracy in the first and last 10 minutes across all \nNPerTier 1-hour sessions for the \nNHourModels continuous-hour models.
All \nNHourModels models have lower mean Motion Accuracy in the last 10 minutes than in the first 10 minutes, and \nNHourDrop have paired 95\% session-resampled bootstrap intervals entirely below zero, with the exception of Waypoint-1.5~\cite{rajpal2026waypoint} at $-1.24$ [$-3.18$, $+0.95$].
DreamX-World~\cite{team2026dreamx} falls from 26.25\% to 2.50\%, WorldCrafter~\cite{yu2026worldcrafter} from 63.25\% to 49.26\% and HelixWorld~\cite{ke2026helixworld} from 34.65\% to 22.17\%.

\begin{table*}[!tbp]
\centering
\caption{Early and Late Spans of the 120 1-Hour Sessions for Continuous-Hour Models. Change is the paired motion-accuracy difference with its 95\% scene-resampled interval, and compute and memory come from the generation logs.}
\label{tab:hour}
\renewcommand{\arraystretch}{1.1}
\footnotesize
\begin{fittab}{\textwidth}{l|ccc|cc|cc}
\Xhline{0.8pt}
 & \multicolumn{3}{c|}{Motion Accuracy} & \multicolumn{2}{c|}{Compute per Second} & \multicolumn{2}{c}{GPU Memory (GB)} \\
\multirow{-2}{*}{Model} & First 10 Min & Last 10 Min & Change & First 10 Min & Last 10 Min & First 10 Min & Last 10 Min \\
\midrule
\makebox[1.3em][l]{\raisebox{-0.17em}{\includegraphics[height=1em]{fig/icons/alibaba.pdf}}}ABot-World-0 & 18.42 & 13.78 & \phantom{+00.00 [+00.00, +00.00]}\llap{-4.63 [-6.77, -2.79]} & 0.99 & 0.98 & 35.76 & 35.76 \\
\makebox[1.3em][l]{\raisebox{-0.17em}{\includegraphics[height=1em]{fig/icons/overworld.png}}}Waypoint-1.5 & 14.02 & 12.79 & \phantom{+00.00 [+00.00, +00.00]}\llap{-1.24 [-3.18, +0.95]} & 1.82 & 1.58 & \phantom{0}4.49 & \phantom{0}4.49 \\
\makebox[1.3em][l]{\raisebox{-0.17em}{\includegraphics[height=1em]{fig/icons/tencent.pdf}}}WorldCrafter & 63.25 & 49.26 & \phantom{+00.00 [+00.00, +00.00]}\llap{-13.99 [-18.56, -9.69]} & 3.97 & 4.09 & 63.32 & 66.32 \\
\makebox[1.3em][l]{\raisebox{-0.17em}{\includegraphics[height=1em]{fig/icons/alibaba.pdf}}}DreamX-World & 26.25 & \phantom{0}2.50 & \phantom{+00.00 [+00.00, +00.00]}\llap{-23.75 [-26.22, -21.35]} & 3.33 & 3.19 & 31.52 & 31.52 \\
\makebox[1.3em][l]{\raisebox{-0.17em}{\includegraphics[height=1em]{fig/icons/alaya.pdf}}}Alaya-EVOKE & 32.71 & 28.81 & \phantom{+00.00 [+00.00, +00.00]}\llap{-3.89 [-6.04, -1.61]} & 4.22 & 4.45 & 60.99 & 68.38 \\
\makebox[1.3em][l]{\raisebox{-0.17em}{\includegraphics[height=1em]{fig/icons/cuhk.png}}}SolarWM & 14.25 & \phantom{0}5.37 & \phantom{+00.00 [+00.00, +00.00]}\llap{-8.88 [-11.04, -6.96]} & 1.33 & 1.34 & 26.67 & 26.67 \\
\makebox[1.3em][l]{\raisebox{-0.17em}{\includegraphics[height=1em]{fig/icons/helix.png}}}HelixWorld & 34.65 & 22.17 & \phantom{+00.00 [+00.00, +00.00]}\llap{-12.48 [-14.61, -10.44]} & 4.73 & 4.72 & 43.63 & 43.63 \\
\makebox[1.3em][l]{\raisebox{-0.17em}{\includegraphics[height=1em]{fig/icons/jd.png}}}Echo-WM & 45.40 & 36.55 & \phantom{+00.00 [+00.00, +00.00]}\llap{-8.85 [-11.51, -6.06]} & 5.52 & 5.53 & 60.63 & 60.64 \\
\makebox[1.3em][l]{\raisebox{-0.17em}{\includegraphics[height=1em]{fig/icons/alaya.pdf}}}AlayaWorld & \phantom{0}8.39 & \phantom{0}5.92 & \phantom{+00.00 [+00.00, +00.00]}\llap{-2.47 [-4.72, -0.22]} & 4.11 & 4.04 & 62.24 & 62.25 \\
\Xhline{0.8pt}
\end{fittab}
\end{table*}

\noindent\textbf{Estimator Checks.}
On a rendered world with known poses, progressive blur raises matched RRE by $+2.85^\circ$ $[+1.75, +4.02]$ on 12 hour sessions while the intact world changes by $-0.04^\circ$ $[-0.32, +0.26]$.
In the homography probe of \Cref{tab:knownmotion}, the late rise in error is at most $0.44^\circ$ for 8 of the 9 models and $+8.10^\circ$ $[+7.55, +8.63]$ for DreamX-World, whose late frames defeat the estimator.
The observed increase exceeds this rise, with paired intervals above zero, for ABot-World-0, WorldCrafter, Alaya-EVOKE, SolarWM, HelixWorld and Echo-WM, with WorldCrafter at $+0.94^\circ$ $[+0.12, +1.76]$. Because this probe has no parallax, it cannot capture errors that require real depth.
\Cref{tab:stressmatch} shows that blurring early segments to match late sharpness across all 120 sessions accounts for $+4.59^\circ$ of the $+4.88^\circ$ rise in DreamX-World and at most $0.25^\circ$ in magnitude for the other models.
\Cref{tab:flowtrack} shows that flow follows the turn direction on at least 97.33\% of turns on rendered sessions up to a blur of $\sigma=16$.
DreamX-World's flow per commanded degree falls to 0.14 of its early value $[0.04, 0.24]$, whereas late sharpness alone yields 0.79, indicating that blur does not explain this drop, although collapsed frames may also defeat optical flow.
\begin{table*}[!tbp]
\centering
\caption{Rotation Error of the Estimator under Known Motion on Each Model's Own Frames. Early and Late frames of each hour session are panned by a known homography, so the motion is exact and any change belongs to the estimator. Change is late minus early, Observed the command-matched change in the benchmark on the same sessions, and Remainder their paired difference, with session-resampled 95\% intervals.}
\label{tab:knownmotion}
\renewcommand{\arraystretch}{1.1}
\footnotesize
\begin{fittab}{\textwidth}{l|c|cc|c|cc}
\Xhline{0.8pt}
Model & Sessions & Early & Late & Change & Observed & Remainder \\
\midrule
\makebox[1.3em][l]{\raisebox{-0.17em}{\includegraphics[height=1em]{fig/icons/alibaba.pdf}}}ABot-World-0 & 120 & 0.73 & 0.73 & \llap{+}0.00 [-0.09, +0.11] & \llap{+}2.05 & \llap{+}2.05 [+1.04, +3.16] \\
\makebox[1.3em][l]{\raisebox{-0.17em}{\includegraphics[height=1em]{fig/icons/overworld.png}}}Waypoint-1.5 & 120 & 1.35 & 1.23 & \llap{-}0.13 [-0.24, -0.01] & \llap{+}0.66 & \llap{+}0.78 [-0.63, +2.36] \\
\makebox[1.3em][l]{\raisebox{-0.17em}{\includegraphics[height=1em]{fig/icons/tencent.pdf}}}WorldCrafter & 120 & 0.97 & 0.93 & \llap{-}0.04 [-0.17, +0.08] & \llap{+}0.91 & \llap{+}0.94 [+0.12, +1.76] \\
\makebox[1.3em][l]{\raisebox{-0.17em}{\includegraphics[height=1em]{fig/icons/alibaba.pdf}}}DreamX-World & 120 & 1.08 & 9.18 & \llap{+}8.10 [+7.55, +8.63] & \llap{+}4.88 & \llap{-}3.22 [-3.97, -2.45] \\
\makebox[1.3em][l]{\raisebox{-0.17em}{\includegraphics[height=1em]{fig/icons/alaya.pdf}}}Alaya-EVOKE & 120 & 0.75 & 0.69 & \llap{-}0.05 [-0.13, +0.01] & \llap{+}2.35 & \llap{+}2.41 [+1.36, +3.52] \\
\makebox[1.3em][l]{\raisebox{-0.17em}{\includegraphics[height=1em]{fig/icons/cuhk.png}}}SolarWM & 120 & 1.96 & 2.40 & \llap{+}0.44 [+0.14, +0.75] & \llap{+}2.54 & \llap{+}2.10 [+1.48, +2.79] \\
\makebox[1.3em][l]{\raisebox{-0.17em}{\includegraphics[height=1em]{fig/icons/helix.png}}}HelixWorld & 120 & 0.85 & 0.95 & \llap{+}0.10 [+0.00, +0.20] & \llap{+}1.87 & \llap{+}1.77 [+1.10, +2.47] \\
\makebox[1.3em][l]{\raisebox{-0.17em}{\includegraphics[height=1em]{fig/icons/jd.png}}}Echo-WM & 120 & 0.68 & 0.67 & \llap{-}0.01 [-0.08, +0.08] & \llap{+}1.37 & \llap{+}1.37 [+0.88, +1.89] \\
\makebox[1.3em][l]{\raisebox{-0.17em}{\includegraphics[height=1em]{fig/icons/alaya.pdf}}}AlayaWorld & 120 & 1.18 & 1.41 & \llap{+}0.23 [+0.07, +0.40] & \llap{-}0.40 & \llap{-}0.63 [-1.42, +0.19] \\
\Xhline{0.8pt}
\end{fittab}
\end{table*}

\begin{table}[!tbp]
\centering
\caption{Rotation Error of the Known-Pose Oracle under Fixed Image Corruption on 40 1-Minute Sessions, by Commanded Motion of the 10\,s Segment. Blur is in pixels at 504 pixels wide, noise in grey levels.}
\label{tab:stressgrid}
\renewcommand{\arraystretch}{1.1}
\footnotesize
\begin{fittab}{\linewidth}{l|cccc|c}
\Xhline{0.8pt}
Corruption & Still & Walk & Turn & Walk+Turn & All, 95\% CI \\
\midrule
Clean & 0.17 & 0.58 & \phantom{0}0.93 & \phantom{0}0.85 & \phantom{0}0.71 [0.50, \phantom{0}0.98] \\
Blur $\sigma=1$ & 0.15 & 0.66 & \phantom{0}0.91 & \phantom{0}0.97 & \phantom{0}0.69 [0.46, \phantom{0}0.98] \\
Blur $\sigma=2$ & 0.14 & 1.02 & \phantom{0}0.82 & \phantom{0}0.92 & \phantom{0}0.70 [0.48, \phantom{0}0.98] \\
Blur $\sigma=4$ & 0.18 & 0.55 & \phantom{0}1.42 & \phantom{0}1.54 & \phantom{0}1.06 [0.80, \phantom{0}1.35] \\
Blur $\sigma=8$ & 0.44 & 1.78 & \phantom{0}3.01 & \phantom{0}3.95 & \phantom{0}2.58 [2.03, \phantom{0}3.15] \\
Blur $\sigma=16$ & 1.38 & 1.42 & 10.37 & 12.08 & \phantom{0}8.69 [7.06, 10.41] \\
Blur $\sigma=32$ & 1.11 & 0.47 & 12.48 & 11.48 & 10.21 [8.53, 11.93] \\
Noise $\sigma=8$ & 0.13 & 1.31 & \phantom{0}1.09 & \phantom{0}1.01 & \phantom{0}0.84 [0.58, \phantom{0}1.14] \\
Noise $\sigma=16$ & 0.17 & 0.56 & \phantom{0}1.28 & \phantom{0}1.18 & \phantom{0}0.97 [0.70, \phantom{0}1.30] \\
Noise $\sigma=32$ & 0.26 & 0.78 & \phantom{0}1.74 & \phantom{0}2.32 & \phantom{0}1.46 [1.09, \phantom{0}1.90] \\
Noise $\sigma=64$ & 0.88 & 0.87 & \phantom{0}3.35 & \phantom{0}4.37 & \phantom{0}3.06 [2.33, \phantom{0}3.79] \\
\Xhline{0.8pt}
\end{fittab}
\end{table}

\begin{table*}[!tbp]
\centering
\caption{Rotation Error Added by Sharpness Alone. Each session's early segments are blurred to the sharpness of its last 10 minutes, with the commands and content unchanged. Observed is the command-matched change on the same sessions and Remainder the paired difference, with session-resampled 95\% intervals.}
\label{tab:stressmatch}
\renewcommand{\arraystretch}{1.1}
\footnotesize
\begin{fittab}{\textwidth}{l|c|cc|ccc}
\Xhline{0.8pt}
Model & Sessions & Drop & $\sigma$ & Sharpness Alone & Observed & Remainder \\
\midrule
\makebox[1.3em][l]{\raisebox{-0.17em}{\includegraphics[height=1em]{fig/icons/alibaba.pdf}}}ABot-World-0 & 120 & \llap{+}0.05 & \phantom{0}0.5 & \llap{-}0.03 [-0.23, +0.13] & \llap{+}2.05 [+1.08, +3.09] & \llap{+}2.08 [+1.06, +3.27] \\
\makebox[1.3em][l]{\raisebox{-0.17em}{\includegraphics[height=1em]{fig/icons/overworld.png}}}Waypoint-1.5 & 120 & \llap{-}0.07 & \phantom{0}0.0 & \llap{-}0.01 [-0.20, +0.21] & \llap{+}0.66 [-0.81, +2.29] & \llap{+}0.67 [-0.81, +2.33] \\
\makebox[1.3em][l]{\raisebox{-0.17em}{\includegraphics[height=1em]{fig/icons/tencent.pdf}}}WorldCrafter & 120 & \llap{+}0.27 & \phantom{0}0.5 & \llap{-}0.01 [-0.16, +0.14] & \llap{+}0.91 [+0.12, +1.73] & \llap{+}0.92 [+0.12, +1.78] \\
\makebox[1.3em][l]{\raisebox{-0.17em}{\includegraphics[height=1em]{fig/icons/alibaba.pdf}}}DreamX-World & 120 & \llap{+}4.16 & 32.0 & \llap{+}4.59 [+4.10, +5.09] & \llap{+}4.88 [+4.27, +5.51] & \llap{+}0.28 [-0.24, +0.82] \\
\makebox[1.3em][l]{\raisebox{-0.17em}{\includegraphics[height=1em]{fig/icons/alaya.pdf}}}Alaya-EVOKE & 120 & \llap{+}0.13 & \phantom{0}0.5 & \llap{+}0.02 [-0.17, +0.17] & \llap{+}2.35 [+1.26, +3.42] & \llap{+}2.34 [+1.26, +3.39] \\
\makebox[1.3em][l]{\raisebox{-0.17em}{\includegraphics[height=1em]{fig/icons/cuhk.png}}}SolarWM & 120 & \llap{+}1.51 & \phantom{0}1.0 & \llap{+}0.08 [-0.24, +0.46] & \llap{+}2.54 [+1.90, +3.24] & \llap{+}2.46 [+1.79, +3.16] \\
\makebox[1.3em][l]{\raisebox{-0.17em}{\includegraphics[height=1em]{fig/icons/helix.png}}}HelixWorld & 120 & \llap{-}0.13 & \phantom{0}0.2 & \llap{-}0.12 [-0.19, -0.07] & \llap{+}1.87 [+1.19, +2.59] & \llap{+}2.00 [+1.31, +2.80] \\
\makebox[1.3em][l]{\raisebox{-0.17em}{\includegraphics[height=1em]{fig/icons/jd.png}}}Echo-WM & 120 & \llap{+}0.54 & \phantom{0}0.5 & \llap{+}0.02 [-0.17, +0.21] & \llap{+}1.37 [+0.89, +1.89] & \llap{+}1.35 [+0.83, +1.89] \\
\makebox[1.3em][l]{\raisebox{-0.17em}{\includegraphics[height=1em]{fig/icons/alaya.pdf}}}AlayaWorld & 120 & \llap{+}1.10 & \phantom{0}1.0 & \llap{+}0.25 [-0.02, +0.53] & \llap{-}0.40 [-1.18, +0.37] & \llap{-}0.65 [-1.46, +0.15] \\
\Xhline{0.8pt}
\end{fittab}
\end{table*}

\begin{table*}[!tbp]
\centering
\caption{Commanded Turns Measured by Optical Flow with No Pose Estimate, on the Hour Sessions of the Continuous Models with Turns at Both Ends. Right Way is the share of turns of 30$^\circ$ or more whose summed horizontal flow follows the command in the first and last 10 minutes, Change its late minus early difference with a session-resampled 95\% interval and Holm-adjusted sign-flip p over the 9 models. Response is the late over early flow per commanded degree, and Blurred the same ratio for early segments blurred to late sharpness, which changes only sharpness.}
\label{tab:flowtrack}
\renewcommand{\arraystretch}{1.1}
\footnotesize
\begin{fittab}{\textwidth}{l|c|cc|cc|cc}
\Xhline{0.8pt}
Model & Sessions & Early & Late & Change & Holm $p$ & Response & Blurred \\
\midrule
\makebox[1.3em][l]{\raisebox{-0.17em}{\includegraphics[height=1em]{fig/icons/alibaba.pdf}}}ABot-World-0 & 101 & 88.28 & 87.95 & \phantom{0}\llap{-}0.33 [\phantom{0}-4.01, \phantom{0}+3.73] & 1.000 & 0.97 [\phantom{0}\phantom{-}0.85, \phantom{0}1.11] & 1.00 \\
\makebox[1.3em][l]{\raisebox{-0.17em}{\includegraphics[height=1em]{fig/icons/overworld.png}}}Waypoint-1.5 & 101 & 76.08 & 76.46 & \phantom{0}\llap{+}0.39 [\phantom{0}-3.95, \phantom{0}+4.70] & 1.000 & 1.03 [\phantom{0}\phantom{-}0.79, \phantom{0}1.36] & 0.99 \\
\makebox[1.3em][l]{\raisebox{-0.17em}{\includegraphics[height=1em]{fig/icons/tencent.pdf}}}WorldCrafter & 101 & 95.54 & 93.69 & \phantom{0}\llap{-}1.86 [\phantom{0}-5.07, \phantom{0}+1.11] & 1.000 & 0.99 [\phantom{0}\phantom{-}0.91, \phantom{0}1.06] & 1.00 \\
\makebox[1.3em][l]{\raisebox{-0.17em}{\includegraphics[height=1em]{fig/icons/alibaba.pdf}}}DreamX-World & 101 & 76.64 & 55.08 & \llap{-}21.56 [-26.95, -16.34] & 0.000 & 0.14 [\phantom{0}\phantom{-}0.04, \phantom{0}0.24] & 0.79 \\
\makebox[1.3em][l]{\raisebox{-0.17em}{\includegraphics[height=1em]{fig/icons/alaya.pdf}}}Alaya-EVOKE & 101 & 87.50 & 82.73 & \phantom{0}\llap{-}4.77 [\phantom{0}-8.79, \phantom{0}-0.80] & 0.155 & 0.81 [\phantom{0}\phantom{-}0.63, \phantom{0}1.00] & 1.00 \\
\makebox[1.3em][l]{\raisebox{-0.17em}{\includegraphics[height=1em]{fig/icons/cuhk.png}}}SolarWM & 101 & 64.09 & 53.61 & \llap{-}10.47 [-15.86, \phantom{0}-5.18] & 0.003 & \llap{-}0.15 [\phantom{0}-1.23, \phantom{0}1.28] & 0.96 \\
\makebox[1.3em][l]{\raisebox{-0.17em}{\includegraphics[height=1em]{fig/icons/helix.png}}}HelixWorld & 101 & 88.97 & 81.74 & \phantom{0}\llap{-}7.23 [-11.37, \phantom{0}-3.22] & 0.008 & 0.95 [\phantom{0}-0.78, \phantom{0}2.63] & 1.00 \\
\makebox[1.3em][l]{\raisebox{-0.17em}{\includegraphics[height=1em]{fig/icons/jd.png}}}Echo-WM & 101 & 89.36 & 85.28 & \phantom{0}\llap{-}4.08 [\phantom{0}-9.17, \phantom{0}+0.78] & 0.583 & 0.93 [\phantom{0}\phantom{-}0.73, \phantom{0}1.14] & 1.00 \\
\makebox[1.3em][l]{\raisebox{-0.17em}{\includegraphics[height=1em]{fig/icons/alaya.pdf}}}AlayaWorld & 101 & 56.86 & 54.32 & \phantom{0}\llap{-}2.54 [\phantom{0}-7.89, \phantom{0}+2.85] & 1.000 & 2.03 [-16.87, 13.81] & 0.74 \\
\Xhline{0.8pt}
\end{fittab}
\end{table*}

\noindent\textbf{Compute and Memory.}
The same 120 hour-session logs show steady compute per generated second.
GPU memory rises from 63.32 to 66.32\,GB for WorldCrafter~\cite{yu2026worldcrafter} and from 60.99 to 68.38\,GB for Alaya-EVOKE~\cite{yin2026evoke}, while changes for the other continuous-hour models are at most 0.01\,GB.
These figures reflect the evaluated inference implementations over 1 hour.

\subsection{Revisit Diagnostics}

\begin{figure*}[!tbp]
\centering
\includegraphics[width=\linewidth]{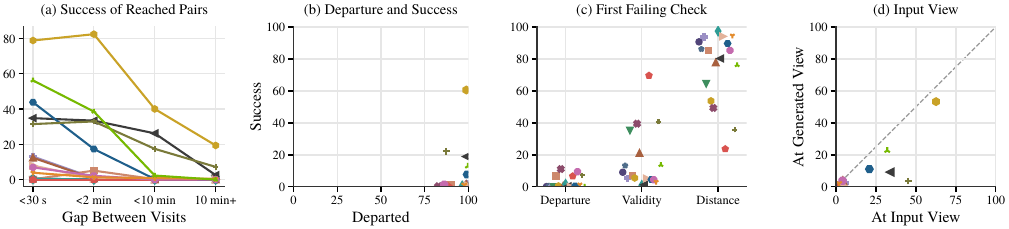}
\caption{Revisit Diagnostics on All \nNMain Sessions. (a) Success by gap among reached pairs. (b) Success versus departure. (c) First failing check. (d) Appearance-match rates among valid departed pairs, averaged equally over gap bins with at least 10 pairs of each view type.}
\label{fig:revisit}
\end{figure*}

\Cref{fig:revisit} breaks down revisit performance by gap, departure and failure stage across all \nNMain sessions.
Its gap curves pool reached pairs, whereas \Cref{tab:pairs} averages pass rates across sessions over all \nNPlanned planned pairs.
The Input and Generated columns of \Cref{tab:pairs} each average over sessions that contain the corresponding view type.
The 2 aggregations thus measure pair-level and session-level rates.

\noindent\textbf{Gate and Span Checks.}
\begin{table*}[!tbp]
\centering
\caption{Revisit Success under Fairer Views. Continuous marks models that finish the hour without a restart. No Rotation removes the 30$^\circ$ measured-rotation threshold of the departure gate and keeps covisibility, a sensitivity test for turn gain. First 2 Min keeps pairs that end within every native limit and averages over sessions. Rotation is the median measured rotation away.}
\label{tab:fairviews}
\renewcommand{\arraystretch}{1.1}
\footnotesize
\begin{fittab}{\textwidth}{l|c|ccc|c}
\Xhline{0.8pt}
Model & Continuous & Ours & No Rotation & First 2 Min & Rotation \\
\midrule
\makebox[1.3em][l]{\raisebox{-0.17em}{\includegraphics[height=1em]{fig/icons/alibaba.pdf}}}ABot-World-0 & Yes & \phantom{0}0.04 & \phantom{0}0.06 & \phantom{0}0.00 & 178.5 \\
\makebox[1.3em][l]{\raisebox{-0.17em}{\includegraphics[height=1em]{fig/icons/skywork.pdf}}}Matrix-Game 2.0 & No & \phantom{0}0.00 & \phantom{0}0.00 & \phantom{0}0.00 & 167.7 \\
\makebox[1.3em][l]{\raisebox{-0.17em}{\includegraphics[height=1em]{fig/icons/zing.pdf}}}Zing-0.5 & No & \phantom{0}1.34 & \phantom{0}1.34 & \phantom{0}3.19 & 179.2 \\
\makebox[1.3em][l]{\raisebox{-0.17em}{\includegraphics[height=1em]{fig/icons/overworld.png}}}Waypoint-1.5 & Yes & \phantom{0}0.00 & \phantom{0}0.00 & \phantom{0}0.00 & 179.5 \\
\makebox[1.3em][l]{\raisebox{-0.17em}{\includegraphics[height=1em]{fig/icons/robbyant.png}}}LingBot-World 2.0\textsubscript{1.3B} & No & \phantom{0}0.86 & \phantom{0}0.95 & \phantom{0}3.65 & 179.1 \\
\makebox[1.3em][l]{\raisebox{-0.17em}{\includegraphics[height=1em]{fig/icons/tencent.pdf}}}WorldCrafter & Yes & 60.56 & 60.68 & 81.43 & 106.4 \\
\makebox[1.3em][l]{\raisebox{-0.17em}{\includegraphics[height=1em]{fig/icons/alibaba.pdf}}}DreamX-World & Yes & \phantom{0}0.05 & \phantom{0}0.19 & \phantom{0}0.11 & \phantom{0}91.4 \\
\makebox[1.3em][l]{\raisebox{-0.17em}{\includegraphics[height=1em]{fig/icons/riemann.png}}}Matrix-Game 3.5 & No & \phantom{0}1.17 & \phantom{0}1.20 & \phantom{0}2.05 & 169.0 \\
\makebox[1.3em][l]{\raisebox{-0.17em}{\includegraphics[height=1em]{fig/icons/nvidia.pdf}}}SANA-WM & No & \phantom{0}0.03 & \phantom{0}0.09 & \phantom{0}0.14 & 171.7 \\
\makebox[1.3em][l]{\raisebox{-0.17em}{\includegraphics[height=1em]{fig/icons/alaya.pdf}}}Alaya-EVOKE & Yes & 18.92 & 18.94 & 34.44 & 154.9 \\
\makebox[1.3em][l]{\raisebox{-0.17em}{\includegraphics[height=1em]{fig/icons/robbyant.png}}}LingBot-World 2.0\textsubscript{14B} & No & \phantom{0}0.75 & \phantom{0}0.77 & \phantom{0}1.86 & 179.4 \\
\makebox[1.3em][l]{\raisebox{-0.17em}{\includegraphics[height=1em]{fig/icons/cuhk.png}}}SolarWM & Yes & \phantom{0}0.00 & \phantom{0}0.00 & \phantom{0}0.00 & 118.6 \\
\makebox[1.3em][l]{\raisebox{-0.17em}{\includegraphics[height=1em]{fig/icons/hunyuan.pdf}}}WorldPlay2 & No & \phantom{0}7.73 & \phantom{0}7.86 & 21.73 & 178.8 \\
\makebox[1.3em][l]{\raisebox{-0.17em}{\includegraphics[height=1em]{fig/icons/helix.png}}}HelixWorld & Yes & \phantom{0}1.30 & \phantom{0}2.22 & \phantom{0}4.26 & \phantom{0}74.9 \\
\makebox[1.3em][l]{\raisebox{-0.17em}{\includegraphics[height=1em]{fig/icons/jd.png}}}Echo-WM & Yes & \phantom{0}1.20 & \phantom{0}1.33 & \phantom{0}2.42 & 157.1 \\
\makebox[1.3em][l]{\raisebox{-0.17em}{\includegraphics[height=1em]{fig/icons/alaya.pdf}}}AlayaWorld & Yes & 22.26 & 22.42 & 32.23 & 158.2 \\
\makebox[1.3em][l]{\raisebox{-0.17em}{\includegraphics[height=1em]{fig/icons/nvidia.pdf}}}Lyra 2.0 & No & 12.93 & 12.96 & 45.06 & 156.5 \\
\Xhline{0.8pt}
\end{fittab}
\end{table*}

Removing the $30^\circ$ rotation threshold from the departure gate raises DreamX-World only from 0.05\% to 0.19\% and HelixWorld from 1.30\% to 2.22\%, with rank correlation 1.00 in \Cref{tab:fairviews}.
In the first 2 minutes, which fall within every native limit, the session-averaged rank correlation with full-session scores is 0.95, matching the pooled comparison in \Cref{tab:common}, while the restarting models Lyra 2.0 at 45.06\% and WorldPlay2 at 21.73\% show the largest gains.

\noindent\textbf{Failure Stages.}
Across all \nNMain sessions, endpoint appearance mismatch is the most frequent failure stage for \nNDistanceMost of the \nNModels models, as shown in \Cref{fig:revisit}c.
Non-departure dominates DreamX-World~\cite{team2026dreamx}, SolarWM~\cite{huang2026solarwm} and AlayaWorld~\cite{team2026alayaworld}, while invalid frames dominate Waypoint-1.5~\cite{rajpal2026waypoint}.
Matrix-Game 2.0~\cite{he2025matrixgame2}, for example, departs on \nMatrixGameTwoDeparted\% of planned pairs in \Cref{tab:pairs} but achieves only \nMatrixGameTwoSuccess\% revisit success.
Pooling all \nNPlanned planned pairs in \Cref{tab:split}, WorldCrafter~\cite{yu2026worldcrafter} departs on 99.5\% of pairs, against 98.9\% averaged over sessions in \Cref{tab:pairs}. Its measured orientation, chained over the gap as a rotation-only check, returns within $20^\circ$ of the first visit on 62.3\% of departed pairs, and it matches in DreamSim~\cite{fu2023dreamsim} on 45.3\% of valid departed pairs with a closed orientation and 38.0\% with an open one, giving a joint pass rate of 27.8\% versus 9.1\% for Alaya-EVOKE and under 8\% for the rest.
\begin{table*}[!tbp]
\centering
\caption{Revisit Pair Breakdown on the 10,045 Planned Pairs of All 840 Sessions. Shares average over sessions with 95\% intervals for Success, Input and Generated use sessions with each view type, and Orient. Closed is the share of successes whose measured orientation returns within 20$^\circ$, which checks rotation only.}
\label{tab:pairs}
\renewcommand{\arraystretch}{1.1}
\footnotesize
\begin{fittab}{\textwidth}{l|ccc|c|cc|c}
\Xhline{0.8pt}
 &  &  &  &  & \multicolumn{2}{c|}{Success at} &  \\
\multirow{-2}{*}{Model} & \multirow{-2}{*}{Reached} & \multirow{-2}{*}{Departed} & \multirow{-2}{*}{Valid} & \multirow{-2}{*}{Success} & Input & Generated & \multirow{-2}{*}{Orient. Closed} \\
\midrule
\makebox[1.3em][l]{\raisebox{-0.17em}{\includegraphics[height=1em]{fig/icons/static.pdf}}}Static Baseline & 100.00 & \phantom{0}0.00 & \phantom{0}0.00 & \phantom{0}0.00\,$\pm$\,0.00 & \phantom{0}0.00 & \phantom{0}0.00 & -- \\
\makebox[1.3em][l]{\raisebox{-0.17em}{\includegraphics[height=1em]{fig/icons/alibaba.pdf}}}ABot-World-0 & 100.00 & 99.53 & 90.38 & \phantom{0}0.04\,$\pm$\,0.05 & \phantom{0}0.00 & \phantom{0}0.10 & \phantom{0}66.67 \\
\makebox[1.3em][l]{\raisebox{-0.17em}{\includegraphics[height=1em]{fig/icons/skywork.pdf}}}Matrix-Game 2.0 & 100.00 & 98.80 & 85.77 & \phantom{0}0.00\,$\pm$\,0.01 & \phantom{0}0.00 & \phantom{0}0.45 & \phantom{00}0.00 \\
\makebox[1.3em][l]{\raisebox{-0.17em}{\includegraphics[height=1em]{fig/icons/zing.pdf}}}Zing-0.5 & 100.00 & 99.60 & 94.54 & \phantom{0}1.34\,$\pm$\,0.47 & \phantom{0}1.22 & \phantom{0}2.47 & \phantom{0}71.59 \\
\makebox[1.3em][l]{\raisebox{-0.17em}{\includegraphics[height=1em]{fig/icons/overworld.png}}}Waypoint-1.5 & 100.00 & 99.92 & 57.59 & \phantom{0}0.00\,$\pm$\,0.00 & \phantom{0}0.00 & \phantom{0}0.00 & -- \\
\makebox[1.3em][l]{\raisebox{-0.17em}{\includegraphics[height=1em]{fig/icons/robbyant.png}}}LingBot-World 2.0\textsubscript{1.3B} & 100.00 & 89.86 & 84.09 & \phantom{0}0.86\,$\pm$\,0.33 & \phantom{0}1.08 & \phantom{0}0.36 & \phantom{0}11.36 \\
\makebox[1.3em][l]{\raisebox{-0.17em}{\includegraphics[height=1em]{fig/icons/tencent.pdf}}}WorldCrafter & 100.00 & 98.91 & 92.94 & 60.56\,$\pm$\,4.12 & 61.92 & 57.84 & \phantom{0}69.10 \\
\makebox[1.3em][l]{\raisebox{-0.17em}{\includegraphics[height=1em]{fig/icons/alibaba.pdf}}}DreamX-World & 100.00 & 82.99 & 52.64 & \phantom{0}0.05\,$\pm$\,0.07 & \phantom{0}0.05 & \phantom{0}0.05 & \phantom{0}66.67 \\
\makebox[1.3em][l]{\raisebox{-0.17em}{\includegraphics[height=1em]{fig/icons/riemann.png}}}Matrix-Game 3.5 & 100.00 & 98.88 & 81.76 & \phantom{0}1.17\,$\pm$\,0.50 & \phantom{0}0.76 & \phantom{0}1.64 & \phantom{0}83.33 \\
\makebox[1.3em][l]{\raisebox{-0.17em}{\includegraphics[height=1em]{fig/icons/nvidia.pdf}}}SANA-WM & 100.00 & 96.51 & 95.41 & \phantom{0}0.03\,$\pm$\,0.04 & \phantom{0}0.04 & \phantom{0}0.00 & 100.00 \\
\makebox[1.3em][l]{\raisebox{-0.17em}{\includegraphics[height=1em]{fig/icons/alaya.pdf}}}Alaya-EVOKE & 100.00 & 99.06 & 97.49 & 18.92\,$\pm$\,3.66 & 23.27 & 10.61 & \phantom{0}50.77 \\
\makebox[1.3em][l]{\raisebox{-0.17em}{\includegraphics[height=1em]{fig/icons/robbyant.png}}}LingBot-World 2.0\textsubscript{14B} & 100.00 & 99.80 & 95.44 & \phantom{0}0.75\,$\pm$\,0.35 & \phantom{0}0.86 & \phantom{0}0.68 & \phantom{0}83.93 \\
\makebox[1.3em][l]{\raisebox{-0.17em}{\includegraphics[height=1em]{fig/icons/cuhk.png}}}SolarWM & 100.00 & 88.53 & 27.73 & \phantom{0}0.00\,$\pm$\,0.00 & \phantom{0}0.00 & \phantom{0}0.00 & -- \\
\makebox[1.3em][l]{\raisebox{-0.17em}{\includegraphics[height=1em]{fig/icons/hunyuan.pdf}}}WorldPlay2 & 100.00 & 99.34 & 94.40 & \phantom{0}7.73\,$\pm$\,1.53 & \phantom{0}7.06 & 10.02 & \phantom{0}63.36 \\
\makebox[1.3em][l]{\raisebox{-0.17em}{\includegraphics[height=1em]{fig/icons/helix.png}}}HelixWorld & 100.00 & 86.23 & 79.56 & \phantom{0}1.30\,$\pm$\,0.71 & \phantom{0}1.56 & \phantom{0}2.00 & \phantom{0}57.53 \\
\makebox[1.3em][l]{\raisebox{-0.17em}{\includegraphics[height=1em]{fig/icons/jd.png}}}Echo-WM & 100.00 & 97.69 & 93.46 & \phantom{0}1.20\,$\pm$\,0.68 & \phantom{0}1.22 & \phantom{0}1.65 & \phantom{0}16.30 \\
\makebox[1.3em][l]{\raisebox{-0.17em}{\includegraphics[height=1em]{fig/icons/alaya.pdf}}}AlayaWorld & 100.00 & 87.37 & 58.21 & 22.26\,$\pm$\,3.43 & 29.14 & \phantom{0}1.53 & \phantom{0}17.33 \\
\makebox[1.3em][l]{\raisebox{-0.17em}{\includegraphics[height=1em]{fig/icons/nvidia.pdf}}}Lyra 2.0 & 100.00 & 99.80 & 81.95 & 12.93\,$\pm$\,1.98 & 13.56 & 18.86 & \phantom{0}74.02 \\
\Xhline{0.8pt}
\end{fittab}
\end{table*}

\noindent\textbf{Conditioning View and Gap.}
For the input/generated comparison in \Cref{fig:revisit}d, we retain pairs that passed departure and validity checks across all \nNMain sessions.
We compute appearance-match rates separately for each view type in the intervals $[5,30)$, $[30,120)$, $[120,600)$ and $[600,3601)$ seconds.
A bin contributes only if both view types have at least 10 eligible pairs, and the retained bins receive equal weight.
WorldCrafter~\cite{yu2026worldcrafter} and AlayaWorld~\cite{team2026alayaworld} score higher on input views than generated views under this gap-matched comparison.
Without gap binning, WorldCrafter~\cite{yu2026worldcrafter} achieves \nWorldcrafterSuccess\% session-averaged revisit success with a confidence-interval half-width of \nWorldcrafterSuccessCI percentage points in \Cref{tab:pairs}, reaching \nWorldcrafterSuccessInput\% at input views and \nWorldcrafterSuccessGenerated\% at generated views.

\begin{figure}[!tbp]
\centering
\includegraphics[width=\linewidth]{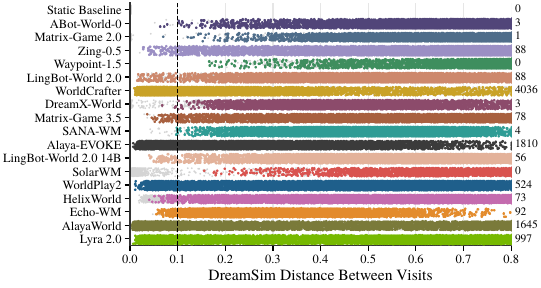}
\caption{Reached Revisit Pairs on All \nNMain Sessions. Each dot shows one DreamSim distance and is colored when departure and validity pass. The dashed line marks the success threshold, with counts on the right.}
\label{fig:pairs}
\end{figure}

\noindent\textbf{Appearance and Orientation Closure.}
\Cref{fig:pairs} plots the DreamSim distances across all \nNMain sessions and highlights pairs that pass the departure and validity checks.
Among successful revisits in \Cref{tab:pairs}, \nWorldcrafterPoseClosed\% also return to within $20^\circ$ of the first measured orientation for WorldCrafter~\cite{yu2026worldcrafter}, compared with \nAlayaworldPoseClosed\% for AlayaWorld~\cite{team2026alayaworld}.
These conditional proportions measure agreement between appearance and orientation diagnostics in the same video, where orientation closure checks only rotation accumulated over the gap.

Across all \nNMain sessions containing each view type in \Cref{tab:pairs}, WorldCrafter achieves \nWorldcrafterSuccessInput\% revisit success at input views and \nWorldcrafterSuccessGenerated\% at generated views, while Alaya-EVOKE~\cite{yin2026evoke} at 23.27\% versus 10.61\% and AlayaWorld at 29.14\% versus 1.53\% also score higher at input views and Lyra 2.0 scores higher at generated views, 13.56\% versus 18.86\%.
\Cref{fig:revisit}d compares appearance-match rates among valid departed pairs at matched gap bins, while journey sessions provide a complementary test where every planned return targets a generated view, and \Cref{tab:types} gives WorldCrafter \nWorldcrafterSuccessJourney\% on journeys versus \nWorldcrafterSuccessExcursion\% on excursions.
Within sessions containing both view types, \Cref{tab:design} shows this gap reversing to \nDesignWorldCrafterGap percentage points $[\nDesignWorldCrafterLow, \nDesignWorldCrafterHigh]$, though this remains a within-session association because delay and excursion demands are not matched between the 2 view types.

\noindent\textbf{Restart Boundaries.}
For the 8 models that restart at a native limit, \Cref{tab:split} compares revisit success within a contiguous segment against the \nNAcrossPairs reached model--pair observations that span a restart across all \nNMain sessions.
Within-segment pairs succeed at \nLyraTwoSuccessWithin\% for Lyra 2.0~\cite{shen2026lyra2}, and \nWorldplayTwoSuccessWithin\% for WorldPlay2~\cite{zhang2026worldplay2}, whereas pairs spanning a restart succeed at most at \nLyraTwoSuccessAcross\% for Lyra 2.0, \nWorldplayTwoSuccessAcross\% for WorldPlay2, \nLingbotWorldBigSuccessAcross\% for LingBot-World 2.0 14B~\cite{gao2026lingbotworld2} and 0.0\% for the remaining 5 restarting models.
The standard end-to-end score therefore captures the sharp drop in revisit success after a state reset.
\Cref{tab:pairs} reports the proportions at each stage along with scene-resampled confidence intervals.

\noindent\textbf{Elapsed Time and Retention.}
\begin{table*}[!tbp]
\centering
\caption{Revisit Success in the Hour Tier by Elapsed Minutes, at a Gap Under 30\,s and at Least 2 Units of Commanded Displacement. Pair counts are in parentheses. Departed and Valid are rates in the last bin. $\Delta$ is paired within a session, after 40 minus before 20 minutes, with a scene-resampled 95\% interval. Floor applies the same pass rule to two views at least $45^\circ$ apart in the same rollouts.}
\label{tab:strata}
\renewcommand{\arraystretch}{1.1}
\footnotesize
\begin{fittab}{\textwidth}{l|ccc|c|cc}
\Xhline{0.8pt}
Model & 0--10 & 10--30 & 30--60 & Dep./Valid & $\Delta$ & Floor \\
\midrule
\makebox[1.3em][l]{\raisebox{-0.17em}{\includegraphics[height=1em]{fig/icons/tencent.pdf}}}WorldCrafter & 100.00 (47) & 92.50 (80) & 53.97 (126) & 84.13/76.98 & \llap{-}31.25 [-51.79, -11.72] & 0.37 \\
\makebox[1.3em][l]{\raisebox{-0.17em}{\includegraphics[height=1em]{fig/icons/nvidia.pdf}}}Lyra 2.0 & 48.94 (47) & 48.75 (80) & 48.41 (126) & 90.48/80.95 & \phantom{0}\llap{-}3.47 [-28.27, \phantom{-}19.80] & 0.83 \\
\makebox[1.3em][l]{\raisebox{-0.17em}{\includegraphics[height=1em]{fig/icons/alaya.pdf}}}Alaya-EVOKE & 19.15 (47) & 7.50 (80) & 0.00 (126) & 53.17/100.00 & \llap{-}20.31 [-36.46, \phantom{0}-2.34] & 1.26 \\
\makebox[1.3em][l]{\raisebox{-0.17em}{\includegraphics[height=1em]{fig/icons/hunyuan.pdf}}}WorldPlay2 & 40.43 (47) & 20.00 (80) & 13.49 (126) & 96.83/94.44 & \phantom{0}\llap{-}6.60 [-16.07, \phantom{0}\phantom{-}3.48] & 1.28 \\
\makebox[1.3em][l]{\raisebox{-0.17em}{\includegraphics[height=1em]{fig/icons/alaya.pdf}}}AlayaWorld & 6.38 (47) & 1.25 (80) & 3.17 (126) & 22.22/71.43 & \phantom{0}1.04 [\phantom{0}\phantom{-}0.00, \phantom{0}\phantom{-}2.50] & 2.04 \\
\Xhline{0.8pt}
\end{fittab}
\end{table*}

\Cref{tab:strata} holds the gap under 30\,s and requires at least 2 units of commanded displacement, then bins the same hour-tier pairs by the time of the first visit.
Alaya-EVOKE also falls by $-20.31$ $[-36.46, -2.34]$, while the intervals for Lyra 2.0 $[-28.27, 19.80]$ and WorldPlay2~\cite{zhang2026worldplay2} span zero and that of AlayaWorld $[0.00, 2.50]$ touches zero.
Without the displacement requirement, the same contrast covers 355 pairs per model in 38 sessions and still shows a decline of $-25.27$ points $[-36.96, -13.66]$ for WorldCrafter and $-11.81$ $[-19.96, -3.33]$ for Alaya-EVOKE, while the change for Lyra 2.0 remains inconclusive at $-8.89$ $[-20.30, 2.65]$.
Frame validity also drops late in the rollout for WorldCrafter and Lyra 2.0, reaching 76.98\% and 80.95\% in the last bin.
Applying the same pass rule to 2 views at least $45^\circ$ apart in the same rollouts passes at most 1.42\% of pairs in \Cref{tab:gatedexcess}.
Because Lyra 2.0 and WorldPlay2 restart every few minutes, elapsed time for them reflects the age of a conditioning-frame chain rather than continuous model state, making their rows not comparable with the continuous models.
\begin{table*}[!tbp]
\centering
\caption{Revisit Excess on All Sessions. Return is the gated pass rate of planned pairs that have an off-view pair, Off-View the pass rate of those off-view pairs under the same departure, validity and DreamSim gates, and Excess their session-averaged difference with a scene-resampled interval.}
\label{tab:gatedexcess}
\renewcommand{\arraystretch}{1.1}
\footnotesize
\begin{fittab}{\textwidth}{l|cc|cc|c}
\Xhline{0.8pt}
Model & Sessions & Pairs & Return & Off-View & Excess \\
\midrule
\makebox[1.3em][l]{\raisebox{-0.17em}{\includegraphics[height=1em]{fig/icons/tencent.pdf}}}WorldCrafter & 548 & 7066 & 61.84 & 0.42 & 61.41 [\phantom{-}57.60, \phantom{-}65.35] \\
\makebox[1.3em][l]{\raisebox{-0.17em}{\includegraphics[height=1em]{fig/icons/alaya.pdf}}}AlayaWorld & 548 & 7066 & 22.86 & 0.55 & 22.31 [\phantom{-}18.85, \phantom{-}25.78] \\
\makebox[1.3em][l]{\raisebox{-0.17em}{\includegraphics[height=1em]{fig/icons/alaya.pdf}}}Alaya-EVOKE & 548 & 7066 & 20.42 & 0.41 & 20.00 [\phantom{-}16.42, \phantom{-}23.68] \\
\makebox[1.3em][l]{\raisebox{-0.17em}{\includegraphics[height=1em]{fig/icons/nvidia.pdf}}}Lyra 2.0 & 548 & 7066 & 14.54 & 0.74 & 13.80 [\phantom{-}11.77, \phantom{-}15.88] \\
\makebox[1.3em][l]{\raisebox{-0.17em}{\includegraphics[height=1em]{fig/icons/hunyuan.pdf}}}WorldPlay2 & 548 & 7066 & \phantom{0}8.61 & 0.50 & \phantom{0}8.11 [\phantom{0}\phantom{-}6.47, \phantom{0}\phantom{-}9.92] \\
\makebox[1.3em][l]{\raisebox{-0.17em}{\includegraphics[height=1em]{fig/icons/riemann.png}}}Matrix-Game 3.5 & 548 & 7066 & \phantom{0}1.45 & 0.04 & \phantom{0}1.42 [\phantom{0}\phantom{-}0.79, \phantom{0}\phantom{-}2.22] \\
\makebox[1.3em][l]{\raisebox{-0.17em}{\includegraphics[height=1em]{fig/icons/zing.pdf}}}Zing-0.5 & 548 & 7066 & \phantom{0}1.89 & 0.59 & \phantom{0}1.30 [\phantom{0}\phantom{-}0.58, \phantom{0}\phantom{-}2.09] \\
\makebox[1.3em][l]{\raisebox{-0.17em}{\includegraphics[height=1em]{fig/icons/helix.png}}}HelixWorld & 548 & 7066 & \phantom{0}1.43 & 0.33 & \phantom{0}1.09 [\phantom{0}\phantom{-}0.51, \phantom{0}\phantom{-}1.77] \\
\makebox[1.3em][l]{\raisebox{-0.17em}{\includegraphics[height=1em]{fig/icons/jd.png}}}Echo-WM & 548 & 7066 & \phantom{0}1.13 & 0.51 & \phantom{0}0.62 [\phantom{0}\phantom{-}0.28, \phantom{0}\phantom{-}1.04] \\
\makebox[1.3em][l]{\raisebox{-0.17em}{\includegraphics[height=1em]{fig/icons/robbyant.png}}}LingBot-World 2.0\textsubscript{14B} & 548 & 7066 & \phantom{0}0.85 & 0.57 & \phantom{0}0.28 [\phantom{0}-0.21, \phantom{0}\phantom{-}0.78] \\
\makebox[1.3em][l]{\raisebox{-0.17em}{\includegraphics[height=1em]{fig/icons/nvidia.pdf}}}SANA-WM & 548 & 7066 & \phantom{0}0.04 & 0.00 & \phantom{0}0.04 [\phantom{0}\phantom{-}0.00, \phantom{0}\phantom{-}0.09] \\
\makebox[1.3em][l]{\raisebox{-0.17em}{\includegraphics[height=1em]{fig/icons/alibaba.pdf}}}ABot-World-0 & 548 & 7066 & \phantom{0}0.05 & 0.03 & \phantom{0}0.02 [\phantom{0}-0.03, \phantom{0}\phantom{-}0.09] \\
\makebox[1.3em][l]{\raisebox{-0.17em}{\includegraphics[height=1em]{fig/icons/skywork.pdf}}}Matrix-Game 2.0 & 548 & 7066 & \phantom{0}0.01 & 0.00 & \phantom{0}0.01 [\phantom{0}\phantom{-}0.00, \phantom{0}\phantom{-}0.04] \\
\makebox[1.3em][l]{\raisebox{-0.17em}{\includegraphics[height=1em]{fig/icons/alibaba.pdf}}}DreamX-World & 548 & 7066 & \phantom{0}0.06 & 0.05 & \phantom{0}0.00 [\phantom{0}-0.07, \phantom{0}\phantom{-}0.10] \\
\makebox[1.3em][l]{\raisebox{-0.17em}{\includegraphics[height=1em]{fig/icons/static.pdf}}}Static Baseline & 548 & 7066 & \phantom{0}0.00 & 0.00 & \phantom{0}0.00 [\phantom{0}\phantom{-}0.00, \phantom{0}\phantom{-}0.00] \\
\makebox[1.3em][l]{\raisebox{-0.17em}{\includegraphics[height=1em]{fig/icons/overworld.png}}}Waypoint-1.5 & 548 & 7066 & \phantom{0}0.00 & 0.00 & \phantom{0}0.00 [\phantom{0}\phantom{-}0.00, \phantom{0}\phantom{-}0.00] \\
\makebox[1.3em][l]{\raisebox{-0.17em}{\includegraphics[height=1em]{fig/icons/cuhk.png}}}SolarWM & 548 & 7066 & \phantom{0}0.00 & 0.00 & \phantom{0}0.00 [\phantom{0}\phantom{-}0.00, \phantom{0}\phantom{-}0.00] \\
\makebox[1.3em][l]{\raisebox{-0.17em}{\includegraphics[height=1em]{fig/icons/robbyant.png}}}LingBot-World 2.0\textsubscript{1.3B} & 548 & 7066 & \phantom{0}0.85 & 1.42 & \phantom{0}\llap{-}0.57 [\phantom{0}-1.14, \phantom{0}-0.07] \\
\Xhline{0.8pt}
\end{fittab}
\end{table*}

\begin{table*}[!tbp]
\centering
\caption{State and Command Commitment of the Continuous Models Compared on Long Gaps. Chunk is the control committed ahead of generation and Peak the GPU peak on hour sessions. Host memory is not measured.}
\label{tab:state}
\renewcommand{\arraystretch}{1.1}
\footnotesize
\begin{fittab}{\linewidth}{l|l|c|c}
\Xhline{0.8pt}
Model & Retained Scene State & Chunk & Peak (GB) \\
\midrule
\makebox[1.3em][l]{\raisebox{-0.17em}{\includegraphics[height=1em]{fig/icons/tencent.pdf}}}WorldCrafter & all past latents and poses, 8 retrieved per chunk & 2.06\,s & 71.60 \\
\makebox[1.3em][l]{\raisebox{-0.17em}{\includegraphics[height=1em]{fig/icons/alaya.pdf}}}Alaya-EVOKE & point cloud & 1.50\,s & 70.20 \\
\makebox[1.3em][l]{\raisebox{-0.17em}{\includegraphics[height=1em]{fig/icons/alaya.pdf}}}AlayaWorld & bank of 320 frames, 160 recent & 1.33\,s & 67.80 \\
\makebox[1.3em][l]{\raisebox{-0.17em}{\includegraphics[height=1em]{fig/icons/helix.png}}}HelixWorld & 1 sink block and the 2 latest blocks & 1.33\,s & 68.70 \\
\makebox[1.3em][l]{\raisebox{-0.17em}{\includegraphics[height=1em]{fig/icons/jd.png}}}Echo-WM & 7 sink and 12 FIFO latents & 1.00\,s & 65.30 \\
\Xhline{0.8pt}
\end{fittab}
\end{table*}

\begin{table}[!tbp]
\centering
\caption{Revisit Support and Success by Gap on All Sessions. Weight is the share of the session-averaged score carried by each gap. Rates pool the pairs of each gap, so they do not sum to the session average, and Closed also requires the measured rotation and displacement between the 2 visits to close.}
\label{tab:retention}
\renewcommand{\arraystretch}{1.1}
\footnotesize
\begin{fittab}{\linewidth}{l|c|c|ccccc}
\Xhline{0.8pt}
 &  &  & World & Alaya & Echo & Alaya & Helix \\
\multirow{-2}{*}{Gap} & \multirow{-2}{*}{Pairs} & \multirow{-2}{*}{Weight} & Crafter & World & WM & EVOKE & World \\
\midrule
\multicolumn{8}{l}{\textit{Revisit}} \\
\hline
5--30\,s & \phantom{0}565 & \phantom{0}9.49 & 78.94 & 31.50 & 3.89 & 34.87 & 6.90 \\
0.5--2\,min & 1533 & 25.46 & 82.52 & 33.01 & 1.30 & 33.46 & 2.15 \\
2--10\,min & 3790 & 35.80 & 40.08 & 17.44 & 0.84 & 26.23 & 0.00 \\
10\,min+ & 4157 & 29.25 & 19.39 & \phantom{0}7.22 & 0.43 & \phantom{0}2.55 & 0.02 \\
\Xhline{0.5pt}
\multicolumn{8}{l}{\textit{Closed}} \\
\hline
5--30\,s & \phantom{0}565 & \phantom{0}9.49 & 72.92 & 22.12 & 2.12 & 30.09 & 4.78 \\
0.5--2\,min & 1533 & 25.46 & 70.58 & \phantom{0}8.87 & 0.07 & 20.42 & 0.98 \\
2--10\,min & 3790 & 35.80 & 28.05 & \phantom{0}0.55 & 0.05 & 10.79 & 0.00 \\
10\,min+ & 4157 & 29.25 & \phantom{0}5.58 & \phantom{0}0.07 & 0.00 & \phantom{0}0.65 & 0.00 \\
\Xhline{0.8pt}
\end{fittab}
\end{table}

Gaps over 10 minutes make up 4,157 of 10,045 planned pairs and account for 29.25\% of the session-averaged score across 307 sessions and all 120 scenes, as \Cref{tab:retention} shows.
Zero rates here are empirical results on these pairs rather than bounds for unseen scenes. These rows compare deployed systems under the state policies of \Cref{tab:state} without matching memory budgets.
\begin{table}[!tbp]
\centering
\caption{Early Prefixes against the Second Half of the 120 1-Hour Sessions. $\rho$ is the rank correlation over the 17 models between Revisit Success on pairs that end within the prefix and on pairs that start after minute 30, and WorldCrafter gives its rate within the prefix against 45.76\% in the second half.}
\label{tab:prefix}
\renewcommand{\arraystretch}{1.1}
\footnotesize
\begin{fittab}{\linewidth}{l|cc}
\Xhline{0.8pt}
Prefix & $\rho$ & WorldCrafter \\
\midrule
First 2 Minutes & 0.42 & 84.34 \\
First 10 Minutes & 0.52 & 57.81 \\
First 30 Minutes & 0.56 & 44.24 \\
\Xhline{0.8pt}
\end{fittab}
\end{table}

\begin{table}[!tbp]
\centering
\caption{Rater Labels on 400 Random Pairs per Model at Gaps over 10 Minutes. Place and View are rater shares of all sampled pairs showing the same place or the same view, and the last 2 columns take the same shares among the pairs that pass the revisit rule.}
\label{tab:longlabels}
\renewcommand{\arraystretch}{1.1}
\footnotesize
\begin{fittab}{\linewidth}{l|cc|cc|cc}
\Xhline{0.8pt}
 &  &  & \multicolumn{2}{c|}{All Pairs} & \multicolumn{2}{c}{Passing Pairs} \\
\multirow{-2}{*}{Model} & \multirow{-2}{*}{Pairs} & \multirow{-2}{*}{Passing} & Place & View & Place & View \\
\midrule
\makebox[1.3em][l]{\raisebox{-0.17em}{\includegraphics[height=1em]{fig/icons/tencent.pdf}}}WorldCrafter & 400 & 81 & 76.00 & 26.00 & \phantom{0}93.83 & 54.32 \\
\makebox[1.3em][l]{\raisebox{-0.17em}{\includegraphics[height=1em]{fig/icons/alaya.pdf}}}Alaya-EVOKE & 400 & \phantom{0}5 & 14.25 & \phantom{0}0.00 & 100.00 & \phantom{0}0.00 \\
\makebox[1.3em][l]{\raisebox{-0.17em}{\includegraphics[height=1em]{fig/icons/jd.png}}}Echo-WM & 400 & \phantom{0}0 & \phantom{0}5.00 & \phantom{0}0.00 & -- & -- \\
\Xhline{0.8pt}
\end{fittab}
\end{table}

\Cref{tab:prefix} compares Revisit Success early in each hour session with its second half. The rank correlation rises only from 0.42 for the first 2 minutes to 0.56 for the first 30 minutes, so even a half-hour prefix leaves the late ranking uncertain.
\Cref{tab:longlabels} labels random pairs at gaps over 10 minutes. WorldCrafter passes 81 of its 400 pairs, and raters see the same place in 93.83\% of these passes but the same view in only 54.32\%, while Alaya-EVOKE and Echo-WM rarely show the same place.

\subsection{Memory Ablation and Adapter Variants}

\begin{table}[!tbp]
\centering
\caption{Memory Retrieval Ablation for Matrix-Game 3.0 on 36 Sessions up to 5 Minutes.}
\label{tab:memory_ablation}
\renewcommand{\arraystretch}{1.1}
\footnotesize
\begin{fittab}{\linewidth}{l|cc}
\Xhline{0.8pt}
Variant & Motion Accuracy & Revisit Success \\
\midrule
\makebox[1.3em][l]{\raisebox{-0.17em}{\includegraphics[height=1em]{fig/icons/skywork.pdf}}}Released Loop & 64.06 & \phantom{0}3.44 \\
\makebox[1.3em][l]{\raisebox{-0.17em}{\includegraphics[height=1em]{fig/icons/skywork.pdf}}}Released Loop without Retrieval & 60.03 & \phantom{0}0.00 \\
\makebox[1.3em][l]{\raisebox{-0.17em}{\includegraphics[height=1em]{fig/icons/skywork.pdf}}}2\,s Adapter & 58.39 & \phantom{0}5.31 \\
\makebox[1.3em][l]{\raisebox{-0.17em}{\includegraphics[height=1em]{fig/icons/skywork.pdf}}}2\,s Adapter without Retrieval & 57.33 & \phantom{0}0.00 \\
\Xhline{0.8pt}
\end{fittab}
\end{table}

We evaluate Matrix-Game 3.0~\cite{wang2026matrixgame3} as an intervention rather than ranking it in \Cref{tab:main}, because its released loop is too slow to run on the full benchmark.
\Cref{tab:memory_ablation} disables memory retrieval in its released 2.5\,s streaming loop on 36 L1--L3 sessions up to 5 minutes, which all fall within the 510\,s native limit of the model.
In \Cref{tab:ablation}, Motion Accuracy drops by 4.03 points $[-7.27, -1.06]$ while the departure rate stays at 99.83\%, measuring the total effect of retrieval on the pipeline.
In a 2\,s variant of the loop, disabling retrieval lowers Revisit Success from 5.31\% to 0.00\%.
\begin{table*}[!tbp]
\centering
\caption{Matrix-Game 3.0 Ablations on 36 Sessions up to 5 Minutes.}
\label{tab:ablation}
\renewcommand{\arraystretch}{1.1}
\footnotesize
\begin{fittab}{\textwidth}{l|cccc}
\Xhline{0.8pt}
Variant & Motion & Departed & Revisit & Quality \\
\midrule
\makebox[1.3em][l]{\raisebox{-0.17em}{\includegraphics[height=1em]{fig/icons/skywork.pdf}}}2\,s Adapter & 58.39 & 100.00 & 5.31 & 68.41 \\
\makebox[1.3em][l]{\raisebox{-0.17em}{\includegraphics[height=1em]{fig/icons/skywork.pdf}}}Adapter with Future Commands & 62.70 & \phantom{0}99.83 & 8.12 & 67.19 \\
\makebox[1.3em][l]{\raisebox{-0.17em}{\includegraphics[height=1em]{fig/icons/skywork.pdf}}}Released Streaming Loop & 64.06 & \phantom{0}99.83 & 3.44 & 67.74 \\
\makebox[1.3em][l]{\raisebox{-0.17em}{\includegraphics[height=1em]{fig/icons/skywork.pdf}}}Adapter without Memory Retrieval & 57.33 & \phantom{0}99.23 & 0.00 & 61.13 \\
\makebox[1.3em][l]{\raisebox{-0.17em}{\includegraphics[height=1em]{fig/icons/skywork.pdf}}}Released Loop without Memory Retrieval & 60.03 & \phantom{0}99.83 & 0.00 & 61.46 \\
\Xhline{0.8pt}
\end{fittab}
\end{table*}

\Cref{tab:ablation} compares 5 Matrix-Game 3.0~\cite{wang2026matrixgame3} configurations on 36 L1--L3 sessions up to 5 minutes, because longer sessions exceed the 510\,s native limit of these non-restarting variants.
Moving from the 2\,s adapter at \nAblationMatrixGameThreeMotion\% Motion Accuracy and \nAblationMatrixGameThreeSuccess\% Revisit Success to the released 2.5\,s streaming loop at \nAblationMatrixGameThreeOfficialMotion\% Motion and \nAblationMatrixGameThreeOfficialSuccess\% Revisit increases Motion Accuracy by 5.67 percentage points and lowers Revisit Success by 1.87 percentage points.
An intermediate variant, \emph{Adapter with Future Commands}, reaches \nAblationMatrixGameThreeLookaheadMotion\% Motion and \nAblationMatrixGameThreeLookaheadSuccess\% Revisit.
It keeps 2\,s per window like the benchmark adapter but conditions the discarded 0.5\,s frames on the script's next actions instead of holding the last action.
Future commands in the discarded frames account for 4.31 of the 5.67 Motion points, or 76\%, and raise Revisit Success by 2.81 points, while keeping the full 2.5\,s window and its start adds the remaining 1.36 Motion points and lowers Revisit Success by 4.68 points. These 2 parts were not separated further, and the state passed between windows is defined identically across variants.

\subsection{Seed Stability}

\begin{table*}[!tbp]
\centering
\caption{Seed Stability on 44 Sessions up to 10 Minutes. Mean and standard deviation over generation seeds 0, 1 and 2. The interval resamples scenes and then a seed per scene.}
\label{tab:seeds}
\renewcommand{\arraystretch}{1.1}
\footnotesize
\begin{fittab}{\textwidth}{l|ccc|c}
\Xhline{0.8pt}
Model & Rotation & Translation & Revisit & Revisit Interval \\
\midrule
\makebox[1.3em][l]{\raisebox{-0.17em}{\includegraphics[height=1em]{fig/icons/alibaba.pdf}}}ABot-World-0 & 10.62\,$\pm$\,0.35 & 28.60\,$\pm$\,1.84 & \phantom{0}0.00\,$\pm$\,0.00 & [\phantom{0}0.00, \phantom{0}0.00] \\
\makebox[1.3em][l]{\raisebox{-0.17em}{\includegraphics[height=1em]{fig/icons/skywork.pdf}}}Matrix-Game 2.0 & \phantom{0}4.84\,$\pm$\,0.17 & 23.69\,$\pm$\,1.67 & \phantom{0}0.00\,$\pm$\,0.00 & [\phantom{0}0.00, \phantom{0}0.00] \\
\makebox[1.3em][l]{\raisebox{-0.17em}{\includegraphics[height=1em]{fig/icons/zing.pdf}}}Zing-0.5 & 10.93\,$\pm$\,0.18 & 34.00\,$\pm$\,1.04 & \phantom{0}1.93\,$\pm$\,0.84 & [\phantom{0}0.00, \phantom{0}6.67] \\
\makebox[1.3em][l]{\raisebox{-0.17em}{\includegraphics[height=1em]{fig/icons/overworld.png}}}Waypoint-1.5 & 24.68\,$\pm$\,0.73 & 39.16\,$\pm$\,1.86 & \phantom{0}0.00\,$\pm$\,0.00 & [\phantom{0}0.00, \phantom{0}0.00] \\
\makebox[1.3em][l]{\raisebox{-0.17em}{\includegraphics[height=1em]{fig/icons/robbyant.png}}}LingBot-World 2.0\textsubscript{1.3B} & 16.60\,$\pm$\,0.09 & 19.26\,$\pm$\,0.24 & \phantom{0}1.09\,$\pm$\,0.00 & [\phantom{0}0.00, \phantom{0}3.57] \\
\makebox[1.3em][l]{\raisebox{-0.17em}{\includegraphics[height=1em]{fig/icons/tencent.pdf}}}WorldCrafter & \phantom{0}3.16\,$\pm$\,0.20 & 12.19\,$\pm$\,1.05 & 73.21\,$\pm$\,8.33 & [55.72, 88.13] \\
\makebox[1.3em][l]{\raisebox{-0.17em}{\includegraphics[height=1em]{fig/icons/alibaba.pdf}}}DreamX-World & 12.27\,$\pm$\,0.06 & 18.91\,$\pm$\,0.18 & \phantom{0}0.00\,$\pm$\,0.00 & [\phantom{0}0.00, \phantom{0}0.00] \\
\makebox[1.3em][l]{\raisebox{-0.17em}{\includegraphics[height=1em]{fig/icons/riemann.png}}}Matrix-Game 3.5 & \phantom{0}7.87\,$\pm$\,0.14 & 57.14\,$\pm$\,1.11 & \phantom{0}1.00\,$\pm$\,0.78 & [\phantom{0}0.00, \phantom{0}3.85] \\
\makebox[1.3em][l]{\raisebox{-0.17em}{\includegraphics[height=1em]{fig/icons/nvidia.pdf}}}SANA-WM & \phantom{0}7.71\,$\pm$\,0.06 & 29.78\,$\pm$\,1.06 & \phantom{0}0.00\,$\pm$\,0.00 & [\phantom{0}0.00, \phantom{0}0.00] \\
\makebox[1.3em][l]{\raisebox{-0.17em}{\includegraphics[height=1em]{fig/icons/alaya.pdf}}}Alaya-EVOKE & 10.03\,$\pm$\,0.29 & 30.29\,$\pm$\,0.37 & 29.39\,$\pm$\,7.59 & [14.77, 44.95] \\
\makebox[1.3em][l]{\raisebox{-0.17em}{\includegraphics[height=1em]{fig/icons/robbyant.png}}}LingBot-World 2.0\textsubscript{14B} & \phantom{0}8.31\,$\pm$\,0.13 & 14.20\,$\pm$\,0.40 & \phantom{0}0.00\,$\pm$\,0.00 & [\phantom{0}0.00, \phantom{0}0.00] \\
\makebox[1.3em][l]{\raisebox{-0.17em}{\includegraphics[height=1em]{fig/icons/cuhk.png}}}SolarWM & 14.27\,$\pm$\,0.58 & 65.64\,$\pm$\,2.62 & \phantom{0}0.00\,$\pm$\,0.00 & [\phantom{0}0.00, \phantom{0}0.00] \\
\makebox[1.3em][l]{\raisebox{-0.17em}{\includegraphics[height=1em]{fig/icons/helix.png}}}HelixWorld & \phantom{0}8.69\,$\pm$\,0.14 & 26.55\,$\pm$\,2.58 & \phantom{0}1.01\,$\pm$\,1.64 & [\phantom{0}0.00, \phantom{0}5.45] \\
\makebox[1.3em][l]{\raisebox{-0.17em}{\includegraphics[height=1em]{fig/icons/jd.png}}}Echo-WM & \phantom{0}5.18\,$\pm$\,0.16 & 39.39\,$\pm$\,0.20 & \phantom{0}2.09\,$\pm$\,2.72 & [\phantom{0}0.00, \phantom{0}8.89] \\
\makebox[1.3em][l]{\raisebox{-0.17em}{\includegraphics[height=1em]{fig/icons/alaya.pdf}}}AlayaWorld & 17.17\,$\pm$\,0.24 & 73.28\,$\pm$\,0.94 & 30.69\,$\pm$\,7.12 & [16.81, 45.84] \\
\makebox[1.3em][l]{\raisebox{-0.17em}{\includegraphics[height=1em]{fig/icons/nvidia.pdf}}}Lyra 2.0 & \phantom{0}6.48\,$\pm$\,0.21 & 15.99\,$\pm$\,0.21 & 18.80\,$\pm$\,2.56 & [\phantom{0}7.20, 33.52] \\
\Xhline{0.8pt}
\end{fittab}
\end{table*}

We reran 16 models with seeds 1 and 2 on 48 sessions up to 10 minutes, and \Cref{tab:seeds} reports the 44 sessions that all runs completed, while WorldPlay2 has only seed 0.
The rank correlation between seeds is 1.00 for RRE, 0.99 for RTE and 0.82 for Revisit Success.
WorldCrafter reaches $73.21 \pm 8.33$ $[55.72, 88.13]$, whereas Alaya-EVOKE, AlayaWorld, and Lyra 2.0 lie between 18.80\% and 30.69\% with overlapping intervals, meaning the differences among these 3 models stay within seed variation.
In the hour tier, a second WorldCrafter seed on 12 sessions yields session-averaged revisit success of 53.45\% for seed 0 and 42.23\% for seed 1 across the 9 sessions with pairs.

\subsection{Efficiency Analysis}
\label{sec:efficiency}

Single-GPU profiling separates Runtime, the compute time per generated second or real-time factor RTF, from response latency.
Only Matrix-Game 2.0~\cite{he2025matrixgame2} runs faster than real time with a Runtime of \nMatrixGameTwoRTF, while the slowest model, Matrix-Game 3.5~\cite{qian2026matrixgame35}, requires \nMatrixGameFiveRTF\,s of compute per generated second.
P95 chunk Latency ranges from \nWaypointLatency\,s for Waypoint-1.5~\cite{rajpal2026waypoint}, which uses 4-frame chunks, to \nLyraTwoLatency\,s for Lyra~2.0~\cite{shen2026lyra2}.
Chunk size therefore affects how frequently a model can respond even when its average Runtime is comparable to another model's.

\subsection{Session-Type Effects}
\label{sec:further}

The session roles expose different control and revisit demands in \Cref{tab:types}.
Stress sessions yield the lowest Motion Accuracy for most models, with Matrix-Game 2.0~\cite{he2025matrixgame2} dropping from \nMatrixGameTwoMotionShuttle on shuttle sessions to \nMatrixGameTwoMotionStress on stress sessions.
WorldCrafter~\cite{yu2026worldcrafter} achieves its lowest Revisit Success on journeys at \nWorldcrafterSuccessJourney\%, compared with \nWorldcrafterSuccessExcursion\% on excursions.
Journeys require recovering views generated away from the input image, whereas excursions keep returning to it.

\subsection{Model Design Analysis}
\label{app:design}

\begin{table*}[!tbp]
\centering
\caption{Revisit Contrasts from Full-Benchmark Records. First 2 Min covers returns in the first 2 minutes and Same-Session View Types covers sessions with both view types, with equal session weights and 95\% bootstrap intervals for Input Minus Generated in points.}
\label{tab:design}
\renewcommand{\arraystretch}{1.1}
\footnotesize
\begin{fittab}{\textwidth}{l|c|cc|c}
\Xhline{0.8pt}
& & \multicolumn{3}{c}{Same-Session View Types} \\
\multirow{-2}{*}{Model} & \multirow{-2}{*}{First Two Min} & Input & Generated & Input Minus Generated [95\% CI] \\
\midrule
\makebox[1.3em][l]{\raisebox{-0.17em}{\includegraphics[height=1em]{fig/icons/tencent.pdf}}}WorldCrafter & \nDesignWorldCrafterEarly & \nDesignWorldCrafterInput & \nDesignWorldCrafterGenerated & \phantom{+0.00 [-0.00, +00.00]}\llap{\nDesignWorldCrafterGap [\nDesignWorldCrafterLow, \nDesignWorldCrafterHigh]} \\
\makebox[1.3em][l]{\raisebox{-0.17em}{\includegraphics[height=1em]{fig/icons/alaya.pdf}}}Alaya-EVOKE & \nDesignEvokeEarly & \nDesignEvokeInput & \nDesignEvokeGenerated & \phantom{+0.00 [-0.00, +00.00]}\llap{\nDesignEvokeGap [\nDesignEvokeLow, \nDesignEvokeHigh]} \\
\Xhline{0.8pt}
\end{fittab}
\end{table*}

\noindent\textbf{Shared Prefix.}
The early comparison in \Cref{tab:design} selects every planned pair whose second visit occurs within 2 minutes of session start, using the full-benchmark score records.
Both models are evaluated on identical pairs, including unsuccessful returns in the denominator.
We average success shares within each eligible session and then weight sessions equally.
WorldCrafter~\cite{yu2026worldcrafter} exceeds Alaya-EVOKE~\cite{yin2026evoke} by \nDesignEarlyDifference percentage points, with a 95\% interval of [\nDesignEarlyLow, \nDesignEarlyHigh] from \nDesignBootstraps paired resamples of scenes, keeping all sessions of a scene together.
Both models have 14B parameters, accept poses and run continuously, and this prefix precedes the evaluated geometric history's eviction horizon.
These factors alone cannot explain the early difference.
Revisit scoring includes camera-following and content-recovery errors, while training and inference recipes still differ between the models.

\noindent\textbf{Shared Sessions Across View Types.}
The view-type comparison retains only full-benchmark sessions that contain both input-view and generated-view returns.
Within each session, we compute the 2 success shares separately and subtract generated-view success from input-view success.
The resulting paired differences are averaged over the same \nDesignMixedSessions sessions from 66 scenes and bootstrapped over those scenes, using \nDesignBootstraps resamples with seed 0.
Within these shared sessions WorldCrafter~\cite{yu2026worldcrafter} passes more often at generated views, an input-minus-generated difference of \nDesignWorldCrafterGap percentage points, while the interval for Alaya-EVOKE~\cite{yin2026evoke} spans zero.
Whereas the unconditioned columns in \Cref{tab:pairs} average over different session sets for the 2 view types, this comparison uses shared sessions.

\section{Model Implementation}
\label{sec:models}

\Cref{tab:models} lists the inference settings and native length limits of all evaluated models.
We use the released weights and list the input conversions for causal streaming.
\subsection{Native Inference Limits}

The session length limits follow directly from the released inference code.
LingBot-World 2.0~\cite{gao2026lingbotworld2} and Zing-0.5~\cite{chen2026zing} apply absolute RoPE across 1,024 latents of 4 frames, limiting a session to 4,093 frames, or 256\,s at 16\,fps and 170\,s at 24\,fps.
Matrix-Game 2.0~\cite{he2025matrixgame2} uses 1,024 positions and limits a session to 4,089 frames or 340\,s at 12\,fps.
WorldCrafter~\cite{yu2026worldcrafter} and DreamX-World~\cite{team2026dreamx} index time relative to a sliding window and have no architectural limit.
Although a rolling KV cache with re-indexed positions would let length-limited models run longer, their releases do not implement or evaluate this modification, so we retain the released limits and also compare all models over the first \nCommonMinutes minutes in \Cref{tab:common}.

Matrix-Game 3.5~\cite{qian2026matrixgame35} maintains a Patch Memory alongside a 4,089-frame RoPE table that limits a session to 255\,s.
SANA-WM~\cite{zhu2026sanawm} allocates stage-1 buffers for 1,024 latents of 8 frames, limiting a session to 512\,s.
Other models keep the history limits of their releases.
SolarWM~\cite{huang2026solarwm} caps window RoPE query positions at its 21 training latents and retains 6 chunks in its cache, imposing no length limit.
WorldPlay2~\cite{zhang2026worldplay2} indexes temporal RoPE by absolute latent over 1,024 positions, limiting a session to 256\,s.
AlayaWorld~\cite{team2026alayaworld} assigns window-local positions with a bounded memory bank, Echo-WM~\cite{zhang2026echowm} rebases RoPE and camera anchors to a bounded sink and window cache, and HelixWorld~\cite{ke2026helixworld} places a sink block and its 2 latest blocks on a local timeline, so none of the 3 has a length limit.

\subsection{Control Interfaces}

Every adapter runs the released weights and inference configuration with the chunk adjustments described below so that each chunk sees commands only up to its end and never into the future.
Key-conditioned models receive keyboard and mouse inputs matching the commanded action, whereas pose-conditioned models receive the exact commanded camera path.
The auxiliary Motion Accuracy score uses calibrated angular gains for action-conditioned models and unit angular gains for pose-conditioned models.
The primary RRE and RTE use the original commanded trajectory for both groups.
\Cref{tab:main} ranks the 2 groups separately to reflect their different input interfaces.
\noindent\textbf{Pose Inputs.}
The offline release of LingBot-World 2.0~\cite{gao2026lingbotworld2} normalizes each translation step by the maximum step of the clip, so our streaming adapter maps canonical unit-speed walking to the normalized step of a constant-speed clip and passes relative inter-latent poses in the released format.
In the L0 calibration clips, LingBot-World 2.0\textsubscript{1.3B}~\cite{gao2026lingbotworld2} translates in the commanded directions and turns left on left commands, whereas the 14B model turns at $15.6^\circ$ and $13.3^\circ$ per second and tilts at $17.5^\circ$ per second through the same adapter, which confirms that the weak asymmetric turning stems from the 1.3B model rather than a sign or axis error.
The generation throughput and latency in \Cref{tab:main} are measured by running each model in isolation on 1 H800 GPU, separate from batch generation on shared GPUs.
\noindent\textbf{Released Inference Checks.}
Because Matrix-Game 2.0~\cite{he2025matrixgame2} defines no angular scale per mouse unit, we fixed its mouse gains to about $15^\circ$ per second on 2 L0 clips before scoring any session.
WorldCrafter~\cite{yu2026worldcrafter} runs its distilled fast branch at $640\times384$ and reproduces the demo streaming loop without the 50-chunk, 103\,s service cap of the hosted demo.
DreamX-World~\cite{team2026dreamx} receives unscaled commanded poses yet turns at about 1/3 of the commanded rate, matching its released inference script, which turns at 6.8 to $11.0^\circ$ per second across 4 scenes and $8.7^\circ$ per second on average whether driven by its $24^\circ$ per second turn keys or by our adapter given the same poses.
Because its turns rotate in the commanded direction, direction-only scores such as WorldMark~\cite{xu2026worldmark} count them as correct, whereas our step test also requires matching the commanded angular rate.
In addition, R2M-Bench~\cite{gu2026r2mbench} evaluates a memory variant, DreamX-World-Memo, rather than the released DreamX-World-5B~\cite{team2026dreamx} evaluated here.

\begin{table*}[!tbp]
\centering
\caption{Inference Settings of Evaluated Models. Steps denotes denoising steps per chunk, Input the frames per control, Chunk the frames per step, Lead the offset $\ell$ and Limit the native session length, plus a 3-step refiner for SANA-WM.}
\label{tab:models}
\small
\renewcommand{\arraystretch}{1.1}
\begin{fittab}{\linewidth}{l|ccc|ccccc}
\Xhline{0.8pt}
Model & Control & Params & Steps & FPS & Input & Chunk & Lead & Limit \\
\midrule
\makebox[1.3em][l]{\raisebox{-0.17em}{\includegraphics[height=1em]{fig/icons/alibaba.pdf}}}ABot-World-0 & keys & \phantom{0.}5B & 4 & 12 & 12 & 12 & 4 & \phantom{000\,s}\llap{none} \\
\makebox[1.3em][l]{\raisebox{-0.17em}{\includegraphics[height=1em]{fig/icons/skywork.pdf}}}Matrix-Game 2.0 & keys & 1.8B & 3 & 12 & \phantom{0}1 & 12 & 4 & 340\,s \\
\makebox[1.3em][l]{\raisebox{-0.17em}{\includegraphics[height=1em]{fig/icons/robbyant.png}}}LingBot-World 2.0\textsubscript{1.3B} & pose & 1.3B & 4 & 16 & \phantom{0}4 & 16 & 4 & 256\,s \\
\makebox[1.3em][l]{\raisebox{-0.17em}{\includegraphics[height=1em]{fig/icons/zing.pdf}}}Zing-0.5 & keys & \phantom{0.}5B & 4 & 24 & \phantom{0}4 & 16 & 0 & 170\,s \\
\makebox[1.3em][l]{\raisebox{-0.17em}{\includegraphics[height=1em]{fig/icons/overworld.png}}}Waypoint-1.5 & keys & \phantom{0.}1B & 4 & 60 & \phantom{0}4 & \phantom{0}4 & 0 & \phantom{000\,s}\llap{none} \\
\makebox[1.3em][l]{\raisebox{-0.17em}{\includegraphics[height=1em]{fig/icons/tencent.pdf}}}WorldCrafter & pose & \phantom{.}14B & 6 & 16 & \phantom{0}1 & 33 & 1 & \phantom{000\,s}\llap{none} \\
\makebox[1.3em][l]{\raisebox{-0.17em}{\includegraphics[height=1em]{fig/icons/alibaba.pdf}}}DreamX-World & pose & \phantom{0.}5B & 4 & 16 & \phantom{0}4 & 12 & 4 & \phantom{000\,s}\llap{none} \\
\makebox[1.3em][l]{\raisebox{-0.17em}{\includegraphics[height=1em]{fig/icons/robbyant.png}}}LingBot-World 2.0\textsubscript{14B} & pose & \phantom{.}14B & 4 & 16 & \phantom{0}4 & 16 & 4 & 256\,s \\
\makebox[1.3em][l]{\raisebox{-0.17em}{\includegraphics[height=1em]{fig/icons/riemann.png}}}Matrix-Game 3.5 & pose & \phantom{0.}5B & 3 & 16 & \phantom{0}1 & 12 & 0 & 255\,s \\
\makebox[1.3em][l]{\raisebox{-0.17em}{\includegraphics[height=1em]{fig/icons/nvidia.pdf}}}SANA-WM & pose & 2.6B & 4 & 16 & \phantom{0}1 & 24 & 0 & 512\,s \\
\makebox[1.3em][l]{\raisebox{-0.17em}{\includegraphics[height=1em]{fig/icons/alaya.pdf}}}Alaya-EVOKE & pose & \phantom{.}14B & 3 & 24 & \phantom{0}1 & 36 & 1 & \phantom{000\,s}\llap{none} \\
\makebox[1.3em][l]{\raisebox{-0.17em}{\includegraphics[height=1em]{fig/icons/cuhk.png}}}SolarWM & pose & \phantom{0.}5B & 4 & 16 & \phantom{0}4 & 12 & 4 & \phantom{000\,s}\llap{none} \\
\makebox[1.3em][l]{\raisebox{-0.17em}{\includegraphics[height=1em]{fig/icons/hunyuan.pdf}}}WorldPlay2 & keys & \phantom{.}27B & 4 & 16 & \phantom{0}4 & 16 & 4 & 256\,s \\
\makebox[1.3em][l]{\raisebox{-0.17em}{\includegraphics[height=1em]{fig/icons/helix.png}}}HelixWorld & keys & \phantom{.}22B & 4 & 24 & \phantom{0}8 & 32 & 8 & \phantom{000\,s}\llap{none} \\
\makebox[1.3em][l]{\raisebox{-0.17em}{\includegraphics[height=1em]{fig/icons/jd.png}}}Echo-WM & pose & \phantom{.}22B & 4 & 24 & \phantom{0}8 & 24 & 0 & \phantom{000\,s}\llap{none} \\
\makebox[1.3em][l]{\raisebox{-0.17em}{\includegraphics[height=1em]{fig/icons/alaya.pdf}}}AlayaWorld & pose & \phantom{.}22B & 4 & 24 & \phantom{0}8 & 32 & 0 & \phantom{000\,s}\llap{none} \\
\makebox[1.3em][l]{\raisebox{-0.17em}{\includegraphics[height=1em]{fig/icons/nvidia.pdf}}}Lyra 2.0 & pose & \phantom{.}14B & 4 & 16 & \phantom{0}1 & 80 & 0 & 150\,s \\
Oracle & pose & -- & -- & 16 & \phantom{0}1 & 16 & 0 & \phantom{000\,s}\llap{none} \\
\Xhline{0.8pt}
\end{fittab}
\end{table*}
\subsection{Command Timing}
\label{app:timing}
Frame $j$ of a generated video maps to session time $t_j=(j+\ell)/f$, where $f$ is the model frame rate and $\ell$ is the lead offset for models whose first chunk is shorter than subsequent chunks.
Scripts change controls only on the 0.5\,s grid, and each adapter receives commands for a chunk only when generating it.
Key-conditioned models take 1 input per group of $n$ consecutive frames, ranging from $1/15$\,s for Waypoint-1.5~\cite{rajpal2026waypoint} to 1\,s for ABot-World-0~\cite{jiang2026abotworld}, with group boundaries at multiples of $n/f$ after the lead offset $\ell$.
Each adapter averages controls within an input group, uses a per-session duty cycle to hold binary keys active for a fraction of inputs matching the average magnitude, and passes mouse rates directly when supported.
For ABot-World-0~\cite{jiang2026abotworld}, $n/f=1$\,s and $\ell=4$, so its first block returns 8 new frames ending at $t=1$\,s, and each later block covers 1 whole second by averaging its 2 controls of 0.5\,s.
For Zing-0.5~\cite{chen2026zing} with $n/f=1/6$\,s, and for LingBot-World 2.0~\cite{gao2026lingbotworld2} and DreamX-World~\cite{team2026dreamx} with $n/f=1/4$\,s and $\ell=4$, every 0.5\,s mark aligns with a group boundary.
Matrix-Game 2.0~\cite{he2025matrixgame2} and WorldCrafter~\cite{yu2026worldcrafter} take 1 input per frame.
For Waypoint-1.5~\cite{rajpal2026waypoint} with $n/f=1/15$\,s and $\ell=0$, whole seconds align with group boundaries, while a control change at an odd half-second falls inside one 4-frame group that averages the 2 adjacent controls.
Consequently, every chunk is generated strictly from the commands within its own time span.
\noindent\textbf{Input Conversion.}
\Cref{tab:adapters} isolates input discretization error on \nNAdapterSessions sessions, \nNMainPerTier per duration tier, by scoring an ideal camera that executes each model's converted controls.
Binary keys act at full rate, while mouse and strength inputs scale proportionally.
Rotation and Translation use the uncalibrated commanded rates, as RRE and RTE in \Cref{tab:main} do, to measure conversion error alone, whereas Motion Accuracy and Success use each model's calibrated native rates.
ABot-World-0~\cite{jiang2026abotworld} with 8 keys at 1 input per second and HelixWorld~\cite{ke2026helixworld} with 8 keys at 3 inputs per second both lose accuracy to their discrete input formats.
Conversion alone introduces $3.79^\circ$ Rotation and $5.48^\circ$ Translation error for ABot-World-0, yielding \nAbotWorldIdealMotion\% Motion Accuracy and \nAbotWorldIdealSuccess\% Success, and $1.28^\circ$ Rotation and $1.77^\circ$ Translation error for HelixWorld, yielding \nHelixWorldIdealMotion\% Motion Accuracy and \nHelixWorldIdealSuccess\% Success.
WorldPlay2~\cite{zhang2026worldplay2} with 4 keys and mouse at 4 inputs per second has $0.00^\circ$ Rotation and $0.87^\circ$ Translation error with \nWorldplayTwoIdealMotion\% Motion Accuracy and \nWorldplayTwoIdealSuccess\% Success, while the remaining 3 key-conditioned models, Matrix-Game 2.0~\cite{he2025matrixgame2}, Waypoint-1.5~\cite{rajpal2026waypoint} and Zing-0.5~\cite{chen2026zing}, have $0.00^\circ$--$0.01^\circ$ Rotation and $0.00^\circ$--$0.27^\circ$ Translation error and reach \nMatrixGameTwoIdealMotion\% Motion Accuracy and 99.77\%--\nMatrixGameTwoIdealSuccess\% Success.
Scoring each rollout against the converted commands rather than the canonical commands raises mean Motion Accuracy on these sessions from 26.73\% to 36.90\% for ABot-World-0~\cite{jiang2026abotworld} and from 45.82\% to 51.17\% for HelixWorld~\cite{ke2026helixworld} in \Cref{tab:tracks}, and the main tables report the canonical track.
The rotation ranking of the 6 models is identical under both targets, whereas in Motion Accuracy HelixWorld surpasses Zing-0.5 and ABot-World-0 surpasses WorldPlay2, evaluated on model-specific session sets that exclude restarts.

\begin{table*}[!tbp]
\centering
\caption{Adapter Fidelity on 84 Sessions. An ideal camera executes the converted inputs at commanded rates for Rotation and Translation in degrees and at calibrated rates for Motion Accuracy and Success.}
\label{tab:adapters}
\renewcommand{\arraystretch}{1.1}
\footnotesize
\begin{fittab}{\textwidth}{l|cc|cccc}
\Xhline{0.8pt}
Model & Inputs & Inputs per Second & Rotation & Translation & Motion Accuracy & Success (\%) \\
\midrule
\makebox[1.3em][l]{\raisebox{-0.17em}{\includegraphics[height=1em]{fig/icons/alibaba.pdf}}}ABot-World-0~\cite{jiang2026abotworld} & 8 keys & 1 & 3.79 & 5.48 & \phantom{0}41.53 & 100.00 \\
\makebox[1.3em][l]{\raisebox{-0.17em}{\includegraphics[height=1em]{fig/icons/skywork.pdf}}}Matrix-Game 2.0~\cite{he2025matrixgame2} & 4 keys, mouse & 12 & 0.00 & 0.27 & 100.00 & 100.00 \\
\makebox[1.3em][l]{\raisebox{-0.17em}{\includegraphics[height=1em]{fig/icons/overworld.png}}}Waypoint-1.5~\cite{rajpal2026waypoint} & 4 keys, mouse & 15 & 0.01 & 0.21 & 100.00 & 100.00 \\
\makebox[1.3em][l]{\raisebox{-0.17em}{\includegraphics[height=1em]{fig/icons/zing.pdf}}}Zing-0.5~\cite{chen2026zing} & 8 key strengths & 6 & 0.00 & 0.00 & 100.00 & 100.00 \\
\makebox[1.3em][l]{\raisebox{-0.17em}{\includegraphics[height=1em]{fig/icons/hunyuan.pdf}}}WorldPlay2~\cite{zhang2026worldplay2} & 4 keys, mouse & 4 & 0.00 & 0.87 & \phantom{0}98.26 & 100.00 \\
\makebox[1.3em][l]{\raisebox{-0.17em}{\includegraphics[height=1em]{fig/icons/helix.png}}}HelixWorld~\cite{ke2026helixworld} & 8 keys & 3 & 1.28 & 1.77 & \phantom{0}90.74 & \phantom{0}83.37 \\
Pose-conditioned models & camera pose & every frame & 0.00 & 0.00 & 100.00 & 100.00 \\
\Xhline{0.8pt}
\end{fittab}
\end{table*}

\begin{table*}[!tbp]
\centering
\caption{Control against Canonical and Delivered Commands, and on Common Segments. Delivered scores the key-conditioned models on 84 tier-stratified sessions without a restart against what the adapter's ideal camera executes. Common is the rotation error on the 10\,s 1-minute-tier segments that every key adapter delivers within 1$^\circ$, 162 of 720 segments, of which 114 hold still, 30 walk and 18 turn.}
\label{tab:tracks}
\renewcommand{\arraystretch}{1.1}
\footnotesize
\begin{fittab}{\textwidth}{l|c|cc|cc|c}
\Xhline{0.8pt}
Model & Sessions & RRE Can. & RRE Del. & Motion Can. & Motion Del. & Common RRE \\
\midrule
\makebox[1.3em][l]{\raisebox{-0.17em}{\includegraphics[height=1em]{fig/icons/alibaba.pdf}}}ABot-World-0 & 84 & 11.87 & 10.87 & 26.73 & 36.90 & 2.79 \\
\makebox[1.3em][l]{\raisebox{-0.17em}{\includegraphics[height=1em]{fig/icons/skywork.pdf}}}Matrix-Game 2.0 & 36 & \phantom{0}4.91 & \phantom{0}4.91 & 60.76 & 60.80 & 0.68 \\
\makebox[1.3em][l]{\raisebox{-0.17em}{\includegraphics[height=1em]{fig/icons/zing.pdf}}}Zing-0.5 & 12 & \phantom{0}6.79 & \phantom{0}6.79 & 46.75 & 46.75 & 2.46 \\
\makebox[1.3em][l]{\raisebox{-0.17em}{\includegraphics[height=1em]{fig/icons/overworld.png}}}Waypoint-1.5 & 84 & 26.56 & 26.56 & 22.17 & 22.48 & 7.15 \\
\makebox[1.3em][l]{\raisebox{-0.17em}{\includegraphics[height=1em]{fig/icons/robbyant.png}}}LingBot-World 2.0\textsubscript{1.3B} & -- & -- & -- & -- & -- & 2.69 \\
\makebox[1.3em][l]{\raisebox{-0.17em}{\includegraphics[height=1em]{fig/icons/tencent.pdf}}}WorldCrafter & -- & -- & -- & -- & -- & 0.59 \\
\makebox[1.3em][l]{\raisebox{-0.17em}{\includegraphics[height=1em]{fig/icons/alibaba.pdf}}}DreamX-World & -- & -- & -- & -- & -- & 4.53 \\
\makebox[1.3em][l]{\raisebox{-0.17em}{\includegraphics[height=1em]{fig/icons/riemann.png}}}Matrix-Game 3.5 & -- & -- & -- & -- & -- & 2.15 \\
\makebox[1.3em][l]{\raisebox{-0.17em}{\includegraphics[height=1em]{fig/icons/nvidia.pdf}}}SANA-WM & -- & -- & -- & -- & -- & 1.52 \\
\makebox[1.3em][l]{\raisebox{-0.17em}{\includegraphics[height=1em]{fig/icons/alaya.pdf}}}Alaya-EVOKE & -- & -- & -- & -- & -- & 3.05 \\
\makebox[1.3em][l]{\raisebox{-0.17em}{\includegraphics[height=1em]{fig/icons/robbyant.png}}}LingBot-World 2.0\textsubscript{14B} & -- & -- & -- & -- & -- & 2.17 \\
\makebox[1.3em][l]{\raisebox{-0.17em}{\includegraphics[height=1em]{fig/icons/cuhk.png}}}SolarWM & -- & -- & -- & -- & -- & 3.13 \\
\makebox[1.3em][l]{\raisebox{-0.17em}{\includegraphics[height=1em]{fig/icons/hunyuan.pdf}}}WorldPlay2 & 24 & 14.97 & 14.97 & 27.09 & 27.94 & 2.63 \\
\makebox[1.3em][l]{\raisebox{-0.17em}{\includegraphics[height=1em]{fig/icons/helix.png}}}HelixWorld & 84 & \phantom{0}9.81 & \phantom{0}9.79 & 45.82 & 51.17 & 1.99 \\
\makebox[1.3em][l]{\raisebox{-0.17em}{\includegraphics[height=1em]{fig/icons/jd.png}}}Echo-WM & -- & -- & -- & -- & -- & 1.34 \\
\makebox[1.3em][l]{\raisebox{-0.17em}{\includegraphics[height=1em]{fig/icons/alaya.pdf}}}AlayaWorld & -- & -- & -- & -- & -- & 4.47 \\
\makebox[1.3em][l]{\raisebox{-0.17em}{\includegraphics[height=1em]{fig/icons/nvidia.pdf}}}Lyra 2.0 & -- & -- & -- & -- & -- & 1.49 \\
\Xhline{0.8pt}
\end{fittab}
\end{table*}

\noindent\textbf{Matrix-Game 3.0.}
The released Matrix-Game 3.0~\cite{wang2026matrixgame3} model denoises 2.5\,s windows of new frames. Our adapter keeps the trained window shape and the first 2\,s of each window because the benchmark harness commits chunks on whole seconds. The released loop is equally causal because its window ends with its commands, so \Cref{tab:ablation} reports both.
The remaining 0.5\,s is denoised jointly with the kept frames while holding the last action and is then discarded, and the next window starts from the kept latents alone so that discarded frames never enter the output video or model state.
\Cref{tab:ablation} compares this 2\,s adapter with a variant that feeds the next 0.5\,s of script commands to the discarded frames and with the released 2.5\,s streaming loop.
\subsection{Rendered Oracle}
\label{app:oracle}

\begin{figure}[!tbp]
\centering
\includegraphics[width=\linewidth]{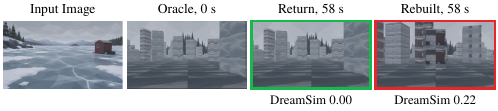}
\vspace{-4mm}
\caption{\textbf{Rendered Oracle.} A world of boxes covered with patches of the input image, seen by a camera that moves exactly as commanded. A return passes until the world is rebuilt every 30\,s.}
\label{fig:oracle}
\end{figure}
The synthetic oracle places about 300 randomly sized and oriented boxes on a ground plane 1.6 units below camera eye height, between 6 and 70 units from the start.
Box faces use 24 texture tiles cropped from the middle horizontal band of the first frame, the ground uses a tile from the bottom band, and the sky dome mirrors the top 30\% with Lambertian shading and distance fog toward the mean sky color.
Frames are ray cast at $640\times360$ with $2\times2$ supersampling at 16\,fps using the focal length from the estimated field of view of the scene.
Some of the 10 validation variants in \Cref{tab:validation} halve the commanded turn and tilt rates, add a $2^\circ$ per second yaw drift during holds, freeze the camera after 30\,s, rebuild the world every 30\,s with a new layout and new tiles cropped from the same first frame, or apply blur and noise that grow with session time.
\subsection{Setup Details}

A Static Baseline simply repeats the input image. Because computing control metrics requires a walking speed, it uses the calibration from ABot-World-0.
Fitting 1 yaw and pitch gain per model on the L0 clips changes RRE by less than $1.2^\circ$ for all models except the 3 noted in the main text, and yields a rank correlation of 0.81 with the uncalibrated RRE in \Cref{tab:gainrre}.
The main comparison, tier and type breakdowns and retention use all 840 sessions, while command-matched control, optical flow and late revisits use the 120 hour sessions of the continuous models and the VGGT comparison the 43 of them common to all 9 models.
Matched control and the R2M-Bench adaptation use 84 tier-stratified sessions with the hour tier, controlled failures and known local change use the 120 one-minute sessions, the seed study uses 44 sessions up to 10 minutes and the Matrix-Game 3.0 ablation 36 sessions up to 5 minutes.
Across both groups in \Cref{tab:main}, Alaya-EVOKE~\cite{yin2026evoke} leads in Quality, Degradation, and Collapse, whereas DreamX-World~\cite{team2026dreamx} and SolarWM~\cite{huang2026solarwm} show severe quality degradation, and only Matrix-Game 2.0~\cite{he2025matrixgame2} runs faster than real time.

\begin{table}[!tbp]
\centering
\caption{Rotation Error with One Fitted Gain per Model. Yaw and pitch gains are fitted on the L0 clips, and Fitted is RRE against the commanded path scaled by them, on all 840 sessions.}
\label{tab:gainrre}
\renewcommand{\arraystretch}{1.16}
\footnotesize
\begin{fittab}{\linewidth}{l|cc|cc}
\Xhline{0.8pt}
Model & Yaw Gain & Pitch Gain & RRE & Fitted RRE \\
\midrule
\makebox[1.3em][l]{\raisebox{-0.17em}{\includegraphics[height=1em]{fig/icons/alibaba.pdf}}}ABot-World-0 & 1.32 & 1.12 & 12.60 & 12.94 \\
\makebox[1.3em][l]{\raisebox{-0.17em}{\includegraphics[height=1em]{fig/icons/skywork.pdf}}}Matrix-Game 2.0 & 0.97 & 1.16 & \phantom{0}6.03 & \phantom{0}5.98 \\
\makebox[1.3em][l]{\raisebox{-0.17em}{\includegraphics[height=1em]{fig/icons/zing.pdf}}}Zing-0.5 & 0.84 & 0.62 & 14.87 & 15.99 \\
\makebox[1.3em][l]{\raisebox{-0.17em}{\includegraphics[height=1em]{fig/icons/overworld.png}}}Waypoint-1.5 & 1.16 & 1.04 & 27.30 & 26.99 \\
\makebox[1.3em][l]{\raisebox{-0.17em}{\includegraphics[height=1em]{fig/icons/robbyant.png}}}LingBot-World 2.0\textsubscript{1.3B} & 0.33 & 0.01 & 17.40 & 11.83 \\
\makebox[1.3em][l]{\raisebox{-0.17em}{\includegraphics[height=1em]{fig/icons/tencent.pdf}}}WorldCrafter & 0.97 & 0.91 & \phantom{0}4.20 & \phantom{0}4.16 \\
\makebox[1.3em][l]{\raisebox{-0.17em}{\includegraphics[height=1em]{fig/icons/alibaba.pdf}}}DreamX-World & 0.26 & 0.16 & 14.74 & \phantom{0}4.54 \\
\makebox[1.3em][l]{\raisebox{-0.17em}{\includegraphics[height=1em]{fig/icons/riemann.png}}}Matrix-Game 3.5 & 1.06 & 1.12 & \phantom{0}9.25 & \phantom{0}9.53 \\
\makebox[1.3em][l]{\raisebox{-0.17em}{\includegraphics[height=1em]{fig/icons/nvidia.pdf}}}SANA-WM & 1.03 & 0.98 & \phantom{0}7.92 & \phantom{0}7.99 \\
\makebox[1.3em][l]{\raisebox{-0.17em}{\includegraphics[height=1em]{fig/icons/alaya.pdf}}}Alaya-EVOKE & 0.89 & 0.77 & 11.73 & 11.41 \\
\makebox[1.3em][l]{\raisebox{-0.17em}{\includegraphics[height=1em]{fig/icons/robbyant.png}}}LingBot-World 2.0\textsubscript{14B} & 0.97 & 1.17 & \phantom{0}9.60 & \phantom{0}9.44 \\
\makebox[1.3em][l]{\raisebox{-0.17em}{\includegraphics[height=1em]{fig/icons/cuhk.png}}}SolarWM & 1.06 & 1.02 & 16.12 & 16.88 \\
\makebox[1.3em][l]{\raisebox{-0.17em}{\includegraphics[height=1em]{fig/icons/hunyuan.pdf}}}WorldPlay2 & 1.07 & 0.90 & 18.37 & 18.00 \\
\makebox[1.3em][l]{\raisebox{-0.17em}{\includegraphics[height=1em]{fig/icons/helix.png}}}HelixWorld & 0.52 & 0.44 & 10.43 & \phantom{0}3.80 \\
\makebox[1.3em][l]{\raisebox{-0.17em}{\includegraphics[height=1em]{fig/icons/jd.png}}}Echo-WM & 1.08 & 1.00 & \phantom{0}6.01 & \phantom{0}6.42 \\
\makebox[1.3em][l]{\raisebox{-0.17em}{\includegraphics[height=1em]{fig/icons/alaya.pdf}}}AlayaWorld & 1.00 & 1.01 & 18.95 & 18.94 \\
\makebox[1.3em][l]{\raisebox{-0.17em}{\includegraphics[height=1em]{fig/icons/nvidia.pdf}}}Lyra 2.0 & 1.00 & 1.00 & \phantom{0}6.59 & \phantom{0}6.60 \\
\Xhline{0.8pt}
\end{fittab}
\end{table}

\section{Qualitative Results}
\label{app:qualitative}

All frames in this section come from hour sessions of seed 0 and are sampled at fixed session times, so every row of a figure shows the same commands.
\Cref{fig:hour1,fig:hour2,fig:hour3} follow all 17 models through one outdoor photorealistic scene, one stylized forest and one indoor scene from the first frame to 60 minutes.
Most models leave the input setting within the first few minutes, and the late frames show the failure modes behind Drift and Collapse, such as the flat black frames of DreamX-World~\cite{team2026dreamx} after 10 minutes and the uniform color frames of SolarWM~\cite{huang2026solarwm}.
Alaya-EVOKE~\cite{yin2026evoke}, Echo-WM~\cite{zhang2026echowm} and SANA-WM~\cite{zhu2026sanawm} keep a plausible version of the scene for the whole hour, but none of them returns to the input view at 60 minutes, which is why these models score well on Quality yet poorly on late revisits.

\Cref{fig:qualitative} shows 4 commanded revisits in every model at gaps of 30\,s, 2 minutes, 10 minutes and 39 minutes.
5 models pass the 30\,s return, 4 pass the 2-minute return, 3 pass the 10-minute return and only WorldCrafter~\cite{yu2026worldcrafter} and AlayaWorld~\cite{team2026alayaworld} pass the 39-minute return, which mirrors the decay with gap in the main paper.
Failed returns rarely look like a slightly shifted first view. They show a different room, a different landscape or a collapsed frame, and grey borders mark the returns that the validity gate rejects before any appearance comparison.

\begin{figure*}[!tbp]
\centering
\includegraphics[width=0.99\linewidth]{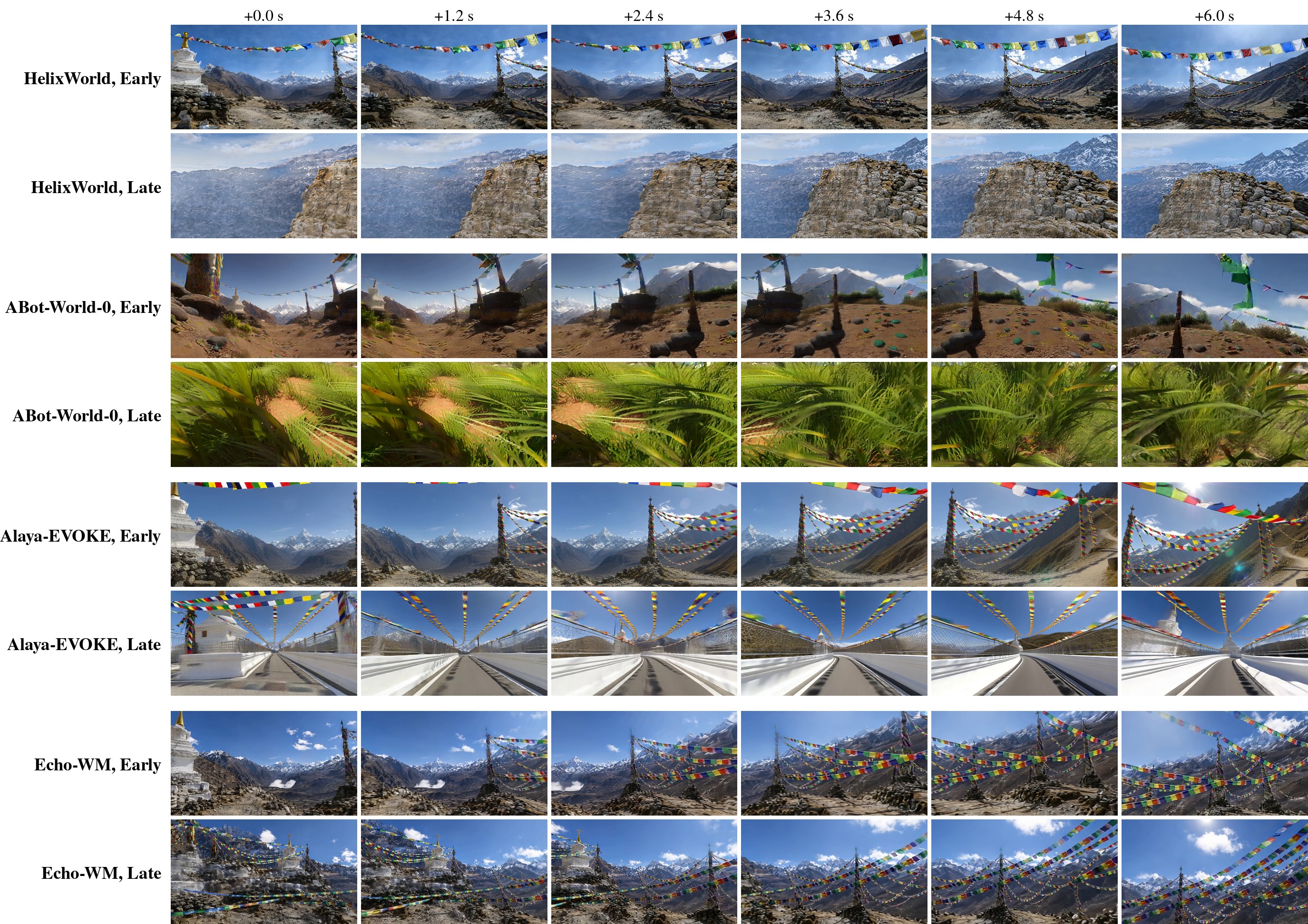}
\caption{The Same Right Turn Early and Late in an Hour Session. Each pair of rows shows one model executing a $75^\circ$ right turn over 5\,s at 23\,s and at 3,575\,s, sampled from the start of the turn to 1\,s after its end.}
\label{fig:turns}
\end{figure*}

\Cref{fig:turns} repeats one commanded right turn of $75^\circ$ in a shuttle session at 23\,s and again near the end of the hour, for the 4 models whose late RRE rises without a collapse of the whole frame.
Early in the session all 4 models pan right through the prayer flags. Near the end of the hour the same command produces a much smaller pan in HelixWorld~\cite{ke2026helixworld}, ABot-World-0~\cite{jiang2026abotworld} and Alaya-EVOKE, while Echo-WM still turns by a similar amount.

\clearpage
\noindent\begin{minipage}{\textwidth}
\centering
\includegraphics[width=\linewidth]{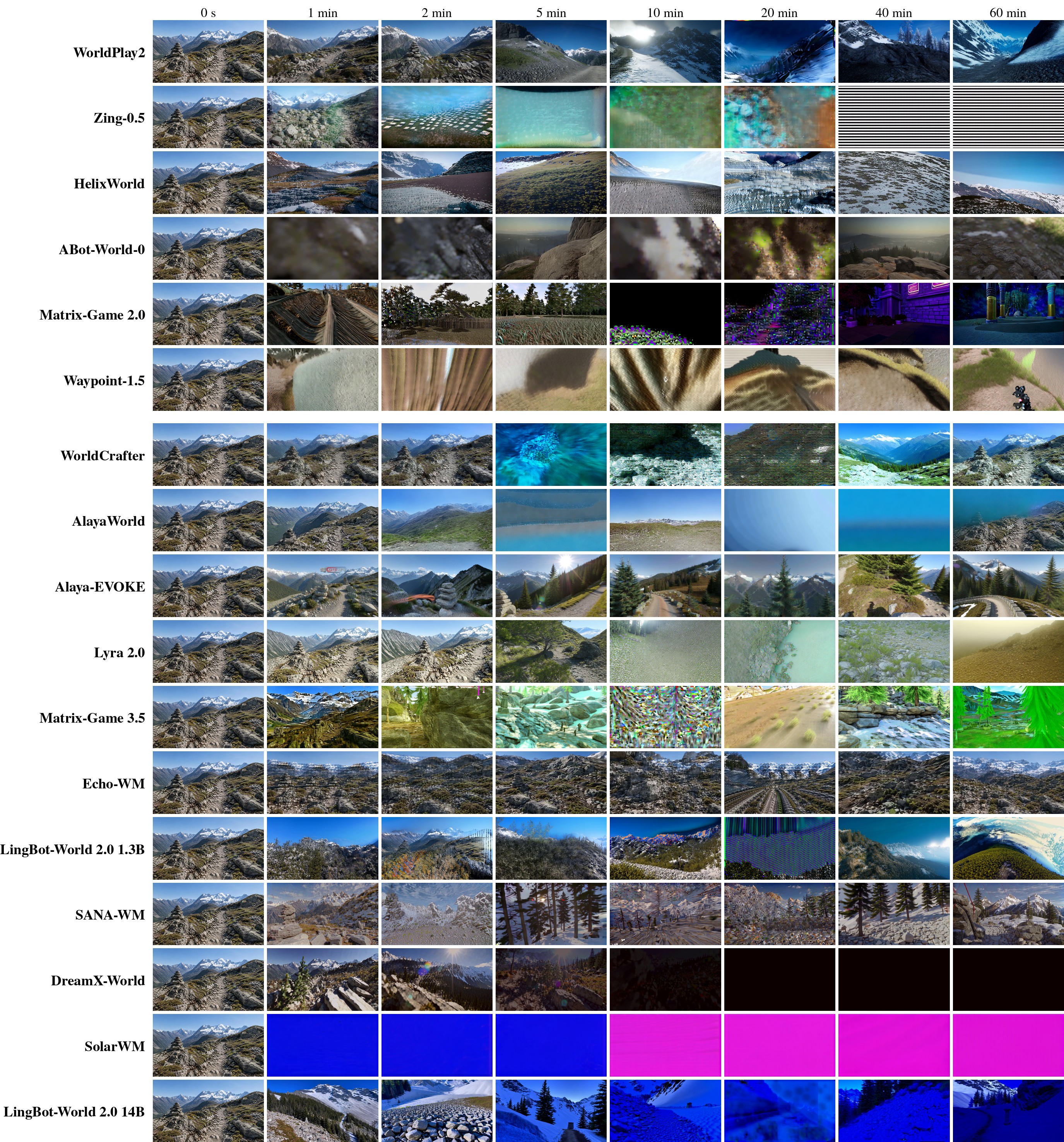}
\captionof{figure}{An Hour Session in an Alpine Scene. Each row shows one model at 8 session times under the same commands, with action-conditioned models above the gap and pose-conditioned models below it.}
\label{fig:hour1}
\end{minipage}\par
\vspace{5pt}
The alpine scene tests the preservation of an outdoor landscape with distant mountains, a rocky path, and a cairn near the initial viewpoint. WorldCrafter reproduces a similar landscape at 60 minutes after substantial changes in the intervening frames. Alaya-EVOKE and Echo-WM continue to generate recognizable mountain terrain, although their late views do not reproduce the initial arrangement of landmarks. SANA-WM preserves outdoor scene content while the foreground changes. In contrast, Zing-0.5 produces striped frames at 40 and 60 minutes, DreamX-World turns nearly black, and SolarWM generates almost uniform color. These examples distinguish changes in the depicted environment from severe failures of image generation. The observations concern the sampled frames of this session and should be interpreted together with the aggregate control, revisit, and quality measures.

\clearpage
\noindent\begin{minipage}{\textwidth}
\centering
\includegraphics[width=\linewidth]{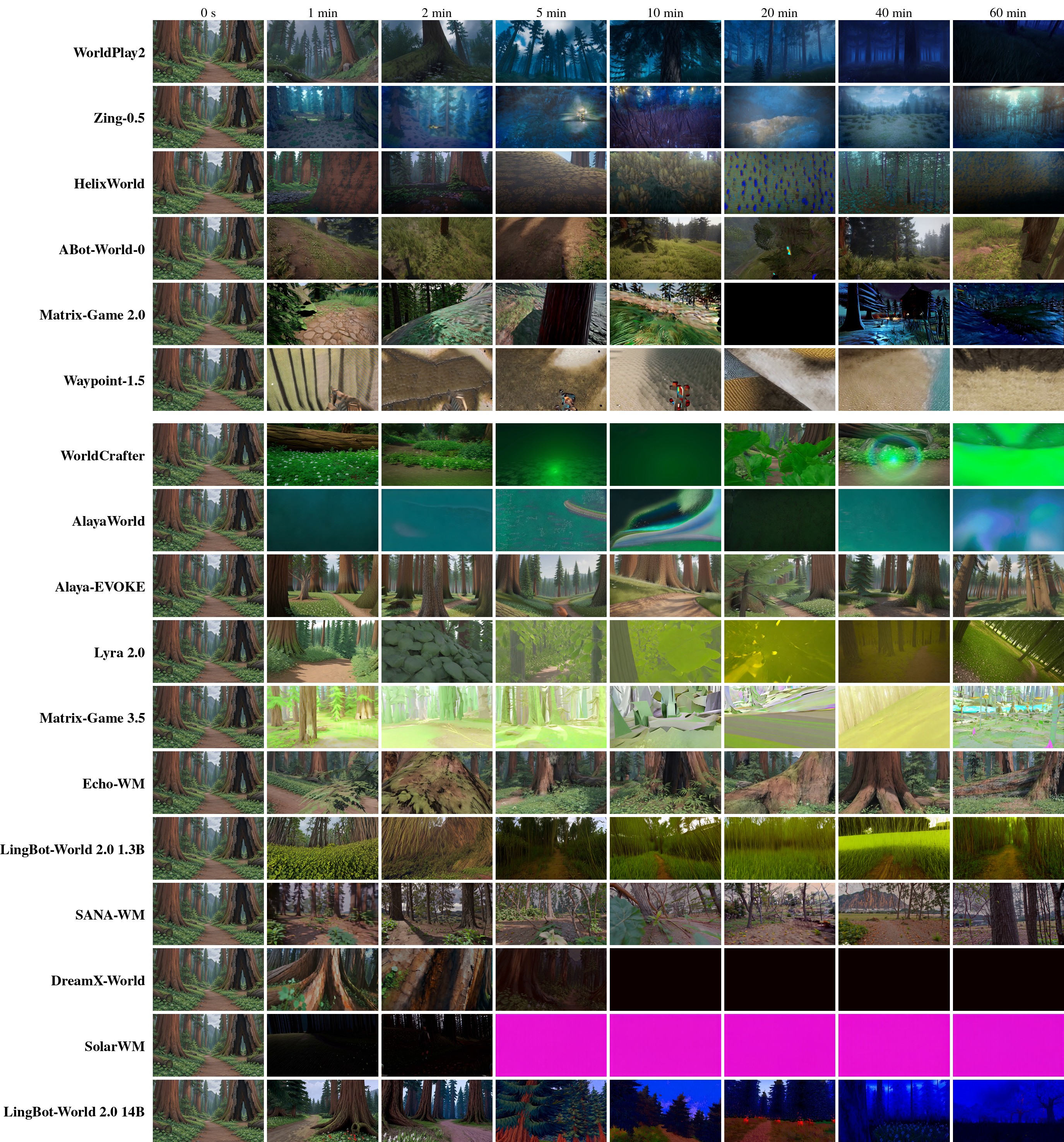}
\captionof{figure}{An Hour Session in a Stylized Redwood Forest. The layout follows \Cref{fig:hour1}.}
\label{fig:hour2}
\end{minipage}\par
\vspace{5pt}
The redwood scene contains a dirt path surrounded by large trunks and dense vegetation. Alaya-EVOKE continues to depict a redwood forest throughout the sampled interval. Echo-WM also retains trees and forest-floor textures but changes the composition of the scene as the camera moves. SANA-WM retains a forest setting while changing its appearance. WorldCrafter and AlayaWorld show substantial changes in color and scene structure, despite their strong aggregate revisit scores. Matrix-Game 2.0 produces a black frame at 20 minutes before generating visible content again. WorldPlay2 shifts toward darker, blue-toned forest views at the late sampled times. DreamX-World and SolarWM show persistent collapse at the sampled late times. The different outcomes in the same scene illustrate why the benchmark includes multiple environments and evaluates visual quality separately from the recovery of previously visited places.

\clearpage
\noindent\begin{minipage}{\textwidth}
\centering
\includegraphics[width=\linewidth]{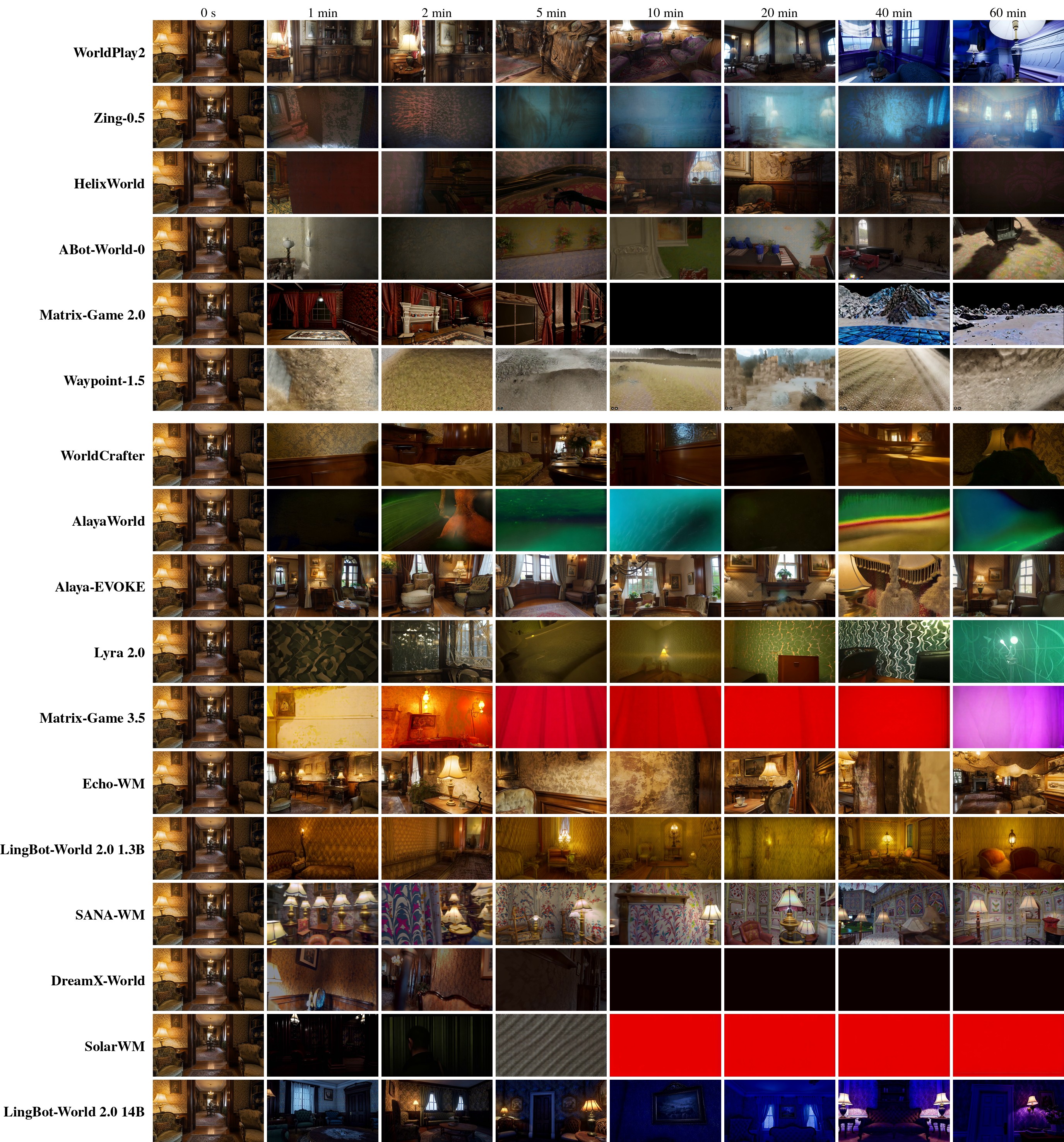}
\captionof{figure}{An Hour Session in an Indoor Parlor. The layout follows \Cref{fig:hour1}.}
\label{fig:hour3}
\end{minipage}\par
\vspace{5pt}
The indoor parlor contains lamps, patterned walls, furniture, and a hallway that provide distinctive visual landmarks. Alaya-EVOKE and Echo-WM continue to generate recognizable furnished interiors at 60 minutes. SANA-WM also maintains interior content, although the wall patterns and furniture arrangement differ from those in the initial frame. LingBot-World 2.0 at 1.3B retains an indoor setting but changes the color and arrangement of the room. Some models instead generate a close view of a surface or lose recognizable room structure. AlayaWorld loses the interior structure early in the session, while Matrix-Game 3.5 generates nearly uniform red or purple frames from 5 minutes onward. Matrix-Game 2.0 produces black frames at 10 and 20 minutes before showing an unrelated outdoor scene at 40 minutes. The comparison illustrates that retaining plausible room content does not establish that the model has preserved the spatial arrangement of the original room.

\clearpage
\noindent\begin{minipage}{\textwidth}
\centering
\includegraphics[width=\linewidth]{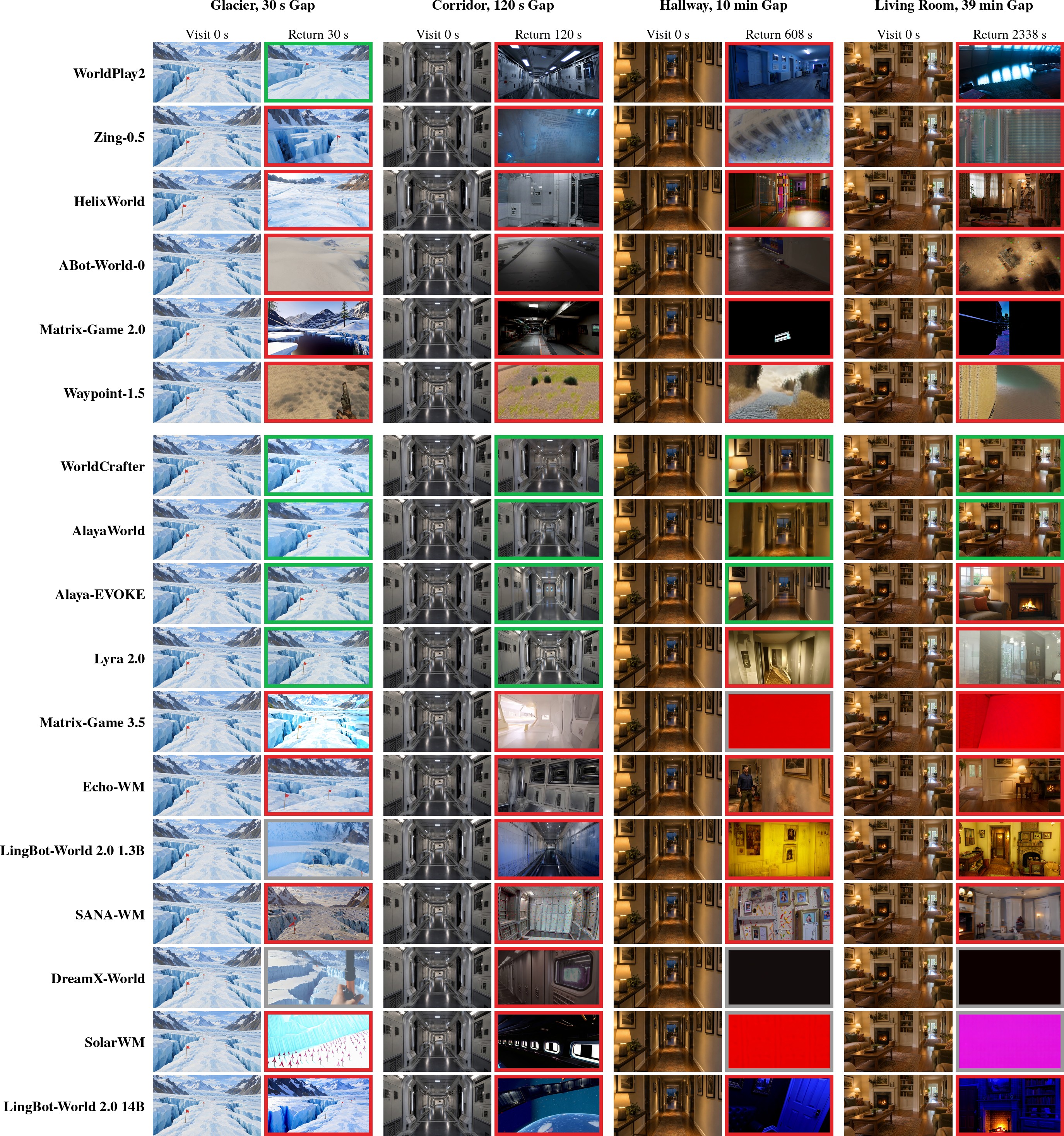}
\captionof{figure}{4 Commanded Revisits in Every Model. Each pair shows the first visit and the return frame, with a green border for a successful revisit, red for a return that fails the appearance check and grey for a return rejected by the departure or validity gate.}
\label{fig:qualitative}
\end{minipage}\par
\vspace{5pt}
The four examples compare scheduled returns in a glacier, a corridor, a hallway, and a living room. WorldCrafter and AlayaWorld pass all four illustrated returns. Alaya-EVOKE passes the first three but fails to recover the living room view after 39 minutes. Lyra 2.0 passes the first two returns, and WorldPlay2 passes the 30-second return. The failed pairs include views of the same broad scene category with changed landmarks, views of different environments, and collapsed frames. For instance, Echo-WM depicts a plausible interior at the 39-minute return but receives a red border because the appearance does not match the first visit. The colored borders distinguish appearance failures from pairs excluded by the departure or validity gate. The four examples illustrate the measured failures and are not a substitute for the full gap-stratified comparison in the main experiments.

\end{document}